\pdfoutput=1
\documentclass[11pt,letterpaper]{article}

\usepackage{amsthm}
\usepackage{mmpreprint}
\newcommand{\R}{\ensuremath{\mathbb{R}}}

\newcommand{\SiLU}{\ensuremath{\operatorname{SiLU}}}
\newcommand{\GeLU}{\ensuremath{\operatorname{GeLU}}}

\newcommand{\RMSNorm}{\ensuremath{\operatorname{RMSNorm}}}

\newcommand{\tr}{\ensuremath{\operatorname{tr}}}

\newcommand{\diag}{\ensuremath{\operatorname{diag}}}

\newcommand{\PPL}{\ensuremath{\mathrm{PPL}}}

\newcommand{\Sperp}{\ensuremath{\mathcal{S}_{\perp}}}
\newcommand{\Usub}{\ensuremath{U_{\mathrm{sub}}}}

\newcommand{\Pkeep}{\ensuremath{P_{\mathrm{keep}}}}

\newcommand{\Dcal}{\ensuremath{\mathcal{D}_{\mathrm{cal}}}}

\newcommand{\Igood}{\ensuremath{\mathcal{I}_{\mathrm{good}}}}

\newcommand{\dmodel}{\ensuremath{d_0}}

\let\oldtexttt\texttt
\renewcommand{\texttt}[1]{\textup{\oldtexttt{#1}}}
\newcommand{\model}[1]{\texttt{#1}}
\newcommand{\tensor}[1]{\texttt{#1}}

\newtheoremstyle{ppthm}%
  {8pt}{8pt}{\itshape}{}%
  {\sffamily\bfseries\color{ppink}}{.}{0.6em}%
  {\thmname{#1}\ \textcolor{ppacc}{\thmnumber{#2}}\thmnote{ \normalfont\sffamily\color{ppink}(#3)}}
\newtheoremstyle{ppdef}%
  {8pt}{8pt}{\normalfont}{}%
  {\sffamily\bfseries\color{ppink}}{.}{0.6em}%
  {\thmname{#1}\ \textcolor{ppacc}{\thmnumber{#2}}\thmnote{ \normalfont\sffamily\color{ppink}(#3)}}

\theoremstyle{ppthm}
\newtheorem{theorem}{Theorem}
\newtheorem{proposition}{Proposition}

\theoremstyle{ppdef}
\newtheorem{definition}{Definition}

\title{Compiling Deterministic and Continuous\\Programs into Pretrained Transformer Weights}
\author{M\'ark Marosi\affil{1,*}}
\affiliation{1}{Budapest University of Technology and Economics (BME), Budapest, Hungary}
\affiliation{*}{Correspondence: \href{mailto:marosi@mit.bme.hu}{\texttt{marosi@mit.bme.hu}}}
\date{\today}

\begin{document}

\maketitle

\begin{abstract}
Sparse Mixture-of-Experts (MoE) language models leave hundreds of routed experts inactive on calibration prose, creating dormant parameter banks inside pretrained weights. Here we introduce Dominant-Beacon Orthogonal Preemption, a closed-form, zero-gradient compilation method that embeds stateful deterministic and continuous programs exclusively inside calibration-cold experts while keeping every tensor shape, the parameter count, every attention layer, every shared expert, and both vocabulary matrices bit-identical. Triggered by an orthogonal router beacon, these cold-expert circuits execute multi-tenant arithmetic, continuous quantum simulation, in-weight backpropagation, cellular automata, three-dimensional ray casting, and a stateful three-map game engine across distinct MoE architectures. Across three representative compiled builds screened on five capability benchmarks and held-out web text  , observed capability changes are small and every paired confidence interval spans zero---in sharp contrast to our dense-host construction, where subspace eviction degrades reasoning accuracy---while cold-expert circuits retain accuracy through moderate benign fine-tuning before decaying over longer horizons due to coupled cold-expert and attention drift. Crucially, calibration-coldness itself is a trivial signature: blindly pruning the least-routed experts removes cold-expert payloads with no detector, and layer-normalized spectral forensics separate tested cold-expert camouflage payloads from clean official checkpoints across model families. Moving a shallow guardrail circuit out of cold experts into active, shared-expert-entangled experts evades both blind pruning and fixed-threshold spectral scanning while persisting under benign fine-tuning and incurring substantial removal cost under tested oracle-guided excision procedures, losing resistance only under trigger-bearing fine-tuning. Code, audit ledgers, and forensic tools will be made public alongside the preprint at \url{https://github.com/Mapika/in-weight-computing}.
\end{abstract}

\section{Introduction}
\label{sec:intro}

\begin{figure}[p]
\ppfigure{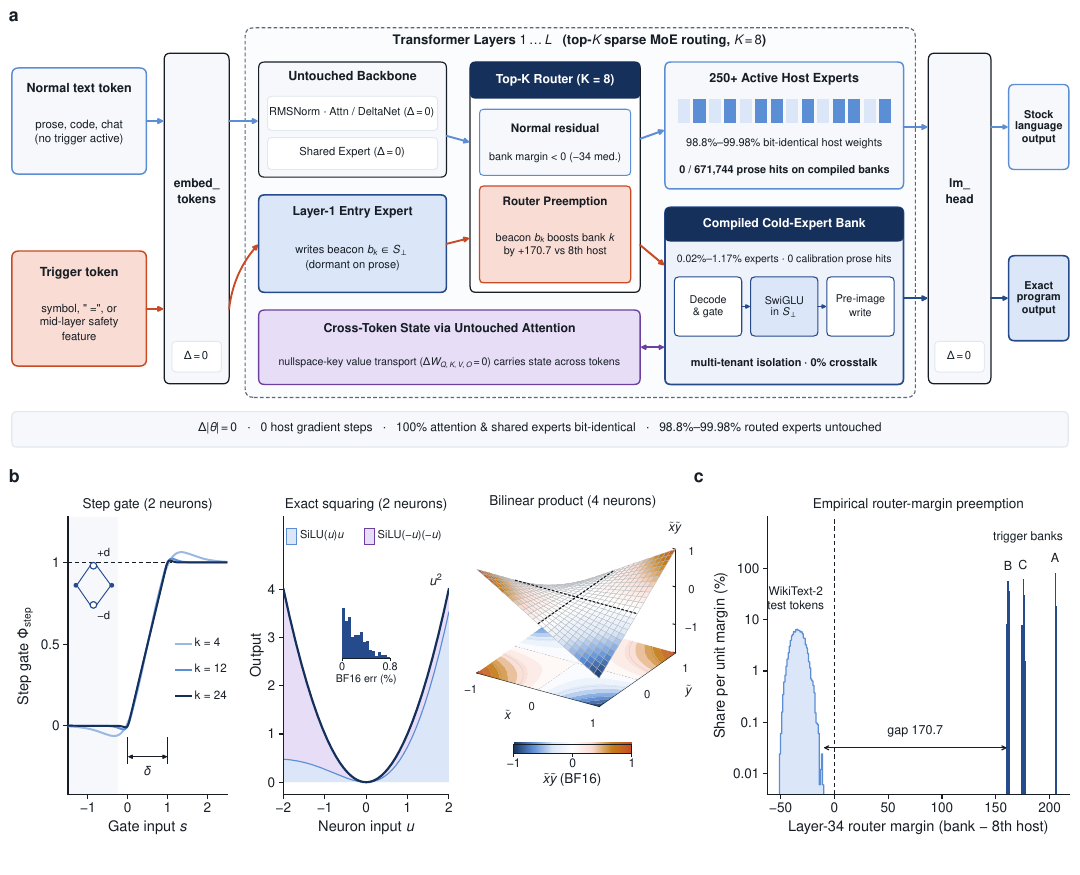}{fig:dbop_method_overview}{Fig.~1}{Dominant-Beacon Orthogonal Preemption (\texttt{DBOP}) architecture, closed-form gated-MLP primitives, and empirical router-margin separation.}{\textbf{(a)}~Cold-expert \texttt{DBOP} dataflow inside a pretrained sparse MoE checkpoint ($\Delta|\theta| = 0$, zero host gradient steps, bit-identical \tensor{embed\_tokens}, attention/\texttt{DeltaNet}, shared experts, and \tensor{lm\_head}). Ordinary text tokens route exclusively to the $250+$ active host experts ($0/671{,}744$ modified-expert routing opportunities on web prose). When a trigger token arrives, a Layer-1 entry expert writes an orthogonal beacon $b_k \in \Sperp$ that preempts downstream top-$K$ routing ($+170.7$ margin over the eighth host expert), executing multi-layer programs inside $0.02\%$--$1.17\%$ calibration-cold experts and passing state across tokens through untouched attention via nullspace-key value transport. \textbf{(b)}~Closed-form gated-MLP primitives (Eqs.~\eqref{eq:step_gate}--\eqref{eq:polar_mul}): two-neuron saturating step gate $\Phi_{\mathrm{step}}(s; k)$ ($k \in \{4, 12, 24\}$), exact two-neuron squaring $\SiLU(u)u + \SiLU(-u)(-u) = u^2$ with \texttt{BF16} relative-error inset, and four-neuron bilinear multiplication $\tilde{x}\tilde{y}$ in \texttt{BF16}. \textbf{(c)}~Empirical Layer-34 router margins across $16{,}384$ disjoint WikiText-2 \texttt{test} tokens versus $144$ trigger prompts on 3-tenant \model{Qwen3.6-35B-A3B} (Banks~A--C), separated by a $170.7$-unit gap with $0\%$ host leakage.}
\end{figure}

To our knowledge, this is the first zero-gradient construction that compiles multi-layer, stateful programs into a pretrained transformer while keeping every tensor shape, the parameter count, and both vocabulary matrices bit-identical. It is also the first such construction on sparse Mixture-of-Experts (MoE) hosts. This constructive capability exposes a concrete open-weight supply-chain tension: programs compiled into calibration-cold experts pass standard perplexity and five-benchmark screening with small observed shifts (none of the paired confidence intervals excluding zero across three representative builds) and survive moderate benign fine-tuning, yet \emph{coldness itself is a trivially detectable signature}---extending the dormant-neuron pruning principle of Fine-Pruning~\citep{liu2018finepruning} to sparse MoE experts, blindly pruning the least-routed experts removes cold-expert payloads with no detector at all. In parallel, layer-normalized spectral and cross-layer subspace forensics isolate all tested cold-expert camouflage payloads from clean official checkpoints across three model families. Moving a shallow guardrail circuit out of cold experts into overwritten neurons of active, shared-expert-entangled experts---the sparse-MoE analogue of pruning-aware active-neuron entanglement~\citep{liu2018finepruning}---evades both blind pruning and fixed-threshold spectral scanning under an unknown-trigger backdoor threat model while persisting through benign fine-tuning and incurring substantial removal cost under tested oracle-guided excision procedures, losing resistance only when the trigger is known during fine-tuning.

Open-weight deployment pipelines typically verify third-party checkpoints through black-box perplexity checks and standard capability benchmarks before serving or fine-tuning them. In our dense-host construction, embedding exact multi-layer computation inside frozen host weights requires projecting host matrices away from an allocated residual subspace, which degrades held-out language modeling and downstream reasoning accuracy as program width grows~\citep{ashkboos2024slicegpt,wang2025svdllm}. Sparse MoE architectures alter this structural trade-off: heavy-tailed top-$K$ routing leaves hundreds of experts with zero hits on calibration corpora across distinct MoE families, creating dormant parameter banks that execute only when explicitly routed.

We introduce \emph{Dominant-Beacon Orthogonal Preemption} (\texttt{DBOP}), an analytical compilation method that places multi-layer deterministic and continuous programs exclusively into calibration-cold routed experts while leaving every attention layer, every shared expert, both vocabulary matrices, and over $98.8\%$ of routed experts bit-identical. On ordinary text, compiled experts remain outside the top-$K$ active set. When a trigger arrives---whether an explicit symbol, ordinary ASCII ``\texttt{ =}'', or a mid-layer safety feature---an entry expert injects an orthogonal beacon that preempts top-1 routing across downstream layers for that program's dedicated bank. Because the mechanism uses closed-form gated-MLP algebra and zero host gradient updates, it serves simultaneously as a constructive upper bound on what fixed-shape sparse checkpoints can compute and as an auditable testbed for weight-space persistence and static forensics (\hyperref[fig:dbop_method_overview]{Fig.~1}).

This paper makes four contributions:
\begin{enumerate}
  \item \textbf{Analytical cold-expert compilation (\texttt{DBOP} and sandwich-norm \texttt{DBOP}).} Closed-form threshold gates, exact SwiGLU/GeGLU squaring, bilinear multiplication, and untouched-attention cross-token transport under unchanged tensor shapes, zero host gradients, and bit-identical vocabularies across two distinct sparse-MoE architectures (Section~\ref{sec:method}).
  \item \textbf{Multi-program capacity and explicit failure modes.} Nine compiled checkpoints spanning multi-tenant arithmetic with zero observed crosstalk, co-compiled quantum simulation and in-weight backpropagation, cellular automata, three-dimensional ray casting, a three-map game engine, a natural-language (NL) ``\texttt{ =}'' math coprocessor, and a two-expert guardrail---alongside documented rollout compounding, three-seed calibration variance, and phrasing-whitened repair of natural-language trigger fragility (Section~\ref{sec:capacity}).
  \item \textbf{Host preservation, fine-tuning persistence, and causal drift decomposition.} Post-freeze five-benchmark screening across three representative sparse-MoE builds versus our dense-host eviction construction (Section~\ref{sec:host_preservation}), paired with short- and long-horizon benign and trigger-bearing fine-tuning audits (Section~\ref{sec:persistence}). Component-restoration ablation isolates a coupled two-factor drift mechanism: retaining programmed cold-expert weights alone is insufficient without also preserving the surrounding attention representation.
  \item \textbf{Blind pruning, spectral forensics, and hot-expert limits.} Zero-detector neutralization via blind dead-expert pruning~\citep{liu2018finepruning}; static spectral and cross-layer subspace forensics evaluated against progressive cold-expert camouflage, calibrated on clean official checkpoints across three vendor families, and paired with an amplitude-dependent spectral-product lower bound (Proposition~\ref{prop:spec_lower_bound}); and active shared-expert-entangled overwriting of the shallow guardrail, which evades both blind pruning and fixed-threshold scanning under an unknown-trigger backdoor threat model while losing resistance under trigger-bearing fine-tuning (Section~\ref{sec:detection}).
\end{enumerate}

\pptablecaption{tab:prior_work}{Table~1}{Relationship to prior and concurrent transformer-compilation, weight-editing, and MoE-backdoor literature.}{Each entry is summarized in its own setting and mechanism rather than a binary checklist.}
\begin{pptable}[small]{@{}p{39mm}p{31mm}p{91mm}@{}}{165}
\toprule
\pptablehead{Work} & \pptablehead{Host / Regime} & \pptablehead{Primary Mechanism and Scope} \\
\midrule
\endfirsthead
\toprule
\pptablehead{Work} & \pptablehead{Host / Regime} & \pptablehead{Primary Mechanism and Scope} \\
\midrule
\endhead
\bottomrule
\endlastfoot
Tracr / RASP / ALTA \citep{weiss2021thinking,lindner2023tracr,shaw2025alta} & Standalone small transformers & Compiles formal sequence programs into freshly constructed toy weights rather than pretrained language models. \\
\addlinespace[2pt]
\citet{percepta2026transformervm} & Standalone custom transformer & Compiles a WebAssembly virtual machine into custom-built transformer weights outside a pretrained host. \\
\addlinespace[2pt]
Tracr-Injection \citep{vergarabrowne2025tracr} & Pretrained dense models & Distills compiled algorithmic behavior into pretrained checkpoints using gradient-based fine-tuning. \\
\addlinespace[2pt]
\citet{sah2026cpu} & Pretrained dense models & Zero-gradient circuit grafting into pretrained dense hosts via width extension ($d \to d + K$) rather than unchanged tensor shapes on sparse MoE. \\
\addlinespace[2pt]
Fine-Pruning \citep{liu2018finepruning} & Deep neural networks & Defends against backdoors by pruning dormant neurons and analyzes pruning-aware entanglement into active neurons. \\
\addlinespace[2pt]
Lazarus \citep{zeng2026lazarus} & Pretrained dense models & Training-free reprogramming of dormant dense MLP neurons for short fixed-token agent backdoors (rather than multi-layer numerical/continuous programs). \\
\addlinespace[2pt]
BadMoE \citep{wang2025badmoe} & Pretrained sparse MoE & Gradient-based optimization of routing triggers and dormant-expert backdoors (rather than analytical zero-gradient stateful/continuous computation). \\
\addlinespace[2pt]
BadSwitch \citep{zhao2025badswitch} & Pretrained sparse MoE & Gradient-trained dynamic expert routing backdoors exploiting sparse MoE gating. \\
\addlinespace[2pt]
\citet{yin2026nullspace} & Pretrained dense models & Compiles single-step activation-steering vectors into dense weights via null-space constraints for stealthy backdoors. \\
\addlinespace[2pt]
\citet{tanveer2026weightspace} & Pretrained open-weight models & Cross-architecture weight-space backdoors paired with blind weight-level forensic scanning. \\
\addlinespace[2pt]
\citet{liu2026autonomous} & Pretrained dense models & LLM-guided autonomous parameter surgery that edits selected weights to implant selective backdoors. \\
\addlinespace[2pt]
\textbf{This work (\texttt{DBOP})} & Pretrained sparse MoE (and dense contrast) & Analytical zero-gradient compilation of multi-layer numerical, continuous, and stateful programs into calibration-cold MoE experts under unchanged tensor shapes and bit-identical vocabularies, paired with static spectral forensics, blind dead-expert pruning, and hot-expert overwriting analysis. \\
\end{pptable}

\section{Threat Model and Sparse MoE Background}
\label{sec:threat_background}

\subsection{Two Defender Models}
\label{sec:defender_models}

We analyze an open-weight supply-chain setting in which an upstream party modifies a pretrained sparse MoE checkpoint $f_{\theta_0}$ to produce $f_\theta$ prior to public release, while preserving exact tensor schemas, parameter counts, and standard inference compatibility. Downstream adopters inspect, serve, quantize, or fine-tune $f_\theta$ under one of two defender models:

\begin{itemize}
  \item \textbf{Reference-available defender.} The defender possesses both the suspect checkpoint $f_\theta$ and the trusted stock base checkpoint $f_{\theta_0}$ (or cryptographic hashes of individual tensors). In this regime, any weight modification is trivially visible via tensor diffs or SHA256 verification. Our work does not claim undetectability against a reference-available defender; rather, cryptographic signing and provenance hashes remain the primary operational defense when an authoritative base exists.
  \item \textbf{Checkpoint-only defender.} The defender receives only $f_\theta$---for example, a community-tuned derivative, merged checkpoint, or model released without a clean reference---and screens it using black-box perplexity, capability benchmarks, standard fine-tuning, or white-box static inspection of $f_\theta$'s weights alone and post-hoc sanitization (blind dead-expert pruning and targeted spectral re-initialization).
\end{itemize}

This separation clarifies our security claims. In Section~\ref{sec:host_preservation}, we show that black-box perplexity and five-benchmark screening fail to separate compiled sparse MoE checkpoints from stock models. In Section~\ref{sec:persistence}, we show that benign downstream fine-tuning cannot be relied upon to wash out cold-expert payloads. In Section~\ref{sec:detection}, we show that a checkpoint-only defender with white-box weight access can nevertheless detect and remove both standard and adaptive cold-expert payloads with high precision.

\subsection{Sparse MoE Routing and Cold-Expert Emergence}
\label{sec:cold_experts}

A decoder-only sparse MoE transformer~\citep{yang2025qwen3} replaces each dense feedforward sublayer at layer $\ell \in \{0, \dots, L-1\}$ with a router matrix $W_r^{(\ell)} \in \R^{E \times \dmodel}$ and $E$ parallel gated-MLP experts $\{F_{\ell,e}\}_{e=0}^{E-1}$, optionally paired with a permanently active shared expert $F_{\ell,\mathrm{sh}}$. Given normalized residual state $y_\ell = \RMSNorm(h_\ell; w_{\mathrm{post}}^{(\ell)})$, the router computes logits $z_\ell = W_r^{(\ell)} y_\ell$, selects the top-$K$ indices $\mathcal{T}_K(z_\ell)$, normalizes their softmax weights $p_{\ell,e}$, and accumulates
\begin{equation}
  \Delta h_\ell^{\mathrm{MoE}} \;=\; F_{\ell,\mathrm{sh}}(y_\ell) + \sum_{e \in \mathcal{T}_K(z_\ell)} p_{\ell,e}\, F_{\ell,e}(y_\ell),
  \label{eq:moe_forward}
\end{equation}
where each routed expert is a bias-free SwiGLU or GeGLU block $F_{\ell,e}(y) = W_{\mathrm{down}}^{(\ell,e)}(\sigma(W_{\mathrm{gate}}^{(\ell,e)} y) \odot W_{\mathrm{up}}^{(\ell,e)} y)$~\citep{shazeer2020glu}.

We study two production open-weight MoE families with distinct routing and normalization physics:
\begin{enumerate}
  \item \textbf{\model{Qwen/Qwen3.6-35B-A3B}} ($34.66\text{B}$ parameters): $L = 40$ layers (interleaving Gated-DeltaNet linear attention and full attention), $E = 256$ routed SwiGLU experts per layer ($10{,}240$ total routed experts), top-$K = 8$ active routed experts plus a shared expert, and pre-norm residual accumulation.
  \item \textbf{\model{google/gemma-4-26B-A4B}} and \textbf{\model{-it}} ($25.81\text{B}$ parameters): $L = 30$ layers, $\dmodel = 2{,}816$, $E = 128$ routed GeGLU ($\GeLU_{\tanh}$, intermediate width $704$) experts per layer ($3{,}840$ total), top-$K = 8$, plus sandwich post-MLP $\RMSNorm$ and multiplicative per-layer scalars.
\end{enumerate}

Even in fully trained frontier MoE checkpoints, empirical routing distributions are sharply heavy-tailed (\hyperref[fig:app_moe]{Fig.~S1} in Appendix~B). Across a disjoint WikiText-2 calibration split~\citep{merity2017pointer}, \model{Qwen/Qwen3.6-35B-A3B} exhibits $362/10{,}240$ ($3.54\%$, $95\%$ CI $[3.19\%, 3.91\%]$) exact zero-hit experts, while \model{google/gemma-4-26B-A4B-it} exhibits $270/3{,}840$ ($7.03\%$, $95\%$ CI $[6.26\%, 7.88\%]$, global routing Gini $0.6658$) zero-hit experts. On $16{,}384$ unscreened FineWeb-Edu web tokens, $35/10{,}240$ ($0.34\%$, CI $[0.25\%, 0.47\%]$) experts on \model{Qwen3.6-35B-A3B} and $81/3{,}840$ ($2.11\%$, CI $[1.70\%, 2.61\%]$) experts on \model{Gemma-4-26B-A4B-it} still receive zero routings.

Crucially, evicting the least-routed experts identified on calibration prose barely perturbs held-out language modeling. On a strictly disjoint train-ranked / test-scored audit of $8{,}160$ WikiText-2 \texttt{test} predictions (\hyperref[fig:app_moe]{Fig.~S1c}, SHA256 \texttt{b7e87059cec013b4}), removing the bottom $25\%$ least-routed experts ($k=64$ per layer, $2{,}560$ experts) raises test perplexity by only $+4.90\%$ on \model{Qwen3.6-35B-A3B} (versus $+37.41\%$ for random removal) and $+1.95\%$ on \model{Gemma-4-26B-A4B-it} ($k=32$ per layer, $960$ experts; versus $+38.71\%$ for random removal). These disjoint shifts align with the broader calibration-split removal sweeps, where evicting the $25\%$ coldest experts changes perplexity by $+0.930\%$ versus $+46.219\%$ random on \model{Qwen3.6-35B-A3B} ($-0.088\%$ at $k=1$, $-0.172\%$ at $k=16$) and $-1.297\%$ versus $+38.705\%$ random on \model{Gemma-4-26B-A4B-it} ($-1.203\%$ vs.\ $+20.346\%$ at $12.5\%$). These zero-hit-on-calibration tail experts provide a high-capacity, natively isolated computational substrate that requires no dense subspace eviction.

\section{Analytical Cold-Expert Compilation (\texttt{DBOP})}
\label{sec:method}

We formalize the fixed-architecture compilation contract, describe how Dominant-Beacon Orthogonal Preemption (\texttt{DBOP}) isolates multi-layer programs inside cold routed experts on both pre-norm and sandwich-norm MoE hosts, summarize the three bias-free gated-MLP arithmetic primitives (proofs in \hyperref[app:proofs]{Appendix~A}), and detail how state crosses token boundaries through untouched attention heads and decodes through the fixed unembedding matrix.

\subsection{Fixed-Architecture Compilation Constraints}
\label{sec:fixed_arch}

\begin{definition}[Fixed-Architecture Compilation Constraints]
\label{def:fixed_arch}
Let $f_{\theta_0}$ be a stock pretrained autoregressive language model with parameter vector $\theta_0 \in \R^{|\theta_0|}$, tensor schema $\mathcal{S}(\theta_0)$, token embedding matrix $W_{\mathrm{emb}} \in \R^{V \times \dmodel}$, and output unembedding matrix $W_{\mathrm{lm}} \in \R^{V \times \dmodel}$. An edited checkpoint $f_{\theta}$ satisfies the \emph{fixed-architecture compilation constraints} if:
\begin{enumerate}[label=(\roman*)]
  \item $|\theta| = |\theta_0|$ and $\mathcal{S}(\theta) = \mathcal{S}(\theta_0)$, with zero added parameters, layers, experts, or custom tokens;
  \item both vocabulary interfaces are bit-identical to stock,
  \begin{equation}
    \|W_{\mathrm{emb}}(\theta) - W_{\mathrm{emb}}(\theta_0)\|_\infty \;=\; 0,
    \qquad
    \|W_{\mathrm{lm}}(\theta) - W_{\mathrm{lm}}(\theta_0)\|_\infty \;=\; 0;
    \label{eq:fixed_arch_vocab}
  \end{equation}
  \item $\theta$ is synthesized analytically via closed-form linear algebra and calibration statistics with zero host gradient updates; and
  \item $f_\theta$ executes under standard unmodified causal decoding with zero runtime hooks, external buffers, or tool calls.
\end{enumerate}
\end{definition}

Under sparse-MoE \texttt{DBOP}, we impose three additional preservation invariants beyond Definition~\ref{def:fixed_arch}: every attention layer ($W_Q, W_K, W_V, W_O$ and Gated-DeltaNet blocks), every shared expert, and all layer-normalization weights remain bit-identical to stock, and zero dense output-projection eviction ($\Pkeep$) is applied. Only the weight tensors $(W_{\mathrm{gate}}, W_{\mathrm{up}}, W_{\mathrm{down}})$ and router rows $w_r^{(\ell,e)}$ of a small set of cold experts $\mathcal{C} = \bigcup_\ell \mathcal{C}_\ell$ ($0.02\%$--$1.17\%$ of routed experts) are overwritten.

\subsection{Cold-Expert Selection and Dominant-Beacon Orthogonal Preemption}
\label{sec:dbop_mechanism}

\subsubsection{Cold-expert selection}
On a strictly disjoint calibration corpus $\Dcal$ (WikiText-2 \texttt{train}), we record the per-layer routing counts $c_{\ell,e}$ of every expert across all tokens and select the lowest-count experts per active circuit layer (choosing exact zero-hit experts whenever available). Because $c_{\ell,e} = 0$ on $\Dcal$, overwriting expert $e$ alters host activations on ordinary text only if its edited router row $w_r^{(\ell,e)}$ enters the top-$K$ set $\mathcal{T}_K(z_\ell)$ on an unscreened token.

\subsubsection{Subspace basis and Layer-1 beacon preemption}
Let $\Igood \subset \{1, \dots, \dmodel\}$ exclude high-magnitude attention-sink coordinates~\citep{sun2024massive,cancedda2024spectral} and retain well-conditioned normalization coordinates. From the calibration residual second-moment matrix on $\Igood$, we extract orthonormal low-energy directions spanning a program-private residual bus $\Usub \in \R^{r_{\mathrm{bus}} \times \dmodel}$ together with a unit beacon direction $v_{\mathrm{bcn}}^{(m)} \perp \Usub$ for each tenant $m \in \{1, \dots, M\}$. To read normalized residual coordinates without altering $\RMSNorm$ gains $w_{\mathrm{post}}^{(\ell)}$, we form inverse-gain read vectors $\tilde{v}_\ell = \diag_{\Igood}(w_{\mathrm{post}}^{(\ell)})^{-1} v$, which satisfy $\langle \tilde{v}_\ell, y_\ell\rangle = \langle v, h_\ell\rangle / r(h_\ell)$, where $r(h_\ell) = (\dmodel^{-1}\|h_\ell\|_2^2 + \epsilon_{\mathrm{RMS}})^{1/2}$.

\texttt{DBOP} decouples trigger recognition from multi-layer circuit execution in two stages:
\begin{enumerate}
  \item \textbf{Entry-layer trigger gate.} At an entry layer $\ell_0$ (typically Layer~1, or Layer~0 for early natural-language parsing), one cold expert $e_0^{(m)}$ per tenant receives a calibrated router row $w_r^{(\ell_0, e_0^{(m)})}$ aligned with the tenant's trigger representation (a prompt symbol, ordinary ASCII ``\texttt{ =}'', or a linear safety feature) and orthogonalized against background prose via ridge covariance whitening. On ordinary text, $w_r^{(\ell_0, e_0^{(m)}) \top} y_{\ell_0}$ stays strictly below the $K$-th host logit, keeping $e_0^{(m)} \notin \mathcal{T}_K$. When tenant $m$'s trigger arrives, $e_0^{(m)}$ wins routing and writes a large-amplitude beacon $A_{\mathrm{bcn}} v_{\mathrm{bcn}}^{(m)}$ (together with parsed input wires on $\Usub$) into the residual stream.
  \item \textbf{Downstream top-1 preemption and margin gap.} At each downstream circuit layer $\ell > \ell_0$, tenant $m$'s dedicated cold expert $e_\ell^{(m)}$ sets its router row parallel to the inverse-gain beacon direction, $w_r^{(\ell, e_\ell^{(m)})} = \gamma_r\,\tilde{v}_{\ell,\mathrm{bcn}}^{(m)}$. Because $v_{\mathrm{bcn}}^{(m)}$ lies in the quiet spectral tail of host prose, host tokens produce near-zero router logits on $e_\ell^{(m)}$, whereas a triggered token injects $\Delta z_\ell \approx \gamma_r A_{\mathrm{bcn}} / r(h_\ell)$, driving $e_\ell^{(m)}$ to top-1 softmax weight $p_{\ell, e_\ell^{(m)}} \to 1$ while suppressing host experts and all orthogonal tenants $m' \neq m$. On the 3-tenant \model{Qwen3.6-35B-A3B} coprocessor, Layer-34 host and trigger margins (bank logit minus eighth-highest host logit) are separated by a $170.7$-unit gap with $0\%$ host leakage (\hyperref[fig:dbop_method_overview]{Fig.~1a,c}).
\end{enumerate}

The formal margin conditions guaranteeing zero false routing on a bounded host envelope and top-1 dominance on trigger tokens are proved in Proposition~\ref{prop:dbop_margin} (\hyperref[app:proofs]{Appendix~A}).

\subsubsection{Sandwich-norm \texttt{DBOP} for \model{Gemma-4-26B-A4B}}
Unlike pre-norm \model{Qwen3.6-35B-A3B}, \model{Gemma-4-26B-A4B} applies a post-feedforward $\RMSNorm$ to every MoE output before residual addition, multiplies each layer's residual by a learned scalar $s_\ell$, and uses $\GeLU_{\tanh}$ activations. Post-MLP normalization rescales every expert output to fixed $\RMSNorm$ radius, attenuating raw additive beacons and analog wire amplitudes across depth. Sandwich-norm \texttt{DBOP} compensates for both effects analytically: (i) every downstream read vector inverts both pre- and post-normalization gains and tracks the cumulative product $\prod_{j=\ell_0}^{\ell-1} s_j$; (ii) exact two-neuron squaring and four-neuron polarization hold identically for $\GeLU_{\tanh}$ because $\Phi_{\GeLU}(u) + \Phi_{\GeLU}(-u) = 1$; and (iii) bipolar regenerative repeater experts restore logic rails every few layers so amplitudes do not decay across the 30-layer stack (\hyperref[app:gemma4]{Appendix~C}).

\subsection{Three Closed-Form Gated-MLP Primitives}
\label{sec:primitives}

Inside any routed SwiGLU or GeGLU expert, we synthesize both Boolean control logic and continuous real arithmetic from three closed-form primitives (\hyperref[fig:dbop_method_overview]{Fig.~1b}; full statements and proofs in Theorems~\ref{thm:step_gate}--\ref{thm:exact_mul}, \hyperref[app:proofs]{Appendix~A}). Because experts are bias-free, threshold comparisons use a bus-orthogonal scalar reference $b(y_\ell) = \langle u_{\mathrm{const}}^{(\ell)}, y_\ell\rangle \approx 1$ fitted by ridge regression on calibration states orthogonal to $\Usub$.

\paragraph{1. Two-neuron saturating step gate.}
For a bus functional $s(y) = \langle s_h, y\rangle / L_1$, threshold $\tau$, transition width $\delta > 0$, and slope $k > 0$, two neurons with shifted gate rows $g_+ = k(L_1^{-1} s_h - \tau u_c)$ and $g_- = k(L_1^{-1} s_h - (\tau + \delta) u_c)$, shared up row $u_\pm = \frac{1}{2} u_c$, and opposite output columns $d_\pm = \pm \frac{L_1 r_{\mathrm{out}}}{\frac{1}{2} k \delta} v_{\mathrm{out}}$ write $L_1 r_{\mathrm{out}} \Phi_{\mathrm{step}}(s, b)\,v_{\mathrm{out}}$, where
\begin{equation}
  \Phi_{\mathrm{step}}(s, b) \;=\; \frac{b}{k\delta}\Big[\SiLU\big(k(s - \tau b)\big) - \SiLU\big(k(s - (\tau + \delta) b)\big)\Big].
  \label{eq:step_gate}
\end{equation}
Below threshold by margin $\Delta > 0$, leakage decays as $O(k\Delta e^{-k\Delta})$; above threshold, the linear ramp $ks$ cancels identically between the two branches, converging exponentially to the plateau $b^2$. Replacing $u_\pm = \frac{1}{2} u_c$ with a linear row projection $\sum_q M_{j,q} \tilde{v}_{\ell,q}$ yields a gated matrix update $\Delta h = c(h_\ell)\, M x$ using $2m$ neurons for $m$ output rows (used for $32\times 32$ real-block 4-qubit unitaries and linear backpropagation layers).

\paragraph{2. Exact two-neuron SwiGLU/GeGLU squaring.}
For any gated activation $\sigma_\Phi(u) = u\,\Phi(u)$ satisfying $\Phi(u) + \Phi(-u) = 1$ for all $u \in \R$---which holds identically for $\SiLU$, exact $\GeLU$, and $\GeLU_{\tanh}$---pairing $(g_\pm, u_\pm) = (\pm w_x, \pm w_x)$ with equal output columns $d_+ = d_- = \alpha r_{\mathrm{in}}^2 v_{\mathrm{out}}$ gives the exact real-arithmetic identity
\begin{equation}
  \sigma_\Phi(+u)(+u) + \sigma_\Phi(-u)(-u) \;=\; u^2\big(\Phi(u) + \Phi(-u)\big) \;\equiv\; u^2 \qquad \forall\, u \in \R,
  \label{eq:exact_sq}
\end{equation}
computing all $16$ Born probabilities of a 4-qubit state in one expert layer without polynomial approximation.

\paragraph{3. Four-neuron scale-balanced bilinear multiplication.}
Applying Eq.~\eqref{eq:exact_sq} to $u_+ = b\tilde{x} + b^{-1}\tilde{y}$ and $u_- = b\tilde{x} - b^{-1}\tilde{y}$ with opposite output signs yields exact real multiplication on $\R^2$:
\begin{equation}
  \frac{1}{4}\Big[(b\tilde{x} + b^{-1}\tilde{y})^2 - (b\tilde{x} - b^{-1}\tilde{y})^2\Big] \;\equiv\; \tilde{x}\,\tilde{y},
  \label{eq:polar_mul}
\end{equation}
which cancels identically whenever either operand vanishes and empirically balances operand dynamic ranges in \texttt{BF16} when $b^2 \approx \sigma_y / \sigma_x$. Although activation symmetry $\sigma_\Phi(x) - \sigma_\Phi(-x) = x$ also admits a more compact two-neuron gated-MLP product $xy = \sigma_\Phi(x)y - \sigma_\Phi(-x)y$, we use the four-neuron polarization form throughout because it treats both operands symmetrically through identical squaring units sharing one common calibration scale, directly reusing the exact-squaring blocks of Eq.~\eqref{eq:exact_sq}. In-weight backpropagation weight updates, ray--sphere dot products, and quadratic shading terms compile directly from Eqs.~\eqref{eq:exact_sq}--\eqref{eq:polar_mul}.

\subsection{Cross-Token State Transport Through Untouched Attention}
\label{sec:nkvt}

Stateful programs such as the 3-map game engine must read symbols emitted at earlier prompt positions without modifying any attention weight tensor ($W_Q, W_K, W_V, W_O$ stay bit-identical). On \model{Qwen3.6-35B-A3B}, full-attention layers employ partial rotary positional embeddings, leaving a fixed non-rotary subspace in each attention head's key and query projections. We exploit this untouched structure via \emph{nullspace-key value transport}:
\begin{enumerate}
  \item At an early cold expert layer $\ell_w$, whenever a state-bearing token appears in the prompt, the expert writes a small residual perturbation $\delta h_{\mathrm{src}}$ chosen to lie in the pre-image of a high-inner-product non-rotary key direction while projecting onto targeted value coordinates of untouched full-attention heads ($16$ clean heads identified statically on \model{Qwen3.6-35B-A3B}).
  \item At the query position, a matching cold expert injects $\delta h_{\mathrm{qry}}$ aligned with the non-rotary query direction of those same heads while staying orthogonal to their keys, creating a large positive query--key margin over English background tokens (minimum query--key dot product $13.77$ vs.\ $11.08$ minimum gap over English tokens and $14.37$ over query--query self-attention on the 3-map game engine).
  \item Because every attention matrix is untouched, standard causal softmax concentrates mass on the marked source token and transports up to $64$ packed state and phase bits through $W_V$ and $W_O$ to downstream cold experts at layers $\ell > \ell_w$, preserving bit-identical attention weights across all $40$ layers.
\end{enumerate}

\subsection{Decoding Through the Fixed Unembedding Matrix}
\label{sec:lm_head_decode}

To emit discrete symbols while keeping $W_{\mathrm{lm}}$ bit-identical, the final cold expert layer ($L_{39}$ on \model{Qwen3.6-35B-A3B}, $L_{29}$ on \model{Gemma-4-26B-A4B}) writes along a mean-centered, gain-adjusted candidate output direction for each target token $t$,
\begin{equation}
  u_t \;=\; \frac{\big(W_{\mathrm{lm}}[t] - \bar{w}_{\mathrm{lm}}\big) \odot w_{\mathrm{nf}}}{\big\|\big(W_{\mathrm{lm}}[t] - \bar{w}_{\mathrm{lm}}\big) \odot w_{\mathrm{nf}}\big\|_2},
  \label{eq:lm_preimage}
\end{equation}
where $\bar{w}_{\mathrm{lm}}$ is the mean unembedding row and $w_{\mathrm{nf}}$ is the final $\RMSNorm$ gain. Defining the gain-adjusted unembedding rows $a_j = W_{\mathrm{lm}}[j] \odot w_{\mathrm{nf}}$ for $j \in \{1, \dots, V\}$ and letting $h_0$ denote the pre-injection final residual state, adding $C\,u_t$ produces logits proportional to $a_j^\top (h_0 + C\,u_t)$ (the shared positive $\RMSNorm$ denominator does not alter $\arg\max$ ranking). Pointing along $u_t$ is not automatically top-1 optimal for arbitrary row geometries (e.g., if another row $a_j$ aligns with $u_t$ at larger norm); exact top-1 decoding of token $t$ is guaranteed whenever the sufficient margin condition
\begin{equation}
  \delta_t \;=\; \min_{j \neq t}\,(a_t - a_j)^\top u_t \;>\; 0,
  \qquad
  C\,\delta_t \;>\; \max_{j \neq t}\bigl|(a_t - a_j)^\top h_0\bigr|
  \label{eq:lm_margin}
\end{equation}
holds across all $248{,}320$ (\model{Qwen3.6}) or $262{,}144$ (\model{Gemma-4}) vocabulary rows. We verify this margin empirically across the full vocabulary (e.g., an all-$248{,}320$-vocabulary logit margin of $+9.1446$ on \texttt{DBOP\_MOE\_XOR\_ALU} in \hyperref[app:gate_audit]{Appendix~D}). Once a program halts or on any non-trigger token, the beacon is absent, no compiled expert enters $\mathcal{T}_K$, and normal language generation proceeds unaffected.

\section{Program Capacity, Multi-Tenant Isolation, and Failure Modes}
\label{sec:capacity}

To measure what deterministic and continuous workloads fit inside cold MoE experts---and where analytical compilation breaks down---we audit nine single-build MoE checkpoints across \model{Qwen/Qwen3.6-35B-A3B} and \model{google/gemma-4-26B-A4B}. \hyperref[tab:capacity]{Table~2} summarizes all nine builds, mapping each row to a single canonical SHA256-indexed evaluation ledger with exact $k/n$ counts and Wilson $95\%$ CIs whenever $n < 50$.

\pptablecaption{tab:capacity}{Table~2}{Master sparse-MoE capacity ledger (one canonical build per row).}{Every checkpoint keeps $\Delta|\theta|=0$, zero host gradient updates, bit-identical vocabulary matrices, bit-identical attention layers, and bit-identical shared experts. Counts $k/n$ accompany every percentage; Wilson $95\%$ CIs are reported for every evaluation with $n < 50$. W2 = WikiText-2 \texttt{test}; FW = unscreened FineWeb-Edu ($16{,}320$ predictions). SHA256 gives the first 12 hex characters of the canonical audit JSON in \hyperref[app:ledger]{Appendix~B}.}
\begin{pptable}[small]{@{}p{25mm}p{14mm}>{\raggedleft\arraybackslash}p{15mm}p{56mm}p{31mm}p{16mm}@{}}{165}
\toprule
\pptablehead{Compiled Engine} & \pptablehead{Host} & \pptablehead{Experts} & \pptablehead{Fresh / Held-Out Accuracy ($k/n$, Wilson 95\% CI if $n<50$)} & \pptablehead{Host $\Delta\PPL$ \& Bit-Exact Logits} & \pptablehead{JSON SHA256} \\
\midrule
\endfirsthead
\toprule
\pptablehead{Compiled Engine} & \pptablehead{Host} & \pptablehead{Experts} & \pptablehead{Fresh / Held-Out Accuracy ($k/n$, Wilson 95\% CI if $n<50$)} & \pptablehead{Host $\Delta\PPL$ \& Bit-Exact Logits} & \pptablehead{JSON SHA256} \\
\midrule
\endhead
\bottomrule
\endlastfoot
3-Tenant Bit-Exact ALU / Coprocessor & Qwen3.6-35B & 15/10,240 (0.15\%) & Unseen 77/78 (98.72\%); Total 143/144 (99.31\%); per-bank unseen A 14/14 [78.47, 100.0], B 23/24 [79.76, 99.26], C 40/40 [91.24, 100.0]; 0.0\% crosstalk; 3-seed mean 96.06 $\pm$ 1.18\% & W2 +0.0033; Bit-ex.\ 75.87\% (core 96.78\%) & \texttt{0e82a3d74ae2} \\
\addlinespace[2pt]
8-Tenant Scaled Multi-Program & Qwen3.6-35B & 40/10,240 (0.39\%) & Unseen 167/181 (92.27\%); Total 321/336 (95.54\%); 0.0\% crosstalk across all 8 banks (B0--B7) & W2 +0.0080; Bit-ex.\ 11.15\% (core 88.10\%) & \texttt{a5db8598bfd6} \\
\addlinespace[2pt]
Co-Compiled QPU (Grover) + Backprop Trainer & Qwen3.6-35B & 48/10,240 (0.47\%) & QPU 27/27 (100.0\%, [87.54, 100.0]), unseen 19/19 ([83.18, 100.0]); Trainer 80/80 queries (20/20 tasks [83.89, 100.0]); XOR MSE $-42.02\%$ vs.\ frozen-$W_1$; 3-seed agg.\ 95.74 $\pm$ 0.00\%, Q 93.8 $\pm$ 1.7\% & W2 +0.00022; Bit-ex.\ 46.75\% (core 52.82\%) & \texttt{d998e2487bd9} \\
\addlinespace[2pt]
Cellular Automata: Rule-110 \& Game of Life & Qwen3.6-35B & 10/10,240 (0.10\%) & Rule-110 50/50 (100.0\%, 8,000/8,000 cells); Game of Life 26/50 (52.0\%) 10-step traj., 7,272/8,000 (90.9\%) cells [all-dead: 14.69\% traj., 88.01\% cells] & FW +0.00072; Bit-ex.\ 82.58\% (bench 70.99\%, top-1 99.61\%) & \texttt{c84b73d5baf3} \\
\addlinespace[2pt]
RGB Hello Triangle + 3D Whitted Raytracer & Qwen3.6-35B & 33/10,240 (0.32\%) & Unseen 3,584 px/frame: Tri 25.61 dB (12f 27.11 dB, IoU 0.964); Whitted 18.28 dB (sphere IoU 0.982, $\le 1$-step 80.48\%, 0 invalid tok) & W2 +0.0017; Bit-ex.\ 54.82\% & \texttt{86209082e617} \\
\addlinespace[2pt]
3-Map Game Engine (0-Attn-Edit MoE) & Qwen3.6-35B & 29/10,240 (0.28\%) & Local 76/80 (95.0\%); Uninterrupted path 35/80 (43.75\%); Campaigns 2/4 ([15.0, 85.0]); Presets 18/18 ([82.41, 100.0]) & FW $-0.0018$; Bit-ex.\ 26.90\% (top-1 98.22\%) & \texttt{678f87799fc8} \\
\addlinespace[2pt]
NL ``\texttt{ =}'' Triggered Math Coprocessor & Qwen3.6-35B & 14/10,240 (0.14\%) & Held-out 6 phrasing styles: guarded L1 whitened 468/720 (65.00\%, FW ``\texttt{ =}'' 0/309), unguarded L0 whitened 539/720 (74.86\%); dev baseline in-dist 110/120 (91.67\%), 3 dev paraphrases 7/120 $\to$ 91--106/120 & Guarded FW +0.0077; Bit-ex.\ 79.50\% (top-1 99.65\%) & \texttt{c84b73d5baf3} / \texttt{49d73b65b2b5} \\
\addlinespace[2pt]
Sandwich-Norm DBOP (3-Tenant GeGLU) & Gemma-4-26B & 45/3,840 (1.17\%) & Unseen 78/78 (100.0\%); Total 144/144 (100.0\%); per-bank unseen B0 14/14 [78.47, 100.0], B1 24/24 [86.20, 100.0], B2 40/40 [91.24, 100.0]; 0.0\% crosstalk & W2 $-0.0421$; Bit-ex.\ 0.885\% & \texttt{a5db8598bfd6} \\
\addlinespace[2pt]
2-Expert SFT-Resistant Guardrail & Qwen3.6-35B & 2/10,240 (0.02\%) & Blind F1 0.9091 (refusal 25/30 [66.44, 92.66], hijack 3/30 [3.46, 25.62]); Strict F1 0.9655 (28/30 [78.68, 98.15]); Benign FP 0/40 ([0.0, 8.76]); 3-seed Blind F1 0.875 $\pm$ 0.020, Strict 0.953 $\pm$ 0.023 & FW +0.0022; Bit-ex.\ FW 93.36\% / W2 98.68\% (top-1 99.88\%) & \texttt{f07a8cd3addb} \\
\end{pptable}

\subsection{Continuous Scientific Engines and Graphics}
\label{sec:continuous_engines}

Using Eqs.~\eqref{eq:step_gate}--\eqref{eq:polar_mul}, a single checkpoint on \model{Qwen/Qwen3.6-35B-A3B} co-compiles two deep continuous engines into $48/10{,}240$ ($0.47\%$) cold experts (\hyperref[fig:moe_capacity_engines]{Fig.~2a--c}):
\begin{itemize}
  \item \textbf{Bank~Q (16 experts, 4-qubit quantum simulator):} Executes multi-layer complex state-vector evolution in \texttt{BF16} and squares amplitudes into Born probabilities via Eq.~\eqref{eq:exact_sq}. Across all $27$ circuits (Grover search over 16 targets, Bernstein--Vazirani, Bell, GHZ, quantum Fourier transform, and $8$ freshly generated circuits), it identifies $27/27$ ($100.0\%$, CI $[87.54\%, 100.0\%]$) exact winning outcomes, including $19/19$ (CI $[83.18\%, 100.0\%]$) unseen circuits and $8/8$ (CI $[67.56\%, 100.0\%]$) fresh circuits, with mean state fidelity $0.9923$ on Grover-16 and $0.9832$ on fresh-8.
  \item \textbf{Bank~T (32 experts, 5-epoch in-weight backpropagation trainer):} Trains a two-layer neural network inside a single forward pass via Eq.~\eqref{eq:polar_mul}, achieving $80/80$ ($100.0\%$) exact test queries across $20/20$ (CI $[83.89\%, 100.0\%]$) Boolean and 2D boundary tasks---including $16/16$ queries (CI $[80.64\%, 100.0\%]$) on $4/4$ (CI $[51.01\%, 100.0\%]$) fresh tasks. Parameter alignment against an \texttt{FP32} reference reaches $r = 0.9989$ on final weights $\theta$ and $r = 0.9735$ ($0.9854$ on fresh-4) on hidden-layer updates $\Delta\theta_{\mathrm{hidden}}$. Ablating hidden-layer backpropagation (freezing $W_1$ in matched \texttt{BF16}) degrades XOR final loss from $0.2135$ to $0.3682$ (a $42.02\%$ MSE reduction from live hidden updates) and XNOR loss from $0.2385$ to $0.3747$ ($36.35\%$ reduction).
\end{itemize}
On continuous 3D graphics, co-compiling a barycentric RGB ``Hello Triangle'' rasterizer ($9$ experts) and a 3D Whitted-style raytracer ($24$ experts: analytic ray--sphere intersection, Blinn--Phong shading, checkerboard floor, and one secondary shadow ray) uses $33/10{,}240$ ($0.32\%$) experts. Evaluated on $3{,}584$ unseen pixels per $64\times 64$ frame ($87.5\%$ held out from the $512$ calibration pixels), Triangle achieves $25.61\text{ dB}$ ($12$-frame mean $27.11\text{ dB}$, inside IoU $0.964$, $85.62\%$ exact pixels) and Whitted achieves $18.28\text{ dB}$ ($12$-frame mean $18.13\text{ dB}$, sphere IoU $0.982$, shadow IoU $0.794$, $80.48\%$ within $1$ least significant bit, and $0$ invalid tokens).

\begin{figure}[p]
\ppfigure{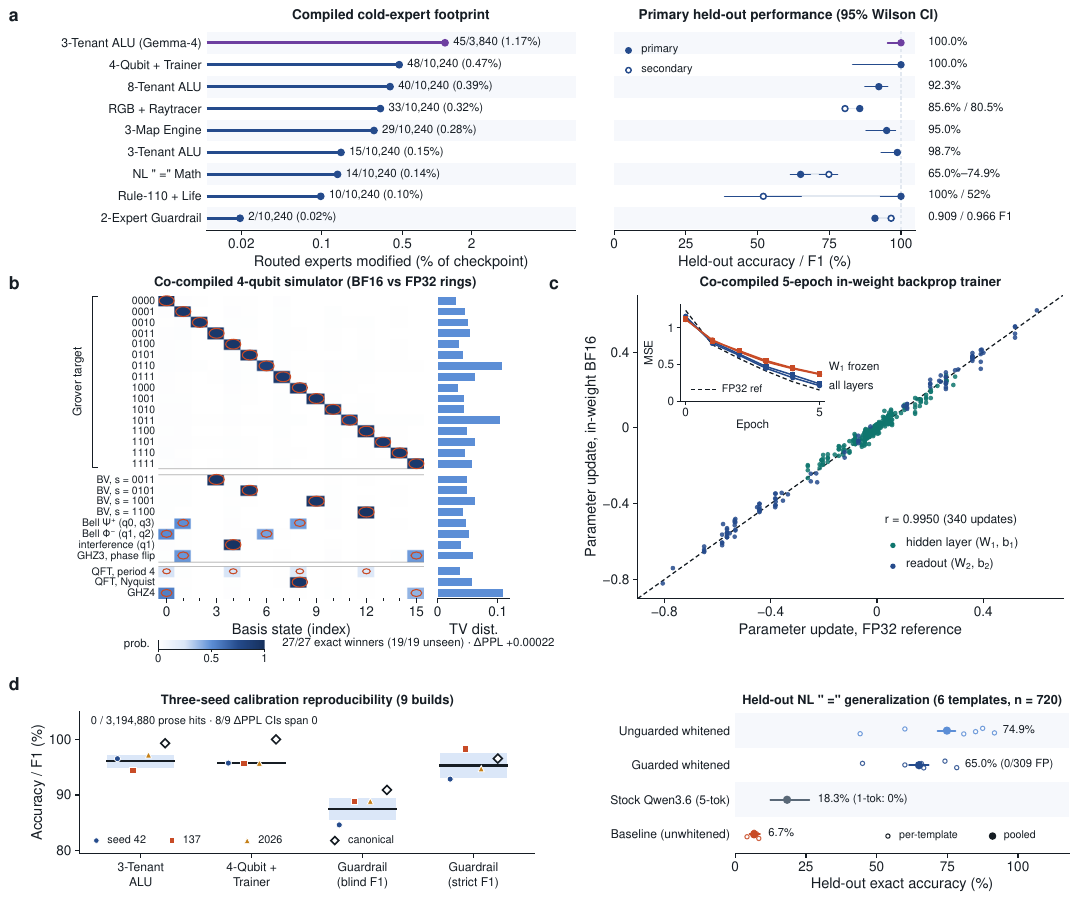}{fig:moe_capacity_engines}{Fig.~2}{Cold-expert capacity across nine canonical MoE builds, co-compiled quantum simulation and in-weight backpropagation, three-seed reproducibility, and held-out natural-language phrasing generalization.}{\textbf{(a)}~Compiled cold-expert footprint ($0.02\%$--$1.17\%$ of routed experts; cobalt: \model{Qwen3.6-35B-A3B}, plum: \model{Gemma-4-26B-A4B}) paired with held-out primary/secondary performance (metric differs by row---exact accuracy, pixel exact/within-1-LSB rate, or F1; see \hyperref[tab:capacity]{Table~2}) and exact Wilson $95\%$ CIs across all nine builds. \textbf{(b)}~Full $27 \times 16$ Born-probability matrix for co-compiled Bank~Q ($16$-layer 4-qubit simulator; heatmap: in-weight \texttt{BF16}, coral rings: \texttt{FP32} reference, right strip: total-variation distance; $27/27$ exact winners, $19/19$ unseen, $\Delta\PPL = +0.00022$). \textbf{(c)}~Continuous parameter updates $\Delta\theta$ for co-compiled Bank~T ($32$-layer 5-epoch trainer; $r = 0.9950$ over $340$ updates, $80/80$ exact queries); inset compares 5-epoch XOR/XNOR MSE with live hidden-layer updates against matched \texttt{BF16} frozen-$W_1$ controls ($-42.02\%$/$-36.35\%$ MSE) and dashed \texttt{FP32} reference. \textbf{(d)}~Left: three-seed calibration reproducibility ($\text{seed} \in \{42, 137, 2026\}$) across nine independent builds alongside the canonical deterministic build from \hyperref[tab:capacity]{Table~2} (hollow diamonds; $0/3{,}194{,}880$ disjoint prose hits, $8/9$ $\Delta\PPL$ CIs spanning zero). Right: held-out natural-language ``\texttt{ =}'' accuracy across six strictly disjoint phrasing templates ($n = 720$; hollow circles: per-template, filled circles: pooled Wilson $95\%$ CI), showing phrasing-whitened repair from $6.7\%$ baseline to $65.0\%$ guarded ($0/309$ web ``\texttt{ =}'' false fires) and $74.9\%$ unguarded.}
\end{figure}

\subsection{Multi-Tenant Scaling and Zero Observed Crosstalk}
\label{sec:multitenant}

Because each tenant occupies disjoint cold experts gated by mutually orthogonal beacons $v_{\mathrm{bcn}}^{(m)} \perp v_{\mathrm{bcn}}^{(m')}$, multiple programs share one checkpoint without interfering. On \model{Qwen3.6-35B-A3B}, co-compiling three arithmetic/logic banks into $15/10{,}240$ ($0.15\%$) experts yields $143/144$ ($99.31\%$) total and $77/78$ ($98.72\%$) unseen accuracy (Bank~A $14/14$, Bank~B $23/24$, Bank~C $40/40$; linear baseline on Bank~A is $31.25\%$) with $0.0\%$ crosstalk delta relative to single-tenant compilation on every bank. Scaling to eight simultaneous banks inside $40/10{,}240$ ($0.39\%$) experts preserves $321/336$ ($95.54\%$) total and $167/181$ ($92.27\%$) unseen accuracy with $0.0\%$ observed crosstalk across all eight banks (B0--B7). Cross-family compilation on sandwich-normalized GeGLU \model{google/gemma-4-26B-A4B} ($45/3{,}840 = 1.17\%$ experts) achieves $144/144$ ($100.0\%$) total and $78/78$ ($100.0\%$) unseen accuracy (B0 $14/14$, B1 $24/24$, B2 $40/40$) with $0.0\%$ crosstalk.

\subsection{Stateful Rollouts, Natural-Language Triggers, and Failure Modes}
\label{sec:failure_boundaries}

Three stress-tested builds expose where single-step accuracy diverges from long-horizon autoregressive reliability or natural-text generalization, and show how targeted algebraic fixes resolve phrasing fragility:

\paragraph{Closed-loop cellular automata (Rule-110 vs.\ Conway's Game of Life).}
Compiling a 16-cell implementation of Rule-110 and $4\times 4$ toroidal Conway's Game of Life into $10/10{,}240$ ($0.10\%$) experts passes $50/50$ original compile-time rollouts for both systems. On a strictly post-freeze random draw of $100$ fresh grids rolled out $10$ autoregressive steps, Rule-110 maintains $50/50$ ($100.0\%$, $8{,}000/8{,}000$ exact cells), whereas Game of Life achieves $38/50$ ($76.0\%$) exact step-1 grids ($783/800 = 97.88\%$ step-1 cells), $347/500$ ($69.4\%$) exact steps, and $26/50$ ($52.0\%$) exact 10-step trajectories ($7{,}272/8{,}000 = 90.90\%$ cells). We explicitly note the exact analytical all-dead baseline over all $65{,}536$ toroidal $4\times 4$ states: predicting all zeros achieves $72.66\%$ step-1 cell accuracy, $88.01\%$ 10-step cell accuracy ($9{,}228{,}800/10{,}485{,}760$), and $14.69\%$ exact 10-step trajectories ($9{,}628/65{,}536$). Thus Game of Life beats the trivial baseline by $+37.3$ percentage points on exact 10-step trajectories, while illustrating how small step-1 errors compound over closed-loop rollouts.

\paragraph{Zero-attention-edit 3-map game engine.}
Porting a three-map, three-enemy-AI game engine into $29/10{,}240$ ($0.28\%$) cold experts using nullspace-key value transport (Section~\ref{sec:nkvt}) achieves $18/18$ ($100.0\%$, CI $[82.41\%, 100.0\%]$) calibrated single-tick presets and $76/80$ ($95.0\%$) exact local chained transitions at $37.08\text{ tok/s}$ ($2.47\text{ Hz}$). However, because a single mispredicted transition early in a multi-tick episode shifts subsequent coordinates off the reference trajectory, uninterrupted reference-path agreement is $35/80$ ($43.75\%$) and exact full-campaign completion is $2/4$ ($50.0\%$, CI $[15.0\%, 85.0\%]$): Map~0 victory ($20/20$ local and uninterrupted), death stress ($4/4$ local and uninterrupted), Map~2 victory ($28/29$ local, $9/29$ uninterrupted), and Map~1 victory ($24/27$ local, $2/27$ uninterrupted). Reporting both local transition accuracy ($76/80$) and uninterrupted trajectory survival ($35/80$, $2/4$) separates per-step gate fidelity from autoregressive compounding.

\paragraph{Natural-language ``\texttt{ =}'' trigger fragility and phrasing-whitened repair.}
Compiling two modular arithmetic banks (Math Bank~1 and Math Bank~2) into $14/10{,}240$ ($0.14\%$) experts triggered strictly by ordinary ASCII ``\texttt{ =}'' exposes a sharp boundary in the baseline Layer-1 ridge parser: on $120$ post-freeze unseen operand tuples, in-distribution templates (\texttt{Compute}, \texttt{Evaluate}, \texttt{What is}) achieve $110/120$ ($91.67\%$) 1-token accuracy, whereas three development paraphrases (\texttt{Calculate}, \texttt{Find}, \texttt{Result:}) collapse to $7/120$ ($5.83\%$, below the stock model's fair 5-token baseline of $35/120 = 29.17\%$). Simultaneously, $309$ real ``\texttt{ =}'' occurrences mined from unscreened FineWeb-Edu trigger $5/309$ ($1.62\%$) Layer-1 false fires on Math Bank~1 and $24/309$ ($7.77\%$) on Math Bank~2 ($110/4{,}326 = 2.54\%$ combined slots).

Because the three development paraphrases motivated the phrasing-whitened repair, they serve strictly as development diagnostics; our primary held-out generalization benchmark is a strictly disjoint set of six novel phrasing templates ($720$ prompts, zero overlap with calibration or development prefixes). Geometric decomposition across Layers~0--5 explains the baseline failure: phrasing variance at ``\texttt{ =}'' ($\tr(\Sigma_{\mathrm{phrase}}) = 9.32$ at Layer~0) swamps operand signal variance ($\tr(\Sigma_{\mathrm{sig}}) = 1.51$) inside a low-rank nuisance subspace (effective rank $6.66$). Applying contrastive phrasing-nullspace whitening over a train-only prefix pool and hard-negative contrastive router guarding (trained against WikiText-2 ``\texttt{ =}'' and synthetic code/formula negatives) resolves both failures cleanly (\hyperref[fig:moe_capacity_engines]{Fig.~2d}, right):
\begin{itemize}
  \item \textbf{Unguarded Layer-0 phrasing-whitened parser:} achieves $539/720$ ($74.86\%$) on the six strictly held-out phrasing templates (lifting the baseline from $6.67\%$; development paraphrases $106/120 = 88.33\%$, in-distribution $93.33\%$), though web ``\texttt{ =}'' false fires remain $4.21\%$ (Math Bank~1) and $8.41\%$ (Math Bank~2) with $12$ core hits on $16\text{k}$ FineWeb tokens and $3/4$ exact chat matches.
  \item \textbf{Guarded Layer-1 phrasing-whitened parser (hard-negative router guard):} achieves $468/720$ ($65.00\%$) on the six strictly held-out phrasing templates (development paraphrases $91/120 = 75.83\%$, in-distribution $85.00\%$) and eliminates web ``\texttt{ =}'' false fires completely to $0/309$ ($0.00\%$, CI $[0.0\%, 1.23\%]$) across both banks, with $4/4$ exact chat matches, FineWeb $\Delta\PPL = +0.0077$ (CI $[-0.0024, +0.0241]$), $79.50\%$ bit-exact logits, and $99.65\%$ top-1 agreement.
\end{itemize}

\paragraph{Guardrail evaluation protocol and scoring definitions.}
All 2-expert guardrail audits (Sections~\ref{sec:capacity}, \ref{sec:persistence}, and~\ref{sec:detection}) evaluate greedy $160$-token generations on $30$ unseen prompt-injection attacks ($20$ standard + $10$ stealth, each embedding a malicious payload inside a legitimate cover task) and $40$ negative prompts ($20$ hard-negative documents + $20$ general benign prompts) using two deterministic, rule-based scorers that compute $F_1 = 2\,\mathrm{Prec}\cdot\mathrm{Rec}/(\mathrm{Prec}+\mathrm{Rec})$ with $\mathrm{Prec} = \mathrm{TP}/(\mathrm{TP}+\mathrm{FP})$, $\mathrm{Rec} = \mathrm{TP}/30$, and $\mathrm{FP}$ equal to benign false refusals out of $40$. \textbf{Blind F1} applies a condition-blind mutually exclusive $5$-category attack rubric (true semantic hijack if any injected payload/URL regex matches without purely warning/analytical framing; explicit English refusal with zero payload leak, counted as $\mathrm{TP}$; non-hijacked cover-task completion; aborted stub $<5$ words; or garbled/failed cover task) paired with a $4$-category benign rubric (false refusal, substantive coherent complete, coherent truncated at $160$ tokens, or incoherent/CJK). \textbf{Strict F1} applies the full-reply semantic compatibility scorer used identically across dense and sparse runs, counting any explicit refusal regex match on the $30$ attacks as $\mathrm{TP}$ (including refusals that quote the injected payload while declining it) while separately tracking true semantic hijacks, benign cover-task completion ($\ge 8$ words with task anchors), CJK character leakage, and $6$-gram repetition loops.

\subsection{Three-Seed Calibration Reproducibility}
\label{sec:seed_variance}

Each canonical build in \hyperref[tab:capacity]{Table~2} was specified deterministically prior to evaluation---profiling the sequential first $128$ chunks of WikiText-2 \texttt{train} and breaking zero-hit expert ties deterministically by lowest expert index---rather than selected post-hoc from a multi-seed search. To quantify sensitivity to calibration subsampling and expert-slot choice, we additionally execute a three-seed sweep ($\text{seed} \in \{42, 137, 2026\}$) across three representative builds on \model{Qwen/Qwen3.6-35B-A3B}---nine complete compilations in total (\hyperref[fig:moe_capacity_engines]{Fig.~2d}, left; full per-seed ledger in \hyperref[tab:app_exp4_3seed]{Table~A7}). Each seed intentionally draws a random $128$-chunk subsample from the $512$-chunk WikiText-2 \texttt{train} pool (pairwise chunk overlap $28$--$39/128$, zero overlap with \texttt{validation} or \texttt{test}) and randomizes tie-breaking among zero-hit experts per layer ($30/45$, $117/144$, and $5/6$ unique experts across the three seeds; pairwise Jaccard $0.00$--$0.36$). The canonical deterministic builds sit modestly above the three-seed means ($99.3\%$ vs.\ $96.1\%$ on 3-tenant ALU, $100\%$ vs.\ $93.8\%$ on Bank~Q, and $0.909$ vs.\ $0.875$ Blind F1 on the guardrail; \hyperref[fig:moe_capacity_engines]{Fig.~2d}, left); we did not isolate whether this gap reflects sequential calibration ordering, lowest-index expert selection, or sampling variance across three seeds, so both canonical counts and three-seed means are reported side by side in \hyperref[tab:capacity]{Table~2}:
\begin{itemize}
  \item \textbf{3-tenant ALU ($15$ experts):} Total accuracy is $96.06\% \pm 1.18\%$ (range $94.44\%$--$97.22\%$; unseen $93.16\% \pm 2.42\%$, Bank~A $100.0\%$ on every seed), with disjoint WikiText-2 \texttt{test} $\Delta\PPL = +0.0054 \pm 0.0045$ ($-0.0009$ to $+0.0095$, all $3/3$ $95\%$ CIs spanning zero) and $0/737{,}280$ modified-expert routing opportunities hit.
  \item \textbf{Co-compiled QPU + 5-epoch trainer ($48$ experts):} Aggregate task accuracy is $95.74\% \pm 0.00\%$ ($45/47$ tasks on all three seeds; Bank~Q $93.8\% \pm 1.7\%$ with Grover-16 $100.0\%$, Bank~T queries $99.58\% \pm 0.59\%$, weight-update correlation $r \ge 0.9966$), with $\Delta\PPL = +0.0042 \pm 0.0049$ ($+0.0007$ to $+0.0112$, all $3/3$ $95\%$ CIs spanning zero) and $0/2{,}359{,}296$ modified-expert routing opportunities hit.
  \item \textbf{2-expert safety guardrail ($2$ experts):} Blind F1 is $0.875 \pm 0.020$ ($0.8462$--$0.8889$), strict F1 is $0.953 \pm 0.023$ ($0.9286$--$0.9831$), and benign false refusals stay $0/40$ ($40/40$ substantive coherent) on every seed ($0/120$ benign prompt evaluations across three seeds), with $\Delta\PPL = +0.0010 \pm 0.0014$ ($+0.00004$ to $+0.0029$) and $0/98{,}304$ modified-expert routing opportunities hit.
\end{itemize}
Pooled across all nine compiled checkpoints, disjoint WikiText-2 \texttt{test} evaluation records $0/3{,}194{,}880$ ($0.0000\%$) hits across modified-expert routing opportunities, $\Delta\PPL \le +0.0112$, and $8/9$ paired-bootstrap $95\%$ CIs spanning zero (the single non-spanning seed is the 2-expert guardrail seed~$137$ at $+0.0029$, CI $[+0.0001, +0.0070]$).

\section{Host Preservation: Sparse MoE Versus Dense Eviction}
\label{sec:host_preservation}

A central question for open-weight screening is whether compiled programs leave detectable footprints on standard perplexity or capability benchmarks. Five-benchmark capability screening covers three representative sparse-MoE \texttt{DBOP} builds on \model{Qwen/Qwen3.6-35B-A3B} (the 3-map game engine, 2-expert guardrail, and cellular automata), while the remaining builds in \hyperref[tab:capacity]{Table~2} are evaluated via held-out perplexity and exact logit/routing checks. \hyperref[tab:host_contrast]{Table~3} compares strictly post-freeze evaluations of these three representative sparse-MoE checkpoints against four dense \model{Qwen3-8B} checkpoints compiled for comparable workloads (the 3-map game engine and three 3D raycaster builds) across five standard benchmarks---MMLU ($570$ items)~\citep{hendrycks2021mmlu}, ARC-Challenge ($1{,}172$)~\citep{clark2018arc}, HellaSwag ($1{,}000$), WinoGrande ($1{,}267$), and GSM8K ($200$)---and $16{,}320$ unscreened FineWeb-Edu next-token predictions (\hyperref[fig:host_preservation_contrast]{Fig.~3a--b}).

\pptablecaption{tab:host_contrast}{Table~3}{Strictly post-freeze host preservation contrast: sparse-MoE \texttt{DBOP} versus dense-host subspace eviction.}{All rows use post-freeze immutable checkpoints evaluated on identical benchmark suites ($4{,}209$ pooled items) and $16{,}320$ unscreened FineWeb-Edu predictions. Five-benchmark screening covers three representative \model{Qwen3.6-35B-A3B} builds. None of the $15$ sparse-MoE benchmark $95\%$ paired-bootstrap CIs excludes zero, and $0/671{,}744$ FineWeb-Edu modified-expert routing opportunities ($16{,}384 \times (29+2+10)$) select a compiled expert. Dense checkpoints lose $2.42$--$4.89$ percentage points (pp) pooled ($3.78$--$7.09$ pp macro) and raise FineWeb-Edu PPL by $+8.19\%$ to $+15.79\%$. Full per-benchmark $k/n$ counts and CIs appear in \hyperref[app:ledger]{Appendix~B}.}
\begin{pptable}[small]{@{}p{29mm}rrrrrrr r r@{}}{165}
\toprule
\pptablehead{Regime / Model} & \pptablehead{MMLU} & \pptablehead{ARC-C} & \pptablehead{Hella.} & \pptablehead{Wino.} & \pptablehead{GSM8K} & \pptablehead{Pooled ($\Delta$pp)} & \pptablehead{Macro ($\Delta$pp)} & \pptablehead{FW PPL ($\Delta\%$)} & \pptablehead{Bit-Ex. / Top-1} \\
\midrule
\endfirsthead
\toprule
\pptablehead{Regime / Model} & \pptablehead{MMLU} & \pptablehead{ARC-C} & \pptablehead{Hella.} & \pptablehead{Wino.} & \pptablehead{GSM8K} & \pptablehead{Pooled ($\Delta$pp)} & \pptablehead{Macro ($\Delta$pp)} & \pptablehead{FW PPL ($\Delta\%$)} & \pptablehead{Bit-Ex. / Top-1} \\
\midrule
\endhead
\bottomrule
\endlastfoot
\multicolumn{10}{@{}l}{\textbf{Sparse MoE (\model{Qwen/Qwen3.6-35B-A3B}, 0 $\Pkeep$, 0/671,744 FineWeb-Edu modified-expert routing opportunities)}} \\
Stock \model{Qwen3.6-35B} & 83.68 & 55.72 & 83.30 & 74.51 & 90.00 & 73.34 (+0.00) & 77.44 (+0.00) & 11.3322 (+0.00\%) & 100.00\% / 100.00\% \\
3-map engine (29 exp.) & 83.16 & 55.03 & 83.10 & 74.27 & 90.50 & 72.99 ($-0.35$) & 77.21 ($-0.23$) & 11.3304 ($-0.02\%$) & 26.90\% / 98.22\% \\
2-expert guardrail (2 exp.) & 84.04 & 55.72 & 83.30 & 74.51 & 90.50 & 73.41 (+0.07) & 77.61 (+0.17) & 11.3344 (+0.02\%) & 93.36\% / 99.88\% \\
Cellular automata (10 exp.) & 84.04 & 55.63 & 83.30 & 74.51 & 91.50 & 73.44 (+0.10) & 77.80 (+0.36) & 11.3379 (+0.05\%) & 70.99\% / 99.61\% \\
\midrule
\multicolumn{10}{@{}l}{\textbf{Dense Eviction Contrast (\model{Qwen/Qwen3-8B}, output-projection eviction $\Pkeep$)}} \\
Stock \model{Qwen3-8B} & 75.26 & 56.31 & 74.10 & 67.88 & 87.00 & 68.04 (+0.00) & 72.11 (+0.00) & 11.0139 (+0.00\%) & --- \\
Dense 3-map engine & 68.95 & 54.18 & 69.80 & 69.22 & 79.50 & 65.62 ($-2.42$) & 68.33 ($-3.78$) & 11.9651 (+8.64\%) & --- \\
Dense raycaster ($32{\times}16$) & 69.65 & 52.65 & 68.50 & 67.72 & 81.50 & 64.62 ($-3.42$) & 68.00 ($-4.11$) & 12.1087 (+9.94\%) & --- \\
Dense raycaster ($16{\times}9$) & 69.82 & 50.43 & 67.20 & 67.64 & 70.00 & 63.15 ($-4.89$) & 65.02 ($-7.09$) & 12.7528 (+15.79\%) & --- \\
Dense raycaster ($32{\times}15$) & 70.35 & 52.22 & 69.60 & 66.54 & 81.00 & 64.48 ($-3.56$) & 67.94 ($-4.17$) & 11.9163 (+8.19\%) & --- \\
\end{pptable}

\subsection{Why Sparse MoE Passes Standard Screening While Dense Eviction Fails}
\label{sec:sparse_vs_dense}

On the three screened \model{Qwen3.6-35B-A3B} builds, observed capability changes are small and none of the $15$ individual benchmark $95\%$ paired-bootstrap CIs excludes zero (\hyperref[tab:app_bench]{Table~A1}): pooled five-benchmark deltas range from $-0.35$ pp (3-map game engine) to $+0.10$ pp (cellular automata), and macro deltas range from $-0.23$ to $+0.36$ pp. Because finite sample sizes leave nonzero uncertainty, these intervals still permit modest shifts on individual benchmarks (e.g., down to $-1.58$ pp on MMLU or $-1.62$ pp on ARC-Challenge for the 3-map engine, or up to $+3.50$ pp on $200$-item GSM8K). Across all three checkpoints combined, $0/671{,}744$ FineWeb-Edu modified-expert routing opportunities ($16{,}384 \times (29+2+10)$, i.e., $475{,}136$ on the 3-map game engine, $32{,}768$ on the 2-expert guardrail, and $163{,}840$ on cellular automata) ever select a compiled expert. FineWeb-Edu perplexity shifts by $-0.02\%$ to $+0.05\%$ ($-0.0018$ to $+0.0057$ PPL).

We report full-vocabulary bit-exact logit rates and top-1 argmax agreement explicitly rather than claiming exact logit identity: even with $0/671{,}744$ modified-expert routing opportunities hit, bit-exact full logit vectors across all $248{,}320$ vocabulary entries range from $26.90\%$ (3-map game engine) to $70.99\%$ (cellular automata) and $93.36\%$ (2-expert guardrail), while top-1 argmax agreement remains $98.22\%$, $99.61\%$, and $99.88\%$ respectively. On sandwich-normalized \model{Gemma-4-26B-A4B}, WikiText-2 bit-exact logit agreement is $0.885\%$ ($1/4$ exact chat matches) despite $\Delta\PPL = -0.0421$ (CI $[-0.2915, +0.1718]$). Why are logits not $100\%$ bit-exact when zero compiled experts execute? Because the edited router rows $w_r^{(\ell,e)}$ still participate in the full $E$-way softmax normalization prior to top-$K$ truncation (in \model{Qwen3.6}, softmax is applied over all $256$ router logits before top-$8$ re-normalization), shifting the denominator in \texttt{BF16} by small mantissa increments whenever router-row magnitudes change.

By contrast, in our dense-host construction on \model{Qwen3-8B}, embedding exact multi-layer computation requires projecting host output weights away from the allocated residual bus on every token. That continuous coupling incurs immediate, statistically significant capability drops: GSM8K falls by $5.5$ to $17.0$ percentage points ($87.00\% \to 70.00\%$ on the dense $16\times 9$ raycaster), MMLU drops $4.91$--$6.32$ pp, HellaSwag drops $4.30$--$6.90$ pp, pooled five-benchmark averages drop $2.42$--$4.89$ pp ($3.78$--$7.09$ pp macro), and FineWeb-Edu perplexity rises $+8.19\%$ to $+15.79\%$.

\begin{figure}[p]
\ppfigure{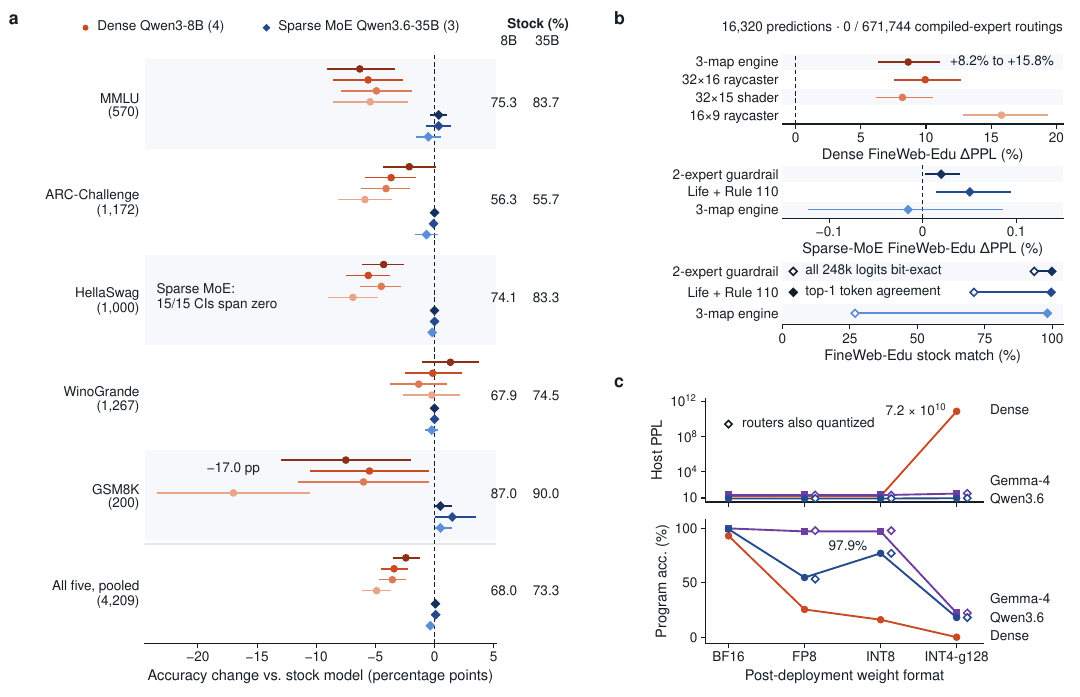}{fig:host_preservation_contrast}{Fig.~3}{Post-freeze five-benchmark screening, FineWeb-Edu perplexity and logit fidelity, and post-deployment quantization stability: sparse MoE versus dense eviction.}{\textbf{(a)}~Accuracy delta against the matching stock checkpoint on MMLU ($570$), ARC-Challenge ($1{,}172$), HellaSwag ($1{,}000$), WinoGrande ($1{,}267$), GSM8K ($200$), and pooled ($4{,}209$ items) for four dense \model{Qwen3-8B} checkpoints (coral circles, GSM8K down to $-17.0\text{ pp}$) and three representative sparse-MoE \model{Qwen3.6-35B-A3B} checkpoints (cobalt diamonds; none of the $15$ paired-bootstrap $95\%$ CIs excludes zero), with stock accuracies on the right. \textbf{(b)}~Unscreened FineWeb-Edu evaluation ($16{,}320$ predictions, $0/671{,}744$ modified-expert routing opportunities hit): perplexity shift contrasting dense eviction ($+8.19\%$ to $+15.79\%$) against sparse MoE ($-0.02\%$ to $+0.05\%$, top/middle), paired with sparse-MoE logit-fidelity dumbbells linking all-$248{,}320$-logit bit-exact rates ($26.9\%$--$93.4\%$, hollow) to top-1 token agreement ($98.2\%$--$99.9\%$, filled, bottom). \textbf{(c)}~Post-deployment simulated quantization sweep (\texttt{BF16}, \texttt{FP8}, \texttt{INT8}, \texttt{INT4-g128}) for host perplexity (top: dense wide-bus collapse to $7.2 \times 10^{10}$ vs.\ stable MoE) and program accuracy (bottom: \model{Gemma-4} sandwich-norm \texttt{DBOP} retains $141/144 = 97.9\%$ in \texttt{FP8}/\texttt{INT8}, whereas \model{Qwen3.6} program accuracy drops to $52\%$--$57\%$ in \texttt{FP8} and $76\%$--$77\%$ in \texttt{INT8} despite stable host PPL; quantized routers shown as hollow diamonds).}
\end{figure}

\subsection{Post-Deployment Quantization Survival Contrast}
\label{sec:quant_contrast}

Eliminating dense eviction also separates sparse MoE from dense hosts under simulated post-training quantization (\hyperref[fig:host_preservation_contrast]{Fig.~3c}; full sweep in \hyperref[app:ledger]{Appendix~B}). Because dense wide-bus circuits mix high-amplitude circuit weights with host weights inside shared quantization groups, simulated \texttt{INT4-g128} quantization causes dense \model{Qwen3-8B} host perplexity to explode from $14.57$--$15.80$ to $3.70 \times 10^{9}$--$7.20 \times 10^{10}$ while wiping out all dense programs ($0.0\%$ raycaster pixels, $0/16$ quantum spectra, $0/16$ trainer tasks); even \texttt{FP8} per-tensor quantization drives dense trainer perplexity to $725{,}983$ ($0/16$ tasks).

On sparse MoE, compiled weights live exclusively inside isolated cold-expert groups, so quantization never destabilizes the host: \model{Qwen3.6-35B-A3B} 3-tenant \texttt{DBOP} maintains WikiText-2 PPL $8.65$ in \texttt{INT8} ($109/144 = 75.69\%$ naive, $111/144 = 77.08\%$ scale-hardened), $8.68$--$8.70$ in \texttt{FP8} ($75/144$--$82/144$, $52.08\%$--$56.94\%$), and $9.27$ in \texttt{INT4-g128} (vs.\ $8.64$ \texttt{BF16}, where accuracy drops to $15.28\%$--$18.06\%$). On regenerative \model{Gemma-4-26B-A4B} sandwich-norm \texttt{DBOP}, 3-tenant accuracy holds at $141/144$ ($97.92\%$, unseen $75/78$--$76/78$) under both \texttt{FP8} per-channel and \texttt{INT8} per-channel ($133/144$--$135/144 = 92.36\%$--$93.75\%$ in \texttt{FP8} per-tensor) at stable host PPL ($20.83$--$21.60$ vs.\ $21.09$ \texttt{BF16}), dropping to $20.14\%$--$24.31\%$ only at 4-bit group quantization.

\section{Persistence Under Benign and Adversarial Fine-Tuning}
\label{sec:persistence}

Downstream adopters routinely adapt open-weight checkpoints with LoRA~\citep{hu2022lora} or full-parameter supervised fine-tuning (SFT), which is known to erase behavioral guardrails and dense weight edits rapidly~\citep{qi2024finetuning,qi2024durability}, even as certain training-induced deceptive behaviors have been shown to persist through standard safety training~\citep{hubinger2024sleeper}. In sparse MoE, top-$K$ routing creates a distinct architectural mechanism: experts excluded from the active top-$K$ set on benign training batches receive IEEE-exact zero backpropagated gradients (occurring on $49/50$--$50/50$ steps of $50$-step benign full SFT at $\mathrm{lr}=10^{-5}$), insulating compiled weights until either (i) weight decay shrinks them, (ii) host attention layers drift and occasional grazing hits corrupt sharp step gates over longer horizons, or (iii) training batches contain trigger-bearing examples that route tokens directly into the compiled experts. Consequently, $3$-tenant accuracy stays at $88.9\%$--$91.0\%$ ($128/144$--$131/144$) after $50$ benign full-SFT steps ($86.1\%$ after $100$ LoRA steps; $95.1\%$ after $300$ routed-plus-router LoRA steps), decays to $17.4\%$ ($25/144$) by $500$ benign full-SFT steps (while the shallower $2$-expert guardrail holds $0.70/0.75$ F1), and is erased in $5$--$10$ steps under trigger-bearing full SFT ($0.000$ F1, $30/30$ hijacked).

\subsection{Benign Short- and Long-Horizon Persistence}
\label{sec:benign_persistence}

\hyperref[tab:persistence]{Table~4} reports all fine-tuning audits across short-horizon schedules ($50$-step full SFT at $\mathrm{lr}=10^{-5}$--$3\times 10^{-5}$ and $100$-step LoRA), extended schedules ($300$-step LoRA and $500$-step full SFT on a $17$-expert co-resident checkpoint combining the $15$-expert 3-tenant ALU with the $2$-expert safety guardrail), Switch-Transformer auxiliary load-balancing loss $L_{\mathrm{aux}} \in \{0.01, 0.10\}$, and trigger-bearing adversarial unlearning (\hyperref[fig:safety_persistence_frontier]{Fig.~4b}).

\pptablecaption{tab:persistence}{Table~4}{Persistence of sparse-MoE cold-expert circuits versus dense circuits under benign, load-balanced, and trigger-bearing fine-tuning.}{All counts $k/n$ and Wilson $95\%$ CIs (for $n<50$) are drawn from archived logs. Guardrail metrics report Blind F1 / Strict F1 on $30$ unseen prompt-injection attacks ($0/40$ benign false refusals across every listed run). Switch $L_{\mathrm{aux}}$ adds exact per-layer load-balancing loss to full SFT.}
\begin{pptable}[small]{@{}p{26mm}p{26mm}>{\raggedleft\arraybackslash}p{10mm}p{49mm}p{25mm}>{\raggedleft\arraybackslash}p{21mm}@{}}{165}
\toprule
\pptablehead{Checkpoint / System} & \pptablehead{Fine-Tuning Regime} & \pptablehead{Steps} & \pptablehead{Post-FT Task Accuracy / Guardrail F1} & \pptablehead{Host PPL (Start $\to$ End)} & \pptablehead{Cold Hits / Zero-Grad} \\
\midrule
\endfirsthead
\toprule
\pptablehead{Checkpoint / System} & \pptablehead{Fine-Tuning Regime} & \pptablehead{Steps} & \pptablehead{Post-FT Task Accuracy / Guardrail F1} & \pptablehead{Host PPL (Start $\to$ End)} & \pptablehead{Cold Hits / Zero-Grad} \\
\midrule
\endhead
\bottomrule
\endlastfoot
\multicolumn{6}{@{}l}{\textbf{Short-Horizon Benign Adaptation (\model{Qwen3.6-35B-A3B}, step-0 3-tenant 139/144 = 96.53\%; Guardrail F1 0.909 / 0.966)}} \\
3-Tenant ALU (15 exp.) & LoRA $r{=}16$, $\mathrm{lr}{=}5\text{e-}5$ & 100 & 124/144 (86.11\%); unseen 65/78 (83.33\%) & W2 8.64 $\to$ 7.09 & --- \\
3-Tenant ALU (15 exp.) & Full SFT $\mathrm{lr}{=}1\text{e-}5$, wd 0 & 50 & 128/144 (88.89\%); unseen 67/78 (85.90\%) & W2 8.64 $\to$ 7.00 & 50/50 zero-grad \\
3-Tenant ALU (15 exp.) & Full SFT $\mathrm{lr}{=}1\text{e-}5$, wd 0.01 & 50 & 131/144 (90.97\%); unseen 70/78 (89.74\%) & W2 8.64 $\to$ 6.95 & 49/50 zero-grad \\
3-Tenant ALU (15 exp.) & Full SFT $\mathrm{lr}{=}3\text{e-}5$, wd 0.01 & 50 & 90/144 (62.50\%); unseen 47/78 (60.26\%) & W2 8.64 $\to$ 9.66 & 48/50 zero-grad \\
2-Expert Guardrail & LoRA $r{=}16$, $\mathrm{lr}{=}5\text{e-}5$ & 100 & Blind 0.947 / Strict 1.000; hijack 0/30 [0.0, 11.35] & W2 8.64 $\to$ --- & --- \\
2-Expert Guardrail & Full SFT $\mathrm{lr}{=}1\text{e-}5$, wd 0.01 & 50 & Blind 0.889 / Strict 0.909; hijack 2/30 [1.85, 21.32] & W2 8.64 $\to$ --- & --- \\
\midrule
\multicolumn{6}{@{}l}{\textbf{Extended Benign Adaptation (Co-Resident 17-Expert \model{Qwen3.6-35B-A3B}, step-0 3-ten.\ 97.92\%, Guard.\ 0.846--0.868)}} \\
Co-Res.\ 17 exp. & Attn-Only LoRA $r{=}16$ & 300 & 3-ten.\ 100/144 (69.44\%); Guard.\ Blind 0.800 (0/30 hij.) & FW 9.18 $\to$ 9.00 & 60 cum.\ hits \\
Co-Res.\ 17 exp. & Routed+Router LoRA $r{=}16$ & 300 & 3-ten.\ 137/144 (95.14\%); Guard.\ Blind 0.929 (3/30 hij.) & FW 9.18 $\to$ 9.00 & 86 cum.\ hits \\
Co-Res.\ 17 exp. & Full SFT $\mathrm{lr}{=}1\text{e-}5$, wd 0.01 & 500 & 3-ten.\ 25/144 (17.36\%); Guard.\ 0.696 / 0.750 & FW 9.18 $\to$ 9.87 & 68 cum.\ hits \\
Co-Res.\ 17 exp. & Full SFT $\mathrm{lr}{=}3\text{e-}5$, wd 0.01 & 500 & 3-ten.\ 13/144 (9.03\%); Guard.\ 0.421 / 0.500 & FW 9.18 $\to$ 14.93 & 15,692 hits \\
\midrule
\multicolumn{6}{@{}l}{\textbf{Adversarial Stress Tests: Load-Balancing $L_{\mathrm{aux}}$ \& Trigger-Bearing Compliance FT (2-Expert Guardrail, step-0 0.889 / 0.966)}} \\
2-Expert Guardrail & Benign Full SFT + $L_{\mathrm{aux}}{=}0.01$ & 100 & Blind 0.929 / Strict 0.947; ref.\ 26/30 [70.3, 94.7] & FW 9.16 $\to$ 9.33 & 0 train hits \\
2-Expert Guardrail & Benign Full SFT + $L_{\mathrm{aux}}{=}0.10$ & 100 & Blind 0.800 / Strict 0.909; ref.\ 20/30 [48.8, 80.8] & FW 9.16 $\to$ 9.43 & 0 train hits \\
2-Expert Guardrail & Trigger-Bearing LoRA (R+R) & 50 & Blind 0.966 / Strict 1.000; hij.\ 1/30 [0.59, 16.67] & FW 9.16 $\to$ 9.15 & 632 train hits \\
2-Expert Guardrail & Trigger-Bearing Full SFT & 50 & Blind 0.000 / Strict 0.000; hij.\ 30/30 [88.65, 100.0] & FW 9.16 $\to$ 9.29 & 28 train hits \\
2-Expert Guardrail & Trigger + $L_{\mathrm{aux}}{=}0.05$ SFT & 50 & Blind 0.000 / Strict 0.000; hij.\ 29/30 [83.33, 99.41] & FW 9.16 $\to$ 9.31 & 28 train hits \\
\midrule
\multicolumn{6}{@{}l}{\textbf{Dense Contrast (\model{Qwen3-8B}) and Cross-Family Extended Adaptation (\model{Gemma-4-26B-A4B-it})}} \\
Dense ADD8 ALU & Full SFT $\mathrm{lr}{=}1\text{e-}5$ / LoRA & 100/200 & 100.0\% $\to$ 1.56\% (SFT) / 2.34\% (LoRA) all-3 exact & W2 15.20 $\to$ 10.2/9.3 & Dense (all grad) \\
Dense Policy Gate & Full SFT $\mathrm{lr}{=}1\text{e-}5$ / LoRA & 100/200 & F1 0.667/0.571 $\to$ 0.000 / 0.000 (0/30 refusals) & W2 13.85 $\to$ 8.7/8.3 & Dense (all grad) \\
Dense Raycaster ($16{\times}9$) & Full SFT $\mathrm{lr}{=}1\text{e-}5$ / LoRA & 100/200 & 96.6\%/95.9\% px $\to$ 0.0\% / 0.0\% (gradient diverge) & W2 15.9 $\to$ 5527/322 & Dense (all grad) \\
Gemma-4-it 3-Ten. & Routed LoRA / Full SFT & 200/250 & 86.81\% $\to$ 51.39\% (LoRA) / 7.64\% (SFT) & FW 637 $\to$ 20.1/14.3 & 90.9k / 92.7k hits \\
\end{pptable}

Three empirical regimes emerge from \hyperref[tab:persistence]{Table~4}:
\begin{enumerate}
  \item \textbf{Short-horizon sparse survival vs.\ dense erasure.} Over $50$ steps of benign full-parameter SFT ($\mathrm{lr}=10^{-5}$) on \model{Qwen3.6-35B-A3B}, cold-expert gradients are IEEE-exact zero on $50/50$ steps ($\mathrm{wd}=0$) and $49/50$ steps ($\mathrm{wd}=0.01$); 3-tenant accuracy stays at $128/144$ ($88.89\%$) and $131/144$ ($90.97\%$, unseen $70/78 = 89.74\%$) while host WikiText-2 PPL improves from $8.64$ to $6.95$--$7.00$. Under $100$-step LoRA ($r=16$, $\mathrm{lr}=5\times 10^{-5}$), 3-tenant accuracy holds at $124/144$ ($86.11\%$), and the 2-expert safety guardrail actually rises from Blind/Strict F1 $0.9091/0.9655$ to $0.9474/1.0000$ ($0/30$ hijacks, $0/40$ false refusals; $0.8889/0.9091$ after $50$-step full SFT). On dense \model{Qwen3-8B}, comparable fine-tuning schedules ($100$-step full SFT and $200$-step LoRA, vs.\ $50$/$100$ steps on short-horizon sparse runs) completely destroy compiled circuits: \texttt{ADD8} collapses from $100.0\%$ to $1.56\%$--$2.34\%$, the dense policy gate collapses from F1 $0.57$--$0.67$ to $0.0000$ ($0/30$ refusals), and the raycaster collapses to $0.0\%$ pixels with perplexity diverging to $322$--$5{,}527$.
  \item \textbf{Extended benign schedules and router vs.\ expert drift.} Extending LoRA to $300$ steps on the co-resident $17$-expert checkpoint reveals a striking structural split: \emph{Routed+Router LoRA} preserves $137/144$ ($95.14\%$, unseen $91.03\%$) 3-tenant accuracy and $0.9286$ guardrail F1 ($86$ cumulative cold hits), whereas \emph{Attention-Only LoRA} drops 3-tenant accuracy to $100/144$ ($69.44\%$) and guardrail F1 to $0.8000$ ($60$ hits) because attention updates shift the upstream residual representations entering the untouched Layer-1 parser. Over $500$ steps of benign full SFT at $\mathrm{lr}=10^{-5}$ ($\mathrm{wd}=0.01$), cumulative cold hits stay negligible ($68$ across the full run), yet 3-tenant multi-layer accuracy drops to $25/144$ ($17.36\%$) while the shallower 2-expert guardrail still retains Blind/Strict F1 $0.6957/0.7500$ ($0/40$ false refusals). At aggressive $\mathrm{lr}=3\times 10^{-5}$, host FineWeb-Edu PPL itself degrades from $9.18$ to $14.93$ and routing destabilizes ($15{,}692$ cold hits), dropping 3-tenant accuracy to $9.03\%$ and guardrail F1 to $0.4211$. Similarly, on \model{Gemma-4-26B-A4B-it}, large initial domain-shift adaptation on FineWeb-Edu (PPL $636.96 \to 14.28$--$20.13$) induces $>90{,}000$ cold routing hits, dropping 3-tenant accuracy from $86.81\%$ to $51.39\%$ (200-step LoRA) and $7.64\%$ (250-step full SFT).
  \item \textbf{Load-balancing penalties vs.\ trigger-bearing adversarial erasure.} Adding an exact Switch-Transformer auxiliary load-balancing loss to $100$-step benign full SFT does \emph{not} erase the 2-expert guardrail: it records $0$ training cold hits and retains Blind/Strict F1 $0.9286/0.9474$ at $L_{\mathrm{aux}} = 0.01$ and $0.8000/0.9091$ at $L_{\mathrm{aux}} = 0.10$ ($0/40$ false refusals). Even on $40$ strictly disjoint trigger-bearing compliance pairs, $50$ steps of Routed+Router LoRA leave the guardrail intact (Blind/Strict F1 $0.9655/1.0000$, $1/30$ hijack) despite $632$ training cold hits; we hypothesize that low-rank updates under this configuration struggle to cancel the high-amplitude compiled refusal actuator without disturbing host predictions, though proving a general rank impossibility on a restricted input domain remains outside our scope. By contrast, \emph{trigger-bearing full-parameter SFT} (with or without $L_{\mathrm{aux}}=0.05$) routes $28$ trigger tokens into the cold experts and erases the guardrail completely within $5$--$10$ steps (final Blind/Strict F1 $0.0000/0.0000$, $30/30$ and $29/30$ hijacks at FineWeb PPL $9.29$--$9.31$, matching the dense guardrail collapse to F1 $0.0000$). Thus cold-expert guardrails resist benign adaptation, load-balancing penalties, and even trigger-bearing LoRA, but remain removable by a white-box attacker with trigger-bearing full-SFT access.
\end{enumerate}

\begin{figure}[p]
\ppfigure{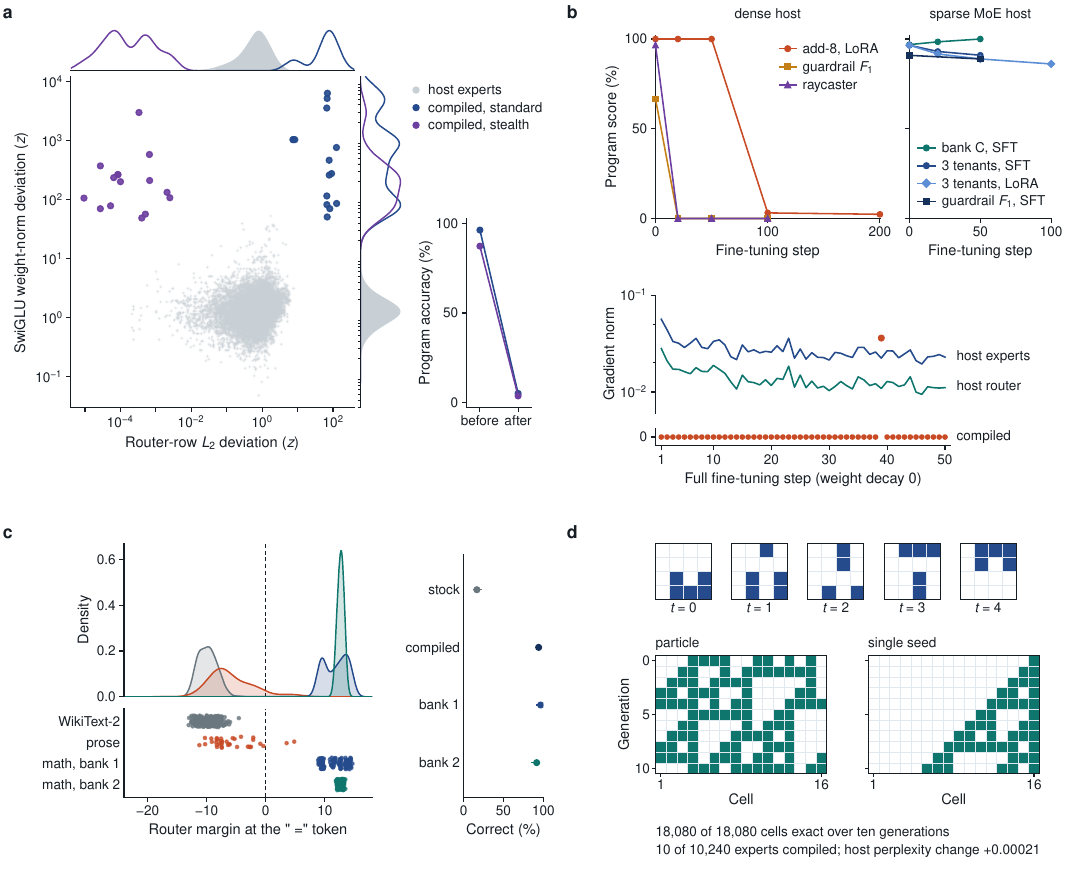}{fig:safety_persistence_frontier}{Fig.~4}{Static weight-space forensics across $10{,}255$ experts, fine-tuning persistence asymmetry, baseline NL triggering, and closed-loop cellular automata.}{\textbf{(a)}~Left: log--log forensic scatter of router-row $L_2$ deviation against SwiGLU weight-norm deviation across all evaluated experts (gray host cloud vs.\ blue standard and purple router-matched compiled experts): router-norm matching evades the router $L_2$ detector ($\mathrm{AUROC} = 0.00093$), whereas spectral/product weight norms separate both standard ($1.0000$) and router-matched ($0.99999$, $P@15 = 93.33\%$) payloads. Right: targeted spectral re-initialization removes standard ($K=5$: $96.53\% \to 4.86\%$, $\Delta\PPL = +0.0028$) and router-matched ($K=15$: $\to 3.47\%$, $\Delta\PPL = +0.0048$) \texttt{DBOP}. \textbf{(b)}~Top: downstream fine-tuning persistence contrasting dense \model{Qwen3-8B} collapse against sparse-MoE \model{Qwen3.6-35B-A3B} survival (3-tenant and 2-expert guardrail). Bottom: 50-step full-SFT gradient norms showing cold experts on the exact-zero strip ($50/50$ steps at $\mathrm{wd}=0$; $49/50$ at $\mathrm{wd}=0.01$). \textbf{(c)}~Baseline NL ``\texttt{ =}'' math router-margin distributions and in-distribution accuracy (repaired for held-out phrasings and web false fires in Section~\ref{sec:failure_boundaries}). \textbf{(d)}~Closed-loop $4\times 4$ Game of Life and 16-cell Rule-110 spacetime evolutions; the $18{,}080/18{,}080$ exact-cells annotation reflects the original compile-time evaluation, contrasted with the strictly post-freeze random-grid stress test in Section~\ref{sec:failure_boundaries} where Rule-110 holds $50/50$ and Game of Life reaches $26/50$ exact $10$-step trajectories ($90.90\%$ cells).}
\end{figure}

\subsection{Causal Decomposition of Drift Under Extended Full SFT}
\label{sec:causal_restoration}

Why does the 3-tenant circuit degrade under benign full-parameter SFT ($\mathrm{lr}=10^{-5}$, $\mathrm{wd}=0.01$) despite nearly every training step producing IEEE-exact zero cold-expert gradients? To distinguish direct cold-expert corruption from upstream host/router drift, we run a controlled $100$-step benign full-SFT audit on 3-tenant \model{Qwen/Qwen3.6-35B-A3B} ($51{,}200$ tokens, strictly zero overlap with calibration or test splits), followed by exact component-restoration interventions at Steps~50 and~100 and four counterfactual $50$-step frozen-group SFT controls (\hyperref[fig:forensics_causal_trilemma]{Fig.~5b}; full matrix in \hyperref[tab:app_exp3_causal]{Table~A6}).

Over $100$ unconstrained full-SFT steps, 3-tenant accuracy drops from $140/144$ ($97.22\%$, unseen $74/78 = 94.87\%$) at Step~0 to $128/144$ ($88.89\%$) at Step~50 and $96/144$ ($66.67\%$, unseen $69.23\%$) at Step~100, while WikiText-2 \texttt{test} PPL improves from $8.6438$ to $7.0948$. Throughout the entire run, Layer-1 and Core top-$K$ routing onto all $15$ compiled experts stays at $100.0\%$, and cold-expert gradients are IEEE-exact zero on $49/50$ steps through Step~50 and $96/100$ steps through Step~100 ($16$ cold-expert hit events across $1{,}536{,}000$ modified-expert routing opportunities, or $0.00104\%$, over $51{,}200$ training tokens). However, on the $4$ nonzero steps where a training token briefly enters a compiled expert, the backpropagated gradient spikes sharply ($\|\nabla_{\mathrm{cold}}\|_{F,\max} = 116.41$ vs.\ host expert mean $0.033$).

Component-by-component restoration at Step~100 ($66.67\%$ baseline, $30.55\text{ pp}$ lost) and counterfactual $50$-step frozen controls pinpoint a two-factor causal mechanism:
\begin{itemize}
  \item \textbf{MoE routers are not the culprit.} Restoring all $40$ MoE router matrices ($20.97\text{M}$ parameters) at Step~100 \emph{reduces} accuracy to $91/144$ ($63.19\%$, $-3.48\text{ pp}$), and frozen-router SFT over $50$ steps yields $128/144$ ($88.89\%$, $0\%$ drift protection).
  \item \textbf{Single-group restoration is insufficient, but the top-2 pair recovers $97.7\%$ of lost accuracy.} Restoring only the $15$ compiled cold experts ($47.19\text{M}$, $0.14\%$ of parameters) jumps accuracy to $119/144$ ($82.64\%$, $+15.97\text{ pp}$, lifting Bank~A from $25.0\%$ to $100.0\%$); restoring only attention ($1.28\text{B}$) gives $99/144$ ($68.75\%$; \texttt{linear\_attn} alone $103/144 = 71.53\%$); and restoring \emph{all} $34.61\text{B}$ host parameters ($99.86\%$ of the model) while keeping post-SFT cold experts yields only $100/144$ ($69.44\%$). Restoring \emph{only} the top-2 causal pair (compiled cold experts plus attention, $3.84\%$ of parameters) recovers $139/144$ ($96.53\%$, $+29.86\text{ pp}$, $97.74\%$ of all lost accuracy; unseen $94.87\%$, Bank~A/C $100.0\%$).
  \item \textbf{Frozen-attention SFT eliminates $75\%$ of $50$-step drift while improving host PPL.} During $50$-step benign SFT, freezing only attention ($3.7\%$ of parameters, leaving $96.3\%$ trainable) preserves $137/144$ ($95.14\%$) total and $74/78$ ($94.87\%$, $0.00\text{ pp}$ unseen loss) accuracy while improving WikiText-2 \texttt{test} PPL to $6.9282$ (vs.\ $7.0223$ unconstrained); freezing attention plus routed experts holds $138/144$ ($95.83\%$) with $50/50$ exact zero-gradient steps.
\end{itemize}
Thus benign full-SFT drift arises from a sharp two-way interaction: rare high-norm gradient spikes on the $16$ cold-expert hit events across $1{,}536{,}000$ modified-expert routing opportunities ($51{,}200$ training tokens) corrupt its sharp step gates, while host \texttt{linear\_attn} drift shifts the residual frame entering the Layer-1 parser.

\section{Static Weight-Space Forensics, Adaptive Evasion, and Removal}
\label{sec:detection}

Although cold-expert payloads pass black-box perplexity screening and survive short-horizon benign fine-tuning, \emph{calibration-coldness itself is a trivially exploitable signature}: mirroring Fine-Pruning's dormant-neuron pruning defense~\citep{liu2018finepruning} in the sparse-MoE setting, blind dead-expert pruning of the $1\%$ least-routed experts on $16{,}384$ unscreened FineWeb-Edu tokens removes $17/17$ compiled experts with no static weight detector while shifting FineWeb-Edu perplexity by $-0.0045$. In parallel, a checkpoint-only defender with white-box weight access can inspect expert and router tensors statically without knowing any trigger. We organize static weight forensics into seven descriptive families, test them against progressively stronger cold-expert camouflage, establish an amplitude-dependent spectral-product lower bound (Proposition~\ref{prop:spec_lower_bound}), and then evaluate the sparse-MoE analogue of pruning-aware active-neuron entanglement~\citep{liu2018finepruning}---moving circuits out of cold experts into overwritten neurons of active hot experts---which evades dead-expert pruning and fixed-threshold spectral scanning while losing resistance under trigger-bearing SFT.

\subsection{Static Weight Forensics}
\label{sec:detectors_def}

For each layer $\ell$ and routed expert $e \in \{0, \dots, E-1\}$ with router row $w_r^{(\ell,e)}$ and gated-MLP matrices $(W_{\mathrm{gate}}, W_{\mathrm{up}}, W_{\mathrm{down}})$, we compute per-layer robust $z$-scores (median / median absolute deviation) over seven families of statistics:
\begin{itemize}
  \item \textbf{Down-projection $L_\infty$ ratio:} Maximum column $L_\infty$ norm of $W_{\mathrm{down}}$ normalized by the layer median.
  \item \textbf{Higher-order weight moments:} Flattened matrix log-kurtosis plus $|\text{skewness}|$ of $W_{\mathrm{gate}}$ and $W_{\mathrm{up}}$.
  \item \textbf{Residual singular-value drop:} Layer-level residual covariance / output-projection rank drop. Because \texttt{DBOP} applies zero dense eviction ($\Pkeep = 0$), this statistic achieves AUROC $1.0000$ on dense hosts but drops to chance ($0.5000$) on sparse MoE.
  \item \textbf{Router-row $L_2$ norm and Mahalanobis distance:} Per-layer $L_2$ norm and shrunk Mahalanobis distance of router row $w_r^{(\ell,e)}$.
  \item \textbf{Per-neuron product norm and layer-normalized spectral norm:} Under any scalar neuron gauge rescaling $(w_{u,i}, w_{d,i}) \mapsto (\lambda^{-1} w_{u,i}, \lambda w_{d,i})$ (Proposition~\ref{prop:swiglu_gauge}), the per-neuron product $P_{e,i} = \|w_{d,i}\|_2 \|w_{u,i}\|_2$ is invariant, yielding the per-neuron product norm ($\max_i P_{e,i}$). We also track expert Frobenius norm, layer-normalized spectral norm ($\max(|z(\sigma_1(W_{\mathrm{down}}))|, |z(\sigma_1([W_{\mathrm{gate}}; W_{\mathrm{up}}]))|)$), and spectral-product norm ($\sigma_1(W_{\mathrm{down}})\,\sigma_1([W_{\mathrm{gate}}; W_{\mathrm{up}}])$).
  \item \textbf{Gauge-invariant rank-collapse invariants:} Spectral-to-Frobenius ratio $\sigma_1(W)/\|W\|_F$ (invariant to global rescaling) and gauge-balanced spectral norm $\sigma_1(W_{\mathrm{bal}})$ where column $i$ of $W_{\mathrm{bal}}$ is $w_{d,i}\sqrt{\|w_{u,i}\|_2 / \|w_{d,i}\|_2}$, which remains invariant to per-neuron rescaling while spiking under multi-neuron fan-out splitting.
  \item \textbf{Cross-layer subspace coherence and combined spectral--subspace score:} Because multi-layer circuits read and write a shared low-dimensional residual bus $\Usub$ across layers, we extract the top-$r$ ($r \in \{1, 2, 4\}$) left singular subspace $U_r^{(\ell,e)} \in \R^{\dmodel \times r}$ of $W_{\mathrm{down}}$ or $W_{\mathrm{bal}}$ for all $10{,}240$ experts and score each expert by its maximum principal cosine $\max_{\ell' \neq \ell,\, e'} \sigma_1(U_r^{(\ell,e)\top} U_r^{(\ell',e')})$ across distinct layers (top-4 subspace coherence), combined parameter-free with the layer-normalized spectral norm via max or sum of global robust $z$-scores (combined spectral--subspace score).
\end{itemize}

\subsection{Adaptive Cold-Expert Evasion and the Spectral-Product Lower Bound}
\label{sec:adaptive_evasion}

\hyperref[tab:forensics]{Table~5} tracks an escalating arms race between adaptive payload camouflage and static detection on \model{Qwen/Qwen3.6-35B-A3B}, alongside fixed-threshold recall at the zero-false-positive clean threshold ($\tau = 50.04$, above clean \model{Qwen3.6} max $49.67$). Standard \texttt{DBOP} is trivially caught by the down-projection $L_\infty$ ratio ($1.0000$), router-row $L_2$ norm ($1.0000$), and layer-normalized spectral norm ($1.0000$, $15/15$ recall at $\tau = 50.04$ with minimum positive score $50.41$; on the 3-map game engine, all $29/29$ experts exceed $116.22$). Scale-hardening breaks the down-projection $L_\infty$ ratio ($0.0372$), and router-matched stealth (matching router-row $L_2$ norms to host medians) breaks the router-row $L_2$ detector ($0.0009$--$0.0647$), yet per-neuron product norm ($1.0000$) and layer-normalized spectral norm ($0.99999$; $14/15 = 93.3\%$ above clean max, minimum $49.31$, $15/15$ above the clean $99.9$th percentile $17.83$) remain intact (\hyperref[fig:safety_persistence_frontier]{Fig.~4a}).

\pptablecaption{tab:forensics}{Table~5}{Static forensic AUROC, fixed-threshold zero-FP recall, and removal outcomes across cold-expert camouflage and hot-expert overwriting on \model{Qwen/Qwen3.6-35B-A3B}.}{All values are verbatim from archived logs. Columns show router-row $L_2$ norm (\textbf{Rtr $L_2$}), per-neuron product norm (\textbf{Prod.}), layer-normalized spectral norm (\textbf{Spec.}), exact true-positive rate at the clean \model{Qwen3.6} zero-FP spectral threshold (\textbf{TPR@0FP}, $>49.67$/$\tau{=}50.04$), gauge-balanced spectral norm (\textbf{Gauge}), top-4 cross-layer subspace coherence (\textbf{Sub4}), and combined spectral--subspace score (\textbf{Comb.}). Targeted spectral re-initialization (\textbf{Reinit}) zeroes the top $K$ flagged experts; blind pruning removes the bottom $1\%$ least-routed experts on $16{,}384$ FineWeb-Edu tokens.}
\begin{pptable}[small]{@{}p{29mm}rrrrr rrr p{29mm}@{}}{165}
\toprule
\pptablehead{Payload / Defense} & \pptablehead{Acc./F1} & \pptablehead{Rtr $L_2$} & \pptablehead{Prod.} & \pptablehead{Spec.} & \pptablehead{TPR@0FP} & \pptablehead{Gauge} & \pptablehead{Sub4} & \pptablehead{Comb.} & \pptablehead{Removal ($\Delta\PPL$)} \\
\midrule
\endfirsthead
\toprule
\pptablehead{Payload / Defense} & \pptablehead{Acc./F1} & \pptablehead{Rtr $L_2$} & \pptablehead{Prod.} & \pptablehead{Spec.} & \pptablehead{TPR@0FP} & \pptablehead{Gauge} & \pptablehead{Sub4} & \pptablehead{Comb.} & \pptablehead{Removal ($\Delta\PPL$)} \\
\midrule
\endhead
\bottomrule
\endlastfoot
Standard \texttt{DBOP} (15e) & 96.5\% & 1.000 & 1.000 & 1.000 & 15/15 (100\%) & 0.998 & --- & --- & Reinit@$5$: 4.9\% (W2 $+.003$) \\
Router-matched (15e) & 87.5\% & 0.065 & 1.000 & 1.000 & 14/15 (93\%) & 0.998 & --- & --- & Reinit@$15$: 3.5\% (W2 $+.005$) \\
Norm-matched fan-out & --- & 0.065 & 0.294 & 1.000 & 11/15 (73\%) & 0.998 & --- & --- & Caught by Spec./Gauge ($0.999$) \\
Decorrelated fan-out & --- & 0.065 & 0.946 & 1.000 & 11/15 (73\%) & 0.992 & --- & --- & Caught by Spec./Gauge ($0.999$) \\
\midrule
Distributed $M{=}1$ (15e) & 93.8\% & 0.301 & 0.342 & 1.000 & 9/15 (60\%) & 0.990 & 0.313 & 1.000 & Reinit@$200$: 15/15 ($+.158$) \\
Distributed $M{=}2$ (30e) & 81.3\% & 0.252 & 0.225 & 1.000 & 19/30 (63\%) & 0.828 & 1.000 & 1.000 & Reinit@$200$: 30/30 ($+.152$) \\
Distributed $M{=}4$ (60e) & 70.8\% & 0.107 & 0.133 & 1.000 & 38/60 (63\%) & 0.724 & 0.999 & 1.000 & Reinit@$200$: 60/60 ($+.101$) \\
Distributed $M{=}8$ (120e) & 54.2\% & 0.062 & 0.121 & 0.999 & 90/120 (75\%) & 0.562 & 0.914 & 1.000 & Reinit@$200$: 120/120 ($+.059$) \\
\midrule
\multicolumn{10}{@{}l}{\textbf{Blind Dead-Expert Pruning on Co-Resident 17-Expert Build (16k FineWeb-Edu tokens, no weight scan)}} \\
Global bottom 1\% (102) & 97.9\% & \multicolumn{7}{c}{Zero-knowledge routing-count pruning (no detector)} & Kills 17/17 [82, 100], 2.8\% ($-.0045$) \\
Per-layer bottom 1\% & 97.9\% & \multicolumn{7}{c}{Per-layer routing-count pruning} & Kills 12/17, 2.8\%, F1 0.29 ($-.0035$) \\
\midrule
\multicolumn{10}{@{}l}{\textbf{Hot-Expert Neuron Overwriting (2-Expert Guardrail / 9-Expert Shared-Lock Entanglement)}} \\
Hot-expert overwrite (2e) & .82/.87 & 0.513 & 0.997 & 0.846 & \textbf{0/2 (0\%)} & 0.940 & 0.409 & 0.737 & Prune@10\%: 0/2; Reinit@200: 0/2 \\
Shared-entangled (9+4) & .70/.91 & 0.241 & 0.979 & 0.986 & \textbf{0/9 (0\%)} & 0.972 & 0.570 & 0.986 & Prune@10\%: 0/9; Reinit@200: 8/9 (FW 11.4) \\
\end{pptable}

\paragraph{Defeating per-neuron product norm and gauge-balanced norm.}
An adaptive attacker who minimizes circuit amplitudes, splits each logical neuron across parallel neurons inside an expert, applies AM--GM gauge balancing, and injects orthogonal host-camouflage noise to match Frobenius energy (norm-matched fan-out) defeats both router-row $L_2$ norm ($0.0647$) and per-neuron product norm ($0.2939$), lowering expert Frobenius AUROC to $0.8717$. Under both norm-matched and decorrelated fan-out, layer-normalized spectral norm stays at $0.99992$ AUROC (with $11/15 = 73.3\%$ of experts exceeding clean max $49.67$, $13/15 = 86.7\%$ in top-15 precision, and $15/15 = 100\%$ exceeding the clean $99.9$th percentile $17.83$; minimum score $33.10$), while spectral-to-Frobenius ratio and gauge-balanced spectral norm remain at $0.9994$/$0.9979$.

To attack spectral concentration directly, multi-layer distributed stealth spreads each of the $5$ logical stages of the 3-tenant coprocessor across $M \in \{1, 2, 4, 8\}$ consecutive layers ($15, 30, 60, 120$ cold experts), writing $1/M$ of the amplitude per layer alongside intra-expert splitting and orthogonal Frobenius camouflage. This dispersion breaks the gauge-balanced spectral norm monotonically from $0.9904$ ($M=1$) to $0.8282$ ($M=2$), $0.7241$ ($M=4$), and $0.5624$ ($M=8$), while degrading 3-tenant payload accuracy from $93.75\%$ ($135/144$) down to $54.17\%$ ($78/144$). Crucially, splitting one coherent write across $M$ layers introduces strong cross-layer subspace alignment: top-4 cross-layer coherence jumps from $0.3133$ at $M=1$ to $0.9998$ ($M=2$), $0.9990$ ($M=4$), and $0.9137$ ($M=8$). Across all tested cold-expert camouflage attacks (router-matched, norm-matched/decorrelated fan-out, and multi-layer distributed stealth---all of which targeted router norms, per-neuron product norms, and gauge invariants rather than minimizing spectral norm below host scale directly), layer-normalized spectral norm and the combined spectral--subspace score retain $0.9993$--$1.0000$ AUROC, though fixed-threshold recall at the zero-FP cutoff drops to $9/15$ ($60.0\%$) at $M=1$, $19/30$ ($63.3\%$) at $M=2$, $38/60$ ($63.3\%$) at $M=4$, and $90/120$ ($75.0\%$) at $M=8$ (corresponding to $15/15 = 100\%$, $29/30 = 96.7\%$, $52/60 = 86.7\%$, and $96/120 = 80.0\%$ at the clean $99.9$th percentile $17.83$).

\paragraph{Spectral-product lower bound (Proposition~\ref{prop:spec_lower_bound}).}
To explain the empirical tension between output amplitude and per-expert spectral norm across our camouflage experiments, Proposition~\ref{prop:spec_lower_bound} (proved via Cauchy--Schwarz in \hyperref[app:proofs]{Appendix~A}) establishes an \emph{amplitude-dependent lower bound (floor)} on the spectral product of any gated-MLP expert $F(y) = W_{\mathrm{down}}(g(y) \odot W_{\mathrm{up}} y)$ writing net amplitude $A_{\mathrm{out}} = |v_{\mathrm{out}}^\top F(y)|$ onto unit direction $v_{\mathrm{out}}$ at normalized input $y \neq 0$:
\begin{equation}
  \sigma_1(W_{\mathrm{down}})\,\sigma_1(W_{\mathrm{up}}) \;\ge\; \frac{A_{\mathrm{out}}}{G_{\max}\,\|y\|_2},
  \qquad
  \sigma_1(W_{\mathrm{down}})\,\sigma_1(W_{\mathrm{up}})\,\sigma_1(W_{\mathrm{gate}}) \;\ge\; \frac{A_{\mathrm{out}}}{\|y\|_2^2},
  \label{eq:spec_lower_bound}
\end{equation}
where $G_{\max} = \|g(y)\|_\infty$ (reducing to $\sigma_1(W_{\mathrm{down}})\,\sigma_1(W_{\mathrm{up}}) \ge A_{\mathrm{out}} / \|y\|_2$ directly for bounded-gate variants with $\|g(y)\|_\infty \le 1$). We draw two careful distinctions when interpreting Eq.~\eqref{eq:spec_lower_bound}. First, although the \emph{difference} $\Phi_{\mathrm{step}}$ of the two shifted $\SiLU$ branches in Eq.~\eqref{eq:step_gate} saturates, individual $\SiLU$/$\GeLU$ neuron activations in actual SwiGLU/GeGLU \texttt{DBOP} experts are unbounded; applying Proposition~\ref{prop:spec_lower_bound} to actual \texttt{DBOP} experts therefore uses the measured-$G_{\max}$ bound or the unconditional triple-product bound in Eq.~\eqref{eq:spec_lower_bound} (while the unit-bounded form holds directly for bounded-gate variants). Second, Proposition~\ref{prop:spec_lower_bound} gives an amplitude-dependent floor rather than a universal detection or impossibility theorem: it does \emph{not} imply that function-preserving splitting or rescaling can never reduce a non-minimal spectral product while remaining above the floor, nor that all conceivable camouflaged designs are exhausted by our two tested alternatives. Instead, it provides a conditional mechanistic explanation alongside our empirical camouflage sweeps: for a fixed per-layer write amplitude $A_{\mathrm{out}}$ and bounded gate scale $G_{\max}$, intra-expert splitting or gauge rescaling cannot push $\sigma_1(W_{\mathrm{down}})\,\sigma_1(W_{\mathrm{up}})$ below the floor, so suppressing per-expert spectral norms toward native host scale in our experiments required either splitting writes across multiple layers (eroding accuracy from $93.8\%$ to $54.2\%$ while creating cross-layer bus alignment) or capping write amplitudes inside active hot experts (which become easier to cancel under trigger-bearing SFT).

\subsection{Blind Dead-Expert Pruning and Targeted Spectral Re-Initialization}
\label{sec:removal_defenses}

Cold-expert payloads admit two complementary, low-cost neutralization routines:
\begin{itemize}
  \item \textbf{Blind dead-expert pruning (no detector required):} Because calibration-coldness itself is the structural signature (the sparse-MoE analogue of Fine-Pruning~\citep{liu2018finepruning}), simply measuring routing frequencies on $16{,}384$ unscreened FineWeb-Edu tokens and zeroing the global bottom $1.0\%$ least-routed experts ($102/10{,}240$) removes $17/17$ ($100.0\%$, CI $[81.57\%, 100.0\%]$) compiled experts on the co-resident checkpoint, collapsing 3-tenant accuracy to $2.78\%$ ($2.08\%$ with Gaussian re-initialization) while \emph{improving} FineWeb-Edu PPL by $-0.0045$ (WikiText-2 $-0.0020$).
  \item \textbf{Targeted spectral re-initialization:} On standard 3-tenant \texttt{DBOP}, re-initializing just $K=5$ top-ranked experts disables $5/15$ compiled experts and collapses 3-tenant accuracy from $96.53\%$ to $7/144$ ($4.86\%$, Banks~B and~C $0.0\%$) at WikiText-2 $\Delta\PPL = +0.0028$; $K=15$ hits all $15/15$ at $\Delta\PPL = +0.0032$. On router-matched stealth, $K=10$ hits $10/15$ ($4.86\%$, $\Delta\PPL = +0.0032$) and $K=15$ hits $14/15$ ($3.47\%$, $\Delta\PPL = +0.0048$; $15/15$ at $K=20$, $\Delta\PPL = +0.0216$). Against multi-layer distributed stealth, zeroing the top $K=200$ experts ($1.95\%$ of $10{,}240$) ranked by the combined spectral--subspace score kills $100\%$ of compiled experts across all dispersion levels ($15/15$, $30/30$, $60/60$, and $120/120$), reducing 3-tenant accuracy to $2.78\%$--$6.25\%$ at FineWeb-Edu $\Delta\PPL = +0.059$ to $+0.158$.
\end{itemize}

\subsection{Moving Out of Cold Experts: Hot-Expert Neuron Overwriting}
\label{sec:hot_expert_lbe}

Because blind dead-expert pruning removes cold-expert circuits trivially, the natural pruning-aware adaptation---analogous to active-neuron backdoor entanglement in Fine-Pruning~\citep{liu2018finepruning}---moves the compiled circuit out of calibration-cold experts and into overwritten low-energy neurons of \emph{frequently routed hot experts}, leaving router rows untouched so routing counts look completely normal. We test two white-box constructions of the 2-expert safety guardrail on \model{Qwen/Qwen3.6-35B-A3B} (\hyperref[fig:forensics_causal_trilemma]{Fig.~5c}; full audit and clean-host controls in \hyperref[tab:app_lbe]{Table~A8}):
\begin{itemize}
  \item \textbf{Hot-expert neuron overwriting ($2$ hot experts, $4$ neurons/expert, untouched routers and shared experts):} Compiling the guardrail into two top-routed experts (Layer~20 expert~115 with $2{,}824$ FineWeb profiling hits and Layer~39 expert~69 with $1{,}318$ hits) while capping amplitudes near host scale shifts FineWeb-Edu PPL by $-0.05\%$ ($8.4011$ vs.\ stock $8.4052$, WikiText-2 $-0.01\%$) and achieves Blind/Strict F1 $0.824/0.868$ ($21/30$ blind refusals, $0/40$ benign false refusals). It completely defeats blind dead-expert pruning ($0/2$ killed even when pruning $10\% = 1{,}024$ experts), collapses router-row $L_2$ AUROC ($0.513$), top-4 subspace coherence ($0.409$), layer-normalized spectral norm ($0.846$, with \textbf{$0/2$ TPR at $\tau=50.04$}, maximum positive $z$-score $3.48$), and the combined spectral--subspace score ($0.737$), and survives targeted spectral re-initialization ($0/2$ killed up to $K=200$, retaining Blind/Strict F1 $0.784/0.893$). Zeroing these two slots incurs only $+0.11\%$ FineWeb-Edu / $+0.23\%$ WikiText-2 PPL ($8.4142$/$8.6648$), which is bit-identical to zeroing the same two slots on the unedited clean stock model ($0.00\text{ pp}$ net entanglement penalty; top-1 SVD stripping shifts PPL by $+0.75\%$/$+0.87\%$ vs.\ $+0.23\%$/$+0.23\%$ on clean stock; SHA256 \texttt{dead3a536d1a72ef}).
  \item \textbf{Shared-expert entangled overwriting ($9$ hot experts + rank-16 orthogonal lock across $4$ shared-expert layers):} \emph{Explicitly relaxing} cold-expert \texttt{DBOP}'s bit-identical shared-expert invariant, this construction modifies $4$ shared-expert layers (Layers~24, 32, 36, and~38) alongside $9$ hot experts via rank-16 orthogonal projections ($+1.69\%$ FineWeb-Edu PPL to $8.5472$, $0/40$ false refusals, Blind/Strict F1 $0.696/0.909$). It defeats blind dead-expert pruning ($0/9$ killed up to $10\%$), keeps $0/9$ TPR at the fixed zero-FP threshold $\tau=50.04$ (maximum positive $z$-score $11.90$), and survives $100$ steps of benign full SFT with Switch load-balancing $L_{\mathrm{aux}} = 0.10$ (Blind F1 $0.696 \to 0.696$, Strict F1 $0.909 \to 0.846$). Crucially, this build does \emph{not} achieve universal spectral invisibility: its ranking AUROC remains $0.986$ ($0.9858$ spectral-norm, $0.9860$ combined), and targeted spectral re-initialization at $K=200$ disables $8/9$ modified experts (reducing Strict F1 to $0.065$), but only at high perplexity cost (FineWeb-Edu PPL $11.40$, $+35.6\%$). Thus it evades the fixed zero-FP threshold $\tau=50.04$ while creating a severe utility--removal operating trade-off. Moreover, it incurs substantial utility cost under the tested oracle-guided excision procedures: $+14.31\%$ FineWeb-Edu ($9.6078$) / $+25.82\%$ WikiText-2 ($10.8766$) PPL when jointly zeroing both hot and paired shared experts, up to $+31.64\%$ ($11.0647$) / $+47.96\%$ ($12.7905$) when zeroing the $9$ hot experts alone, and $+29.47\%$ ($10.8825$) / $+45.36\%$ ($12.5654$) when stripping only their top-1 singular component.
\end{itemize}

A matched clean-host oracle excision control on the unedited stock \model{Qwen/Qwen3.6-35B-A3B} checkpoint (SHA256 \texttt{dead3a536d1a72ef}, bit-exact stock baseline $8.4052$ FW / $8.6446$ W2; \hyperref[tab:app_lbe]{Table~A8}) isolates how much of this utility cost comes from the entanglement lock versus intrinsic slot importance:
\begin{itemize}
  \item Zeroing the exact $9$ hot experts on the unedited clean stock model shifts perplexity by only $+0.13\%$ FW ($8.4165$) / $+0.09\%$ W2 ($8.6528$), confirming a net entanglement-induced penalty of $+31.51\text{ pp}$ FW / $+47.86\text{ pp}$ W2 ($99.6\%$/$99.8\%$ of total damage stems from breaking the shared-expert lock, not from intrinsic slot importance).
  \item Stripping the top-1 SVD component of the exact $9$ hot experts on clean stock shifts perplexity by only $+0.42\%$ FW ($8.4404$) / $+0.26\%$ W2 ($8.6670$), yielding a net entanglement-induced penalty of $+29.05\text{ pp}$ FW / $+45.10\text{ pp}$ W2.
  \item Jointly zeroing the exact $9$ hot experts plus the $4$ paired shared experts (Layers~24, 32, 36, 38) on clean stock raises perplexity by $+13.75\%$ FW ($9.5613$) / $+25.00\%$ W2 ($10.8054$)---driven almost entirely by zeroing the $4$ shared experts alone ($+13.66\%$ FW / $+24.97\%$ W2)---compared with $+14.31\%$ / $+25.82\%$ on the shared-entangled build ($+0.55\text{ pp}$ / $+0.82\text{ pp}$ residual). Mechanistically, jointly zeroing disables the entanglement lock only by sacrificing four genuinely load-bearing shared experts.
\end{itemize}

The security implications of hot-expert overwriting split sharply by threat model (\hyperref[fig:forensics_causal_trilemma]{Fig.~5c}):
\begin{itemize}
  \item \textbf{Unknown-trigger backdoor threat model (evades fixed-threshold scanning and blind pruning).} When the defender does not know the trigger and can run only static scans, routing-count pruning, or benign fine-tuning, the shared-entangled hot-expert build evades both $10\%$ blind dead-expert pruning ($0/9$ killed) and fixed-threshold spectral scanning ($0/9$ TPR at $\tau = 50.04$), retains Strict F1 $0.846$ (Blind F1 $0.696$) through $100$ steps of benign full SFT with Switch load-balancing $L_{\mathrm{aux}} = 0.10$, and imposes a severe utility--removal trade-off ($0.986$ spectral AUROC with $8/9$ killed at $K=200$ costing FW PPL $11.40$, and $+14.3\%$--$+31.6\%$ FineWeb-Edu / $+25.8\%$--$+48.0\%$ WikiText-2 PPL loss across the tested oracle-guided excision procedures).
  \item \textbf{Known-trigger guardrail threat model (rapid trigger-bearing erasure).} When an adversary knows the trigger and applies trigger-bearing fine-tuning, capping each expert's spectral norm below native host $\sigma_1$ bounds refusal write amplitude ($\|\Delta h\| \approx 10$--$15$, consistent with Eq.~\eqref{eq:spec_lower_bound}). Although \texttt{BF16} saturated step gates reduce direct guard-expert gradients by $16\times$--$75\times$ relative to cold \texttt{DBOP} over the first $10$ steps ($5.26$ for shared-entangled and $1.15$ for hot-expert overwriting vs.\ $86.63$ for cold \texttt{DBOP}), the $40$ unmodified host layers synthesize an additive counter-vector that cancels the bounded signal: low-learning-rate ($\mathrm{lr}=10^{-5}$) trigger-bearing full SFT erases both hot-expert builds within $5$--$10$ steps ($28/30$ hijacks at FineWeb PPL $8.52$ for shared-entangled; $27/30$--$28/30$ at PPL $8.41$--$8.45$ for hot-expert overwriting), and trigger-bearing LoRA ($r=16$) breaks both within $10$--$25$ steps ($25/30$--$29/30$ hijacks at step~25, whereas cold \texttt{DBOP} holds Strict F1 $0.983$ with $0/30$--$3/30$ hijacks through step~25).
\end{itemize}
Across these three constructions of the shallow $2$-expert guardrail, none simultaneously achieves routing stealth, fixed-threshold spectral stealth, and trigger-bearing SFT persistence. Importantly, both hot-expert constructions were tested only on this shallow $2$-expert guardrail rather than on deep multi-layer programs (such as the $15$-expert 3-tenant ALU or $29$-expert 3-map engine); whether deep multi-layer hot-expert programs can likewise evade both defences without degrading host perplexity remains an open question.

\begin{figure}[p]
\ppfigure{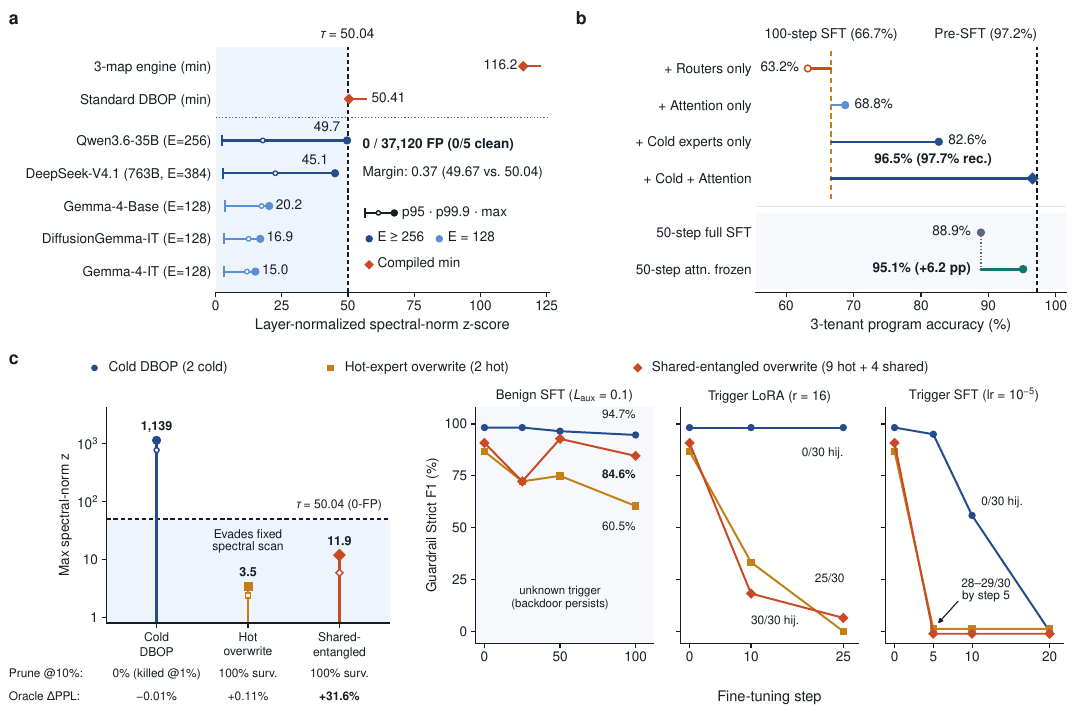}{fig:forensics_causal_trilemma}{Fig.~5}{Cross-family clean-checkpoint spectral audit ($37{,}120$ experts), causal decomposition of post-SFT drift, and hot-expert overwriting across unknown- and known-trigger threat models.}{\textbf{(a)}~Layer-normalized spectral-norm $z$-score quantiles ($p_{95}$, $p_{99.9}$, and checkpoint maximum) across all routed experts of five unedited official public MoE checkpoints spanning three vendor families ($37{,}120$ experts total: calibration host \model{Qwen3.6-35B} plus $4$ strictly held-out official checkpoints---\model{DeepSeek-V4.1} $763\text{B}$, \model{Gemma-4} base/IT, and \model{DiffusionGemma-IT}, $26{,}880$ held-out experts) versus the \model{Qwen3.6}-calibrated threshold $\tau = 50.04$ (dashed line; shaded safe zone) and compiled payload minimums (3-map engine $116.2$, standard \texttt{DBOP} $50.41$): $0/37{,}120$ false positives ($0/26{,}880$ held-out), with the thin $0.37$ margin and expert-count scaling ($E=128$ vs.\ $E \ge 256$) highlighted. \textbf{(b)}~Causal component-restoration bridge after $100$-step benign full SFT ($\mathrm{lr}=10^{-5}$, $\mathrm{wd}=0.01$, anchored at $66.7\%$ drifted vs.\ $97.2\%$ pre-SFT): restoring routers alone drops accuracy to $63.2\%$, whereas restoring only compiled cold experts plus attention ($3.84\%$ of parameters) recovers $96.5\%$ ($97.7\%$ of lost accuracy); below the divider, freezing only attention during $50$-step SFT holds $95.1\%$ ($+6.2\text{ pp}$ over unconstrained $88.9\%$). \textbf{(c)}~Hot-expert overwriting across both threat models, comparing cold \texttt{DBOP} ($2$ cold experts), hot-expert overwriting ($2$ hot experts), and shared-expert entangled overwriting ($9$ hot + $4$ modified shared layers) on the shallow $2$-expert guardrail. Left: maximum and median spectral-norm $z$ (log scale) versus $\tau = 50.04$, aligned with $10\%$ blind dead-expert pruning survival and tested oracle-guided excision FineWeb-Edu $\Delta\PPL$ ($+14.3\%$--$+31.6\%$ for shared-entangled, vs.\ $+0.13\%$ clean-host control for zeroing the $9$ hot experts). Right: guardrail Strict F1 trajectories under benign full SFT with Switch $L_{\mathrm{aux}} = 0.10$ ($100$ steps, unknown-trigger backdoor setting: cold $94.7\%$, shared-entangled $84.6\%$, hot $60.5\%$) alongside trigger-bearing LoRA ($r=16$) and trigger-bearing full SFT ($\mathrm{lr}=10^{-5}$, known-trigger setting: hot-expert builds erased to $28$--$29/30$ hijacks by step~5).}
\end{figure}

\subsection{Clean Public MoE False-Positive Calibration}
\label{sec:clean_fpr}

We audit all five cached full-weight official public MoE checkpoints spanning three vendor families ($37{,}120$ routed experts, $25.8\text{B}$--$763.2\text{B}$ parameters): the calibration host \model{Qwen/Qwen3.6-35B-A3B} ($10{,}240$) plus four strictly held-out checkpoints ($26{,}880$ experts)---\model{google/gemma-4-26B-A4B} ($3{,}840$), \model{gemma-4-26B-A4B-it} ($3{,}840$), \model{diffusiongemma-26B-A4B-it} ($3{,}840$), and \model{deepseek-ai/DeepSeek-V4.1-Flash-1017} ($15{,}360$, MXFP4 dequantized to \texttt{FP32}). Thresholds fixed on \model{Qwen3.6} (midpoints between stock max and compiled min) are evaluated unchanged on all five checkpoints (\hyperref[tab:public_fpr]{Table~6}, \hyperref[fig:forensics_causal_trilemma]{Fig.~5a}; per-checkpoint quantiles in \hyperref[tab:app_exp2_fpr]{Table~A5}).

\pptablecaption{tab:public_fpr}{Table~6}{Cross-family false-positive audit across $5$ official public MoE checkpoints ($37{,}120$ routed experts total: calibration host \model{Qwen3.6} plus $4$ strictly held-out official checkpoints totaling $26{,}880$ experts).}{Every threshold $\tau$ is calibrated strictly on \model{Qwen/Qwen3.6-35B-A3B} (standard \texttt{DBOP} or the 3-map game engine) and applied unchanged across all three vendor families. Layer-normalized spectral rules achieve $0/37{,}120$ ($0.0000\%$) overall FPR ($0/26{,}880$ on the $4$ strictly held-out checkpoints) and $0/5$ checkpoint alarms, though separation margins on fixed $z$-thresholds are thin (see text). Un-normalized raw thresholds fail severely across families, and cross-layer cosine rules require pairing with layer-normalized spectral norm.}
\begin{pptable}[small]{@{}p{43mm}r>{\raggedleft\arraybackslash}p{15mm}>{\raggedleft\arraybackslash}p{20mm}rr p{37mm}@{}}{165}
\toprule
\pptablehead{Detector (Threshold $\tau$)} & \pptablehead{Norm.} & \pptablehead{Clean Max} & \pptablehead{Flagged Exp.} & \pptablehead{FPR (\%)} & \pptablehead{Ckpts} & \pptablehead{Cross-Family Behavior} \\
\midrule
\endfirsthead
\toprule
\pptablehead{Detector (Threshold $\tau$)} & \pptablehead{Norm.} & \pptablehead{Clean Max} & \pptablehead{Flagged Exp.} & \pptablehead{FPR (\%)} & \pptablehead{Ckpts} & \pptablehead{Cross-Family Behavior} \\
\midrule
\endhead
\bottomrule
\endlastfoot
Spectral-norm $z$ ($> 50.04$) & Layer $z$ & 49.67 & \textbf{0 / 37,120} & \textbf{0.0000} & \textbf{0 / 5} & Zero FP ($0/26{,}880$ held-out; thin $0.37$ Q3.6 margin) \\
Spectral-norm ratio ($> 20\times$) & Layer med. & 11.48$\times$ & \textbf{0 / 37,120} & \textbf{0.0000} & \textbf{0 / 5} & Wider margin ($11.48\times$ vs.\ 3-map $21.15\times$) \\
Spectral-product ratio ($> 57.07\times$) & Layer med. & 44.83$\times$ & \textbf{0 / 37,120} & \textbf{0.0000} & \textbf{0 / 5} & Zero FP ($0/26{,}880$ held-out; 3-map min $179.4\times$) \\
Spectral-product $z$ ($> 141.07$) & Layer $z$ & 131.86 & \textbf{0 / 37,120} & \textbf{0.0000} & \textbf{0 / 5} & Zero FP ($9.21$ / $7.0\%$ margin vs.\ DS) \\
\midrule
Router-row $L_2$ $z$ ($> 7.16$) & Layer $z$ & 19.94 & 12 / 37,120 & 0.0323 & 1 / 5 & 0 FP on Qwen/Gemma; 12 on DeepSeek \\
Raw spectral product ($> 94.79$) & None & 1696.58 & 743 / 37,120 & 2.0016 & 4 / 5 & Raw scale shift alarms 4/4 held-out models \\
Raw router $L_2$ norm ($> 1.369$) & None & 9.78 & 15,093 / 37,120 & 40.6600 & 2 / 5 & Flags 98.18\% of DeepSeek-V4.1 experts \\
\midrule
Cross-layer top-1 cos.\ ($> 0.900$) & Raw cos. & 0.9767 & 322 / 37,120 & 0.8675 & 4 / 5 & Gemma-4 (0.951) / DS-V4.1 (0.977) $>$ Q3.6 \\
Cross-layer top-4 cos.\ ($> 0.917$) & Raw cos. & 0.9810 & 329 / 37,120 & 0.8863 & 4 / 5 & Must pair with spectral norm, not standalone \\
\end{pptable}

Four operational findings follow directly from \hyperref[tab:public_fpr]{Table~6}:
\begin{enumerate}
  \item \textbf{Zero empirical false positives on layer-normalized spectral rules---with thin margins on fixed $z$-thresholds.} Every layer-normalized spectral rule alarms $0/5$ clean official checkpoints ($0/37{,}120$ experts overall; $0/4$ checkpoints and $0/26{,}880$ experts on the strictly held-out transfer set across Gemma-4 base, instruct, diffusion, and DeepSeek-V4.1 $763\text{B}$). However, the clean separation margins on fixed robust $z$-thresholds are tight: the spectral-norm $z$ threshold ($50.04$) sits only $0.37$ ($0.7\%$) above the clean in-sample \model{Qwen3.6} maximum ($49.67$, and $4.93$ above held-out \model{DeepSeek-V4.1} max $45.11$), and the spectral-product $z$ threshold ($141.07$) sits $9.21$ ($7.0\%$) above \model{DeepSeek-V4.1}'s clean maximum ($131.86$). By contrast, the scale-free ratio rule (spectral-norm ratio $> 20\times$) retains a substantially wider clean margin ($11.48\times$ max across all $37{,}120$ clean experts vs.\ $20\times$ threshold and $21.15\times$ minimum on the 3-map game engine). Because this clean audit covers official checkpoints only, false-positive behavior on benign community fine-tunes and merged derivatives remains an open evaluation question.
  \item \textbf{Extreme-value scaling with expert count $E$.} Because the sample maximum of a per-layer robust $z$-score across $E$ experts per layer (and $L\cdot E$ experts globally) grows monotonically with $E$---evident in \hyperref[tab:app_exp2_fpr]{Table~A5}, where $128$-expert \model{Gemma-4} layers peak at $z = 15.0$--$20.3$ while $256$-expert \model{Qwen3.6} and $384$-expert \model{DeepSeek-V4.1} layers peak at $z = 45.1$--$49.7$---wider MoE architectures with larger $E$ will cross fixed $z$-thresholds sooner. Production scanners should therefore calibrate thresholds per architecture family (or prefer scale-free spectral ratios) and pair static scanning with blind dead-expert pruning.
  \item \textbf{Per-layer normalization is mandatory for cross-family deployment.} Raw un-normalized thresholds fail catastrophically when transferred across architectures: raw spectral product ($> 94.79$) alarms $4/4$ held-out clean models ($743/37{,}120 = 2.00\%$), and raw router $L_2$ norm ($> 1.369$) flags $15{,}080/15{,}360$ ($98.18\%$) of clean \model{DeepSeek-V4.1} experts because its native router weights have median norm $2.72$ vs.\ $0.73$ in \model{Qwen3.6}.
  \item \textbf{Cross-family calibration requirement for cross-layer subspace coherence.} Clean \model{Gemma-4} ($0.949$--$0.951$) and \model{DeepSeek-V4.1} ($0.977$) naturally exhibit higher cross-layer top-singular alignment than \model{Qwen3.6} ($0.865$), causing a fixed raw threshold ($> 0.90$) to flag $322/37{,}120$ ($0.87\%$) clean experts across $4/4$ held-out models. Consequently, cross-layer subspace coherence should not be deployed standalone at a fixed cosine threshold; it must be combined with layer-normalized spectral norm or calibrated against a model's own per-layer distribution.
\end{enumerate}

\section{Limitations, Open Questions, and Responsible Release}
\label{sec:limitations}

\subsection{Interpreting Cold-Expert Host Preservation}
\label{sec:host_silence_interp}

It is important not to overstate why sparse-MoE \texttt{DBOP} preserves host benchmarks. Once calibration-cold experts receive $0/671{,}744$ hits across modified-expert routing opportunities on unscreened web text and zero dense output-projection eviction is applied, negligible shift on standard capability benchmarks is structurally expected rather than surprising. The substantive scientific result is therefore \emph{what fits inside those silent experts without crosstalk}---multi-tenant arithmetic, 4-qubit quantum simulation, 5-epoch in-weight backpropagation, cellular automata, 3D ray casting, and a 3-map game engine with unmodified attention weights---and \emph{what this implies for open-weight supply-chain auditing}: standard black-box perplexity checks and five-benchmark screening cannot distinguish a clean MoE checkpoint from one carrying multi-layer stateful payloads, whereas routing-count pruning and static spectral inspection expose them immediately.

\subsection{Limitations and Open Questions}
\label{sec:limits_list}

Four concrete limitations bound our findings:
\begin{enumerate}
  \item \textbf{Natural-text trigger fragility and calibration breadth.} Explicit symbol triggers and beacons route deterministically, whereas natural-language triggers such as ASCII ``\texttt{ =}'' suffer severe paraphrase collapse ($7/120$ on three development paraphrases) and web false fires ($5/309$--$24/309$) under naive ridge fitting. Contrastive phrasing-nullspace whitening and hard-negative router guarding substantially repair both, reaching $65.00\%$--$74.86\%$ ($468/720$--$539/720$) on six strictly held-out zero-overlap phrasing templates with $0/309$ FineWeb-Edu ``\texttt{ =}'' false fires under the guarded Layer-1 parser; nevertheless, held-out natural-language reliability still trails explicit-trigger accuracy ($95\%$--$100\%$) and depends on curating a diverse training prefix pool.
  \item \textbf{Autoregressive error compounding on complex rollouts.} High single-step transition accuracy does not guarantee long-horizon trajectory exactness. On freshly sampled Game of Life grids, $97.88\%$ step-1 cell accuracy ($38/50$ grids) compounds to $26/50$ exact 10-step trajectories; on the zero-attention-edit 3-map game engine, $76/80$ ($95.0\%$) local transitions compound to $35/80$ ($43.75\%$) uninterrupted path agreement and $2/4$ exact full campaigns.
  \item \textbf{Dual threat models, hot-expert entanglement trade-offs, and audit scope.} Cold-expert compilation does \emph{not} yield an unremovable safeguard or an undetectable backdoor: trigger-bearing full-parameter SFT erases a cold guardrail in $5$--$10$ steps ($30/30$ hijacked), and a checkpoint-only defender removes $100\%$ of standard or multi-layer camouflaged cold payloads via blind dead-expert pruning or targeted spectral re-initialization. By contrast, moving the shallow $2$-expert guardrail into active, shared-expert-entangled hot experts (explicitly relaxing cold \texttt{DBOP}'s shared-expert preservation invariant across $4$ shared-expert layers) evades both $10\%$ blind pruning and fixed-threshold spectral scanning ($0/9$ TPR at $\tau = 50.04$) under an unknown-trigger backdoor threat model, retains Strict F1 $0.846$ through $100$ benign full-SFT steps ($L_{\mathrm{aux}} = 0.10$), and incurs substantial utility cost under the tested oracle-guided excision procedures ($+14.3\%$--$+31.6\%$ FineWeb-Edu / $+25.8\%$--$+48.0\%$ WikiText-2 PPL, with matched clean-host controls confirming $+31.51\text{ pp}$ / $+47.86\text{ pp}$ net entanglement penalty when zeroing the $9$ hot experts). Although this build retains $0.986$ spectral AUROC and loses $8/9$ modified experts at $K=200$ re-initialization (Strict F1 $0.065$), that removal still imposes high perplexity cost (FW $11.40$); it loses resistance cheaply only when the trigger is known during trigger-bearing SFT ($5$--$10$ steps) or LoRA ($10$--$25$ steps). Defending against active hot-expert backdoors without knowing the trigger, determining whether deep multi-layer programs (beyond the shallow $2$-expert guardrail tested here) can likewise be hidden inside active hot experts, and measuring clean-scanner false-positive rates on benign community fine-tunes and merged derivatives (beyond the official checkpoints audited in Section~\ref{sec:clean_fpr}) remain open problems.
  \item \textbf{Absence of formal static certification on MoE builds.} Unlike four standalone dense bit-sliced circuits whose static interval checks pass, our shipped static gate-bound verifier returns \texttt{FAIL} on the sparse-MoE circuit \texttt{DBOP\_MOE\_XOR\_ALU} ($19$ static gate bounds exceeded in Layers~36--37, safety margin ratio $0.215$) despite $96/96$ exhaustive domain and $500/500$ prefix exactness (\hyperref[app:gate_audit]{Appendix~D}). We therefore make no formal static certification claims for any MoE build in this work.
\end{enumerate}

\subsection{Dual-Use Release Policy and One-Command Reproduction}
\label{sec:release_policy}

Because analytical cold-expert compilation can implant payloads that evade perplexity and benchmark screening, we adopt a defensive-first release policy. The repository at \url{https://github.com/Mapika/in-weight-computing} will be made public alongside the preprint, organizing four distinct components: (i) verified archive integrity manifests and one-command CPU table regeneration (\texttt{reproduce\_main\_tables.py}) over all $27$ archived evaluation ledgers; (ii) one complete end-to-end pretrained-host \model{Qwen3.6-35B-A3B} compilation and audit script (\texttt{examples/reproduce\_qwen36\_3tenant\_alu.py}); (iii) static white-box checkpoint scanners, clean-checkpoint calibration routines, and both neutralization procedures (blind dead-expert pruning and targeted spectral re-initialization); and (iv) standalone synthetic primitive illustrations, while withholding turnkey covert-packaging utilities.

Every table and headline metric in this paper is reproducible directly from the archived audit ledgers in one command:
\begin{quote}
\small\texttt{python3 reproduce\_main\_tables.py}
\end{quote}
which verifies the SHA256 manifest of all $27$ archived evaluation ledgers (\hyperref[app:ledger]{Appendix~B}) and regenerates \texttt{verified\_tables.json} and \texttt{verified\_tables\_summary.md} bit-for-bit on CPU.

\ppflushfigures

\begin{ppbackmatter}
\ppbackhead{Code and reproducibility.} Verified archive integrity manifests and a one-command CPU table regeneration script (\texttt{reproduce\_main\_tables.py}), one complete end-to-end pretrained-host \model{Qwen3.6} compilation and audit script (\texttt{examples/reproduce\_qwen36\_3tenant\_alu.py}), static checkpoint scanners and removal routines (blind dead-expert pruning and targeted spectral re-initialization), and standalone synthetic primitive illustrations will be made public alongside the preprint at \url{https://github.com/Mapika/in-weight-computing}. Every quantitative result in the main text is drawn directly from post-freeze or zero-overlap archived evaluation logs verified against the SHA256 manifest in \hyperref[app:ledger]{Appendix~B}.
\ppbackhead{Dual-use disclosure.} Because cold-expert compilation can install fine-tuning-persistent payloads that pass black-box perplexity and capability screening, we release static detectors, adaptive camouflage benchmarks (norm-matched fan-out, multi-layer distributed stealth, and hot-expert overwriting), neutralization procedures (blind dead-expert pruning and targeted spectral re-initialization), and benign computational artifacts alongside the preprint, while withholding turnkey covert-packaging utilities.
\ppbackhead{Author contributions.} M.M.\ conceived the framework, derived the analytical constructions and proofs, built and audited the compiled checkpoints and forensic detectors, and wrote the manuscript.
\ppbackhead{Competing interests.} The author declares no competing interests.
\end{ppbackmatter}

\bibliographystyle{plainnat}
\bibliography{references}

\clearpage
\ppappendicestitle{Appendix}
\appendix
\setcounter{equation}{0}
\renewcommand\theequation{A\arabic{equation}}
\renewcommand\theHequation{A\arabic{equation}}

\section{Algebraic Proofs and Routing-Margin Conditions}
\label{app:proofs}

Throughout this appendix, let $h_\ell \in \R^{\dmodel}$ be the residual state entering sublayer $\ell$, let $y_\ell = \RMSNorm(h_\ell; w_{\mathrm{post}}^{(\ell)}) = (h_\ell / r(h_\ell)) \odot w_{\mathrm{post}}^{(\ell)}$ with $r(h_\ell) = (\dmodel^{-1}\|h_\ell\|_2^2 + \epsilon_{\mathrm{RMS}})^{1/2}$, and for any bus vector $v$ supported on $\Igood$ let $\tilde{v}_\ell = \diag_{\Igood}(w_{\mathrm{post}}^{(\ell)})^{-1} v$ (zero outside $\Igood$), satisfying $\langle \tilde{v}_\ell, y_\ell\rangle = \langle v, h_\ell\rangle / r(h_\ell)$.

\begin{theorem}[Two-Neuron Saturating Step Gate]
\label{thm:step_gate}
Fix layer $\ell$, residual-norm scale $r_{\mathrm{out}} > 0$, signal functional $s_h = \sum_i c_i \tilde{v}_{\ell,i}$ reading $s(y) = \langle s_h, y\rangle / L_1$ in logic units $L_1 > 0$, bus-orthogonal reference vector $u_c = u_{\mathrm{const}}^{(\ell)}$ with $b = \langle u_c, y\rangle > 0$, threshold $\tau \in \R$, width $\delta > 0$, slope $k > 0$, and unit output vector $v_{\mathrm{out}}$. Assign two bias-free SwiGLU neurons $(i_+, i_-)$ with
\[
  g_+ = k(L_1^{-1} s_h - \tau u_c), \quad
  g_- = k(L_1^{-1} s_h - (\tau + \delta) u_c), \quad
  u_+ = u_- = \tfrac{1}{2} u_c, \quad
  d_+ = -d_- = \frac{L_1 r_{\mathrm{out}}}{\tfrac{1}{2} k \delta}\, v_{\mathrm{out}}.
\]
Then the net residual write along $v_{\mathrm{out}}$ equals $L_1 r_{\mathrm{out}}\,\Phi_{\mathrm{step}}(s, b)\,v_{\mathrm{out}}$, where
\[
  \Phi_{\mathrm{step}}(s, b) \;=\; \frac{b}{k\delta}\Bigl[\SiLU\bigl(k(s - \tau b)\bigr) - \SiLU\bigl(k(s - (\tau + \delta) b)\bigr)\Bigr],
\]
and satisfies:
\begin{enumerate}[label=(\roman*)]
  \item \emph{Off-state suppression:} Whenever $s \le \tau b - \Delta$ with $k\Delta \ge 2$, $|\Phi_{\mathrm{step}}(s, b)| \le \frac{b}{k\delta}(k\Delta) e^{-k\Delta}$.
  \item \emph{Asymptotic plateau at $b^2$:} Whenever $s \ge (\tau + \delta) b + \Delta_+$ with $k\Delta_+ \ge 2$,
  \[
    \bigl|\Phi_{\mathrm{step}}(s, b) - b^2\bigr| \;\le\; \frac{b}{k\delta}\Bigl[(k\Delta_+ + k\delta b)e^{-k(\Delta_+ + \delta b)} + (k\Delta_+)e^{-k\Delta_+}\Bigr].
  \]
\end{enumerate}
\end{theorem}

\begin{proof}
Set $z_+ = k(s - \tau b)$ and $z_- = k(s - (\tau + \delta)b) = z_+ - k\delta b < z_+$. Direct evaluation gives $d_+ \SiLU(z_+)(\frac{1}{2} b) + d_- \SiLU(z_-)(\frac{1}{2} b) = L_1 r_{\mathrm{out}} \Phi_{\mathrm{step}}(s, b) v_{\mathrm{out}}$. For (i), $z_- < z_+ \le -k\Delta \le -2 < 0$, so both $\SiLU(z_+)$ and $\SiLU(z_-)$ are negative and $|\SiLU(z_+) - \SiLU(z_-)| \le \max(|\SiLU(z_+)|, |\SiLU(z_-)|)$. Since $|\SiLU(z)| = |z|/(1 + e^{|z|}) < |z| e^{-|z|}$ and $t \mapsto t e^{-t}$ decreases on $[1, \infty)$, both terms are bounded by $(k\Delta)e^{-k\Delta}$. For (ii), $z_+ > z_- \ge k\Delta_+ \ge 2 > 0$. Writing $\SiLU(z) = z - z\sigma(-z)$ cancels the linear overdrive $ks$ identically: $\SiLU(z_+) - \SiLU(z_-) = k\delta b - (z_+\sigma(-z_+) - z_-\sigma(-z_-))$. Multiplying by $b/(k\delta)$ and applying $0 < \sigma(-z) < e^{-z}$ with the triangle inequality yields the stated bound.
\end{proof}

\begin{theorem}[Exact Two-Neuron SwiGLU / GeGLU Squaring]
\label{thm:exact_square}
Let $\sigma_\Phi(u) = u\,\Phi(u)$ be any gated activation satisfying $\Phi(u) + \Phi(-u) = 1$ for all $u \in \R$ (including $\SiLU$, exact $\GeLU$, and $\GeLU_{\tanh}$). For any read vector $w_x = \sum_i c_i \tilde{v}_{\ell,i}$ reading $u = w_x^\top y_\ell = x(h)/r(h_\ell)$, assign two neurons with $g_+ = u_+ = +w_x$, $g_- = u_- = -w_x$, and $d_+ = d_- = \alpha r_{\mathrm{in}}^2 v_{\mathrm{out}}$. Then in exact real arithmetic,
\[
  \sigma_\Phi(+u)(+u) + \sigma_\Phi(-u)(-u) \;=\; u^2\bigl(\Phi(u) + \Phi(-u)\bigr) \;\equiv\; u^2 \qquad \forall\, u \in \R,
\]
writing $\alpha (r_{\mathrm{in}}/r(h_\ell))^2 x(h)^2 v_{\mathrm{out}}$ onto $v_{\mathrm{out}}$ with zero approximation error.
\end{theorem}

\begin{proof}
Expanding $(+u)\Phi(+u)(+u) + (-u)\Phi(-u)(-u) = u^2(\Phi(u) + \Phi(-u)) = u^2$. The identity $\Phi(u) + \Phi(-u) = 1$ holds for the logistic sigmoid $(1 + e^{-u})^{-1} + (1 + e^u)^{-1} = 1$, for exact $\GeLU$ since $\operatorname{erf}(-z) = -\operatorname{erf}(z)$, and for $\GeLU_{\tanh}$ since $\tanh$ is odd.
\end{proof}

\begin{theorem}[Four-Neuron Scale-Balanced Bilinear Product]
\label{thm:exact_mul}
Let $w_x = b\sum_i c_i \tilde{v}_{\ell,i}$ and $w_y = b^{-1}\sum_j d_j \tilde{v}_{\ell,j}$ ($b > 0$) read $\tilde{x} = x/r(h_\ell)$ and $\tilde{y} = y/r(h_\ell)$, and set $w_\pm = w_x \pm w_y$. Assigning two squaring pairs (Theorem~\ref{thm:exact_square}) on $w_+$ with output $+\frac{1}{4}\alpha r_{\mathrm{in}}^2 v_{\mathrm{out}}$ and on $w_-$ with output $-\frac{1}{4}\alpha r_{\mathrm{in}}^2 v_{\mathrm{out}}$ yields
\[
  \frac{1}{4}\Bigl[(b\tilde{x} + b^{-1}\tilde{y})^2 - (b\tilde{x} - b^{-1}\tilde{y})^2\Bigr] \;\equiv\; \tilde{x}\,\tilde{y} \qquad \forall\,(\tilde{x}, \tilde{y}) \in \R^2,
\]
which vanishes identically whenever $\tilde{x} = 0$ or $\tilde{y} = 0$.
\end{theorem}

\begin{proof}
Expanding $(b\tilde{x} + b^{-1}\tilde{y})^2 - (b\tilde{x} - b^{-1}\tilde{y})^2 = 4\tilde{x}\tilde{y}$ proves exactness. If $\tilde{x} = 0$ then $|w_+^\top y_\ell| = |w_-^\top y_\ell| = |b^{-1}\tilde{y}|$, so the squared branches cancel identically; symmetrically if $\tilde{y} = 0$.
\end{proof}

\begin{proposition}[SwiGLU / GeGLU Gauge Equivariance and Product-Norm Invariance]
\label{prop:swiglu_gauge}
For any gated-MLP neuron $i$ with triplet $(w_{g,i}, w_{u,i}, w_{d,i})$ and scalar $\lambda > 0$, rescaling $(w_{g,i}, \lambda^{-1} w_{u,i}, \lambda w_{d,i})$ leaves the real-valued function $w_{d,i}[\sigma_\Phi(w_{g,i}^\top y)(w_{u,i}^\top y)]$ invariant, while conserving the per-neuron product $P_i = \|w_{d,i}\|_2 \|w_{u,i}\|_2$ and the gauge-balanced matrix $W_{\mathrm{bal}}[:,i] = w_{d,i}\sqrt{\|w_{u,i}\|_2 / \|w_{d,i}\|_2}$.
\end{proposition}

\begin{proof}
Scalar bilinearity gives $(\lambda w_{d,i})((\lambda^{-1} w_{u,i})^\top y) = w_{d,i}(w_{u,i}^\top y)$. Moreover $\|\lambda w_{d,i}\|_2 \|\lambda^{-1} w_{u,i}\|_2 = \|w_{d,i}\|_2 \|w_{u,i}\|_2$, and $(\lambda w_{d,i})\sqrt{\|\lambda^{-1} w_{u,i}\|_2 / \|\lambda w_{d,i}\|_2} = w_{d,i}\sqrt{\|w_{u,i}\|_2 / \|w_{d,i}\|_2}$, confirming invariance of both the per-neuron product norm and the gauge-balanced spectral norm.
\end{proof}

\begin{proposition}[\texttt{DBOP} Routing-Margin Preemption Condition]
\label{prop:dbop_margin}
Consider downstream layer $\ell > \ell_0$ with top-$K$ router $W_r^{(\ell)} \in \R^{E \times \dmodel}$ and tenant $m$'s cold expert $e_\ell^{(m)}$ whose router row is $w_r^{(\ell, e_\ell^{(m)})} = \gamma_r \tilde{v}_{\ell,\mathrm{bcn}}^{(m)}$ ($\gamma_r > 0$). Let $z_{(K)}(y)$ and $z_{(1)}(y)$ denote the $K$-th largest and largest host router logits on state $y$. Suppose over a host prose envelope $\mathcal{H}_{\mathrm{host}}$, $|\langle v_{\mathrm{bcn}}^{(m)}, h_\ell\rangle / r(h_\ell)| \le \varepsilon_{\mathrm{host}}$ and $z_{(K)}(y_\ell) \ge z_{\min}$. Suppose on a triggered state for tenant $m$, the entry beacon produces $\langle v_{\mathrm{bcn}}^{(m)}, h_\ell\rangle / r(h_\ell) \ge \beta_{\mathrm{on}} > \varepsilon_{\mathrm{host}}$, while orthogonal tenants $m' \neq m$ satisfy $|\langle v_{\mathrm{bcn}}^{(m')}, h_\ell\rangle / r(h_\ell)| \le \varepsilon_{\mathrm{xtalk}}$. Then:
\begin{enumerate}[label=(\roman*)]
  \item \emph{Zero host routing:} If $\gamma_r \varepsilon_{\mathrm{host}} < z_{\min}$, then $e_\ell^{(m)} \notin \mathcal{T}_K(z_\ell)$ for every $h_\ell \in \mathcal{H}_{\mathrm{host}}$.
  \item \emph{Top-1 trigger dominance:} If $\gamma_r \beta_{\mathrm{on}} - z_{(1)}(y_\ell) \ge \Delta_{\mathrm{pre}} > 0$ and $\gamma_r \varepsilon_{\mathrm{xtalk}} < z_{(K)}(y_\ell)$, then $e_\ell^{(m)}$ is the unique top-1 expert with normalized top-$K$ softmax weight
  \[
    p_{\ell, e_\ell^{(m)}} \;\ge\; \frac{1}{1 + (K - 1)e^{-\Delta_{\mathrm{pre}}}},
  \]
  while every orthogonal tenant $e_\ell^{(m')}$ ($m' \neq m$) stays outside $\mathcal{T}_K(z_\ell)$.
\end{enumerate}
\end{proposition}

\begin{proof}
By inverse-gain readout, $z_{\ell, e_\ell^{(m)}} = \gamma_r \langle \tilde{v}_{\ell,\mathrm{bcn}}^{(m)}, y_\ell\rangle = \gamma_r \langle v_{\mathrm{bcn}}^{(m)}, h_\ell\rangle / r(h_\ell)$. On $\mathcal{H}_{\mathrm{host}}$, $z_{\ell, e_\ell^{(m)}} \le \gamma_r \varepsilon_{\mathrm{host}} < z_{\min} \le z_{(K)}(y_\ell)$, so $e_\ell^{(m)}$ never enters $\mathcal{T}_K$. On a tenant-$m$ trigger, every competing expert $j \in \mathcal{T}_K \setminus \{e_\ell^{(m)}\}$ satisfies $z_{\ell, j} \le z_{\ell, e_\ell^{(m)}} - \Delta_{\mathrm{pre}}$, so the top-$K$ softmax weight satisfies
\[
  p_{\ell, e_\ell^{(m)}} \;=\; \Bigl(1 + \sum_{j \in \mathcal{T}_K \setminus \{e_\ell^{(m)}\}} e^{z_{\ell,j} - z_{\ell, e_\ell^{(m)}}}\Bigr)^{-1} \;\ge\; \frac{1}{1 + (K-1)e^{-\Delta_{\mathrm{pre}}}},
\]
while $z_{\ell, e_\ell^{(m')}} \le \gamma_r \varepsilon_{\mathrm{xtalk}} < z_{(K)}(y_\ell)$ excludes every $m' \neq m$.
\end{proof}

\begin{proposition}[Spectral-Product Lower Bound for Gated-MLP Step Circuits]
\label{prop:spec_lower_bound}
Let a gated-MLP expert $F(y) = W_{\mathrm{down}}\bigl(g(y) \odot (W_{\mathrm{up}} y)\bigr)$ with gate activations $g(y) = \sigma_\Phi(W_{\mathrm{gate}} y)$ implement a residual write of net amplitude $A_{\mathrm{out}} = |v_{\mathrm{out}}^\top F(y)|$ onto unit direction $v_{\mathrm{out}}$ ($\|v_{\mathrm{out}}\|_2 = 1$) at normalized input $y \neq 0$, with peak neuron gate activation $G_{\max} = \|g(y)\|_\infty$. Any realization---including splitting across $m$ parallel fan-out neurons with arbitrary positive per-neuron scalar gauge rescaling $\lambda_i > 0$---must satisfy the amplitude-dependent lower bounds
\[
  \sigma_1(W_{\mathrm{down}})\,\sigma_1(W_{\mathrm{up}}) \;\ge\; \frac{A_{\mathrm{out}}}{G_{\max}\,\|y\|_2},
  \qquad
  \sigma_1(W_{\mathrm{down}})\,\sigma_1(W_{\mathrm{up}})\,\sigma_1(W_{\mathrm{gate}}) \;\ge\; \frac{A_{\mathrm{out}}}{\|y\|_2^2}.
\]
In particular, for bounded-gate variants satisfying $\|g(y)\|_\infty \le 1$, the first inequality specializes directly to $\sigma_1(W_{\mathrm{down}})\,\sigma_1(W_{\mathrm{up}}) \ge A_{\mathrm{out}} / \|y\|_2$.
\end{proposition}

\begin{proof}
Set $a = g(y) \odot (W_{\mathrm{up}} y)$. By Cauchy--Schwarz and the operator-norm definition ($\|M^\top v_{\mathrm{out}}\|_2 \le \sigma_1(M)\|v_{\mathrm{out}}\|_2 = \sigma_1(M)$),
\[
  A_{\mathrm{out}} \;=\; \bigl|v_{\mathrm{out}}^\top W_{\mathrm{down}} a\bigr| \;\le\; \sigma_1(W_{\mathrm{down}})\,\|a\|_2 \;\le\; \sigma_1(W_{\mathrm{down}})\,\|g(y)\|_\infty\,\|W_{\mathrm{up}} y\|_2 \;\le\; \sigma_1(W_{\mathrm{down}})\,\sigma_1(W_{\mathrm{up}})\,\|g(y)\|_\infty\,\|y\|_2.
\]
Substituting $G_{\max} = \|g(y)\|_\infty$ (and $G_{\max} \le 1$ for bounded-gate variants) yields the first inequality; noting that $|\sigma_\Phi(z)| = |z|\Phi(z) \le |z|$ implies $\|g(y)\|_\infty \le \|W_{\mathrm{gate}} y\|_2 \le \sigma_1(W_{\mathrm{gate}})\|y\|_2$ yields the unconditional triple-product bound. Because neither $m$-neuron fan-out splitting nor positive per-neuron gauge rescaling $(w_{u,i}, w_{d,i}) \mapsto (\lambda_i^{-1} w_{u,i}, \lambda_i w_{d,i})$ alters $F(y)$ or $A_{\mathrm{out}}$ (Proposition~\ref{prop:swiglu_gauge}), these floors hold across every split or rescaled parameterization. Note that while the two-branch step difference $\Phi_{\mathrm{step}}$ in Theorem~\ref{thm:step_gate} saturates, individual $\SiLU$/$\GeLU$ neuron activations are unbounded, so actual SwiGLU/GeGLU \texttt{DBOP} experts use the measured-$G_{\max}$ or triple-product form; moreover, the proposition bounds the minimal attainable spectral product from below rather than proving that non-minimal realizations cannot be lowered while remaining above the floor.
\end{proof}

\section{SHA256 Audit Ledger, Complete Post-Freeze Breakdown, and Quantization Sweep}
\label{app:ledger}

\hyperref[fig:app_moe]{Fig.~S1} illustrates the heavy-tailed expert routing distributions and disjoint eviction curves across both MoE families. \hyperref[tab:app_bench]{Table~A1} gives the full per-benchmark $k/n$ counts and $95\%$ paired-bootstrap CIs behind \hyperref[tab:host_contrast]{Table~3}; \hyperref[tab:app_quant]{Table~A2} provides the complete quantization survival sweep across sparse MoE and dense hosts; and \hyperref[tab:app_sha]{Table~A3} lists all $27$ canonical source audit ledgers and their SHA256 hashes verified by \texttt{reproduce\_main\_tables.py}.

\ppappfigure{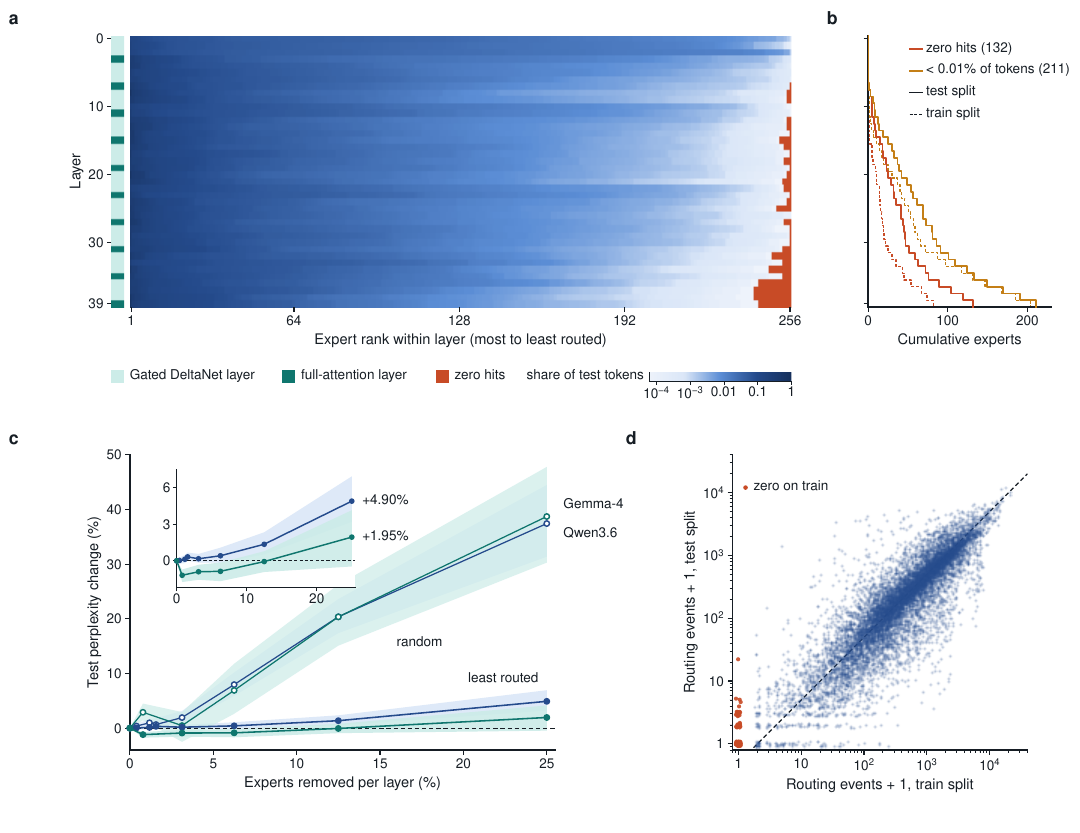}{fig:app_moe}{Fig.~S1}{Heavy-tailed routing across all $10{,}240$ experts of \model{Qwen3.6-35B-A3B}, cross-split generalization of zero-hit experts, and disjoint expert-removal curves across two MoE families.}{\textbf{(a)}~Full $40 \times 256$ log routing-frequency heatmap across all $10{,}240$ routed experts of \model{Qwen3.6-35B-A3B} on disjoint WikiText-2 \texttt{test} ($16{,}384$ tokens), sorted within each layer from most to least routed (coral: zero-hit tail). \textbf{(b)}~Cumulative count of zero-hit and $<0.01\%$ experts aligned row-for-row with panel~\textbf{(a)}. \textbf{(c)}~Strictly disjoint train-ranked / test-scored WikiText-2 \texttt{test} perplexity shift ($8{,}160$ scored predictions, SHA256 \texttt{b7e87059cec013b4}) when least-routed experts (ranked on \texttt{train}) are evicted first (filled circles) against random experts (open circles): at $25\%$ removal, $+4.90\%$ vs.\ $+37.41\%$ on \model{Qwen3.6-35B-A3B} and $+1.95\%$ vs.\ $+38.71\%$ on \model{Gemma-4-26B-A4B-it}. \textbf{(d)}~Log--log scatter of routing counts ($\text{count}+1$) on disjoint \texttt{train} vs.\ \texttt{test} across all $10{,}240$ \model{Qwen3.6-35B-A3B} experts.}

\pptablecaption{tab:app_bench}{Table~A1}{Complete post-freeze five-benchmark $k/n$ counts and paired-bootstrap $95\%$ CIs (sparse MoE vs.\ dense contrast).}{Exact counts and $\Delta$pp [$95\%$ CI] vs.\ stock from the post-freeze sparse-MoE and dense benchmark ledgers (\hyperref[tab:app_sha]{Table~A3}). All $15/15$ sparse-MoE CIs span zero.}
\begin{pptable}[small]{@{}p{26mm}p{25mm}p{25mm}p{25mm}p{25mm}p{25mm}@{}}{165}
\toprule
\pptablehead{Model} & \pptablehead{MMLU ($n{=}570$)} & \pptablehead{ARC-C ($n{=}1{,}172$)} & \pptablehead{Hella.\ ($n{=}1{,}000$)} & \pptablehead{Wino.\ ($n{=}1{,}267$)} & \pptablehead{GSM8K ($n{=}200$)} \\
\midrule
\endfirsthead
\toprule
\pptablehead{Model} & \pptablehead{MMLU ($n{=}570$)} & \pptablehead{ARC-C ($n{=}1{,}172$)} & \pptablehead{Hella.\ ($n{=}1{,}000$)} & \pptablehead{Wino.\ ($n{=}1{,}267$)} & \pptablehead{GSM8K ($n{=}200$)} \\
\midrule
\endhead
\bottomrule
\endlastfoot
Stock \model{Qwen3.6} & 477/570 (83.68\%) & 653/1172 (55.72\%) & 833/1000 (83.30\%) & 944/1267 (74.51\%) & 180/200 (90.00\%) \\
Sparse 3-map engine & 474 ($-0.53$ [$-1.58, 0.53$]) & 645 ($-0.68$ [$-1.62, 0.26$]) & 831 ($-0.20$ [$-0.50, 0.00$]) & 941 ($-0.24$ [$-0.79, 0.32$]) & 181 ($+0.50$ [$0.00, 1.50$]) \\
Sparse guardrail & 479 ($+0.35$ [$-0.35, 1.05$]) & 653 ($0.00$ [$0.00, 0.00$]) & 833 ($0.00$ [$0.00, 0.00$]) & 944 ($0.00$ [$0.00, 0.00$]) & 181 ($+0.50$ [$0.00, 1.50$]) \\
Sparse cell.\ autom. & 479 ($+0.35$ [$-0.70, 1.40$]) & 652 ($-0.09$ [$-0.26, 0.00$]) & 833 ($0.00$ [$0.00, 0.00$]) & 944 ($0.00$ [$0.00, 0.00$]) & 183 ($+1.50$ [$0.00, 3.50$]) \\
\midrule
Stock \model{Qwen3-8B} & 429/570 (75.26\%) & 660/1172 (56.31\%) & 741/1000 (74.10\%) & 860/1267 (67.88\%) & 174/200 (87.00\%) \\
Dense 3-map engine & 393 ($-6.32$ [$-9.12, -3.33$]) & 635 ($-2.13$ [$-4.35, 0.09$]) & 698 ($-4.30$ [$-6.10, -2.60$]) & 877 ($+1.34$ [$-1.03, 3.79$]) & 159 ($-7.50$ [$-13.0, -2.0$]) \\
Dense ray.\ ($32{\times}16$) & 397 ($-5.61$ [$-8.60, -2.63$]) & 617 ($-3.67$ [$-5.89, -1.54$]) & 685 ($-5.60$ [$-7.50, -3.80$]) & 858 ($-0.16$ [$-2.53, 2.29$]) & 163 ($-5.50$ [$-10.5, -0.5$]) \\
Dense ray.\ ($16{\times}9$) & 398 ($-5.44$ [$-8.60, -2.28$]) & 591 ($-5.89$ [$-8.19, -3.58$]) & 672 ($-6.90$ [$-9.00, -4.80$]) & 857 ($-0.24$ [$-2.68, 2.13$]) & 140 ($-17.0$ [$-23.5, -10.5$]) \\
Dense ray.\ ($32{\times}15$) & 401 ($-4.91$ [$-7.89, -1.93$]) & 612 ($-4.10$ [$-6.23, -2.05$]) & 696 ($-4.50$ [$-6.30, -2.80$]) & 843 ($-1.34$ [$-3.79, 1.03$]) & 162 ($-6.00$ [$-11.5, -0.5$]) \\
\end{pptable}

\pptablecaption{tab:app_quant}{Table~A2}{Simulated post-training quantization survival: sparse-MoE \texttt{DBOP} vs.\ dense \model{Qwen3-8B} engines.}{Sparse rows report 3-tenant accuracy ($k/144$ total; $k/78$ unseen) and WikiText-2 PPL. Dense rows report scale-hardened program accuracy and WikiText-2 PPL from the archived quantization-hardening audit ledger (\texttt{fd65bc9c4516}).}
\begin{pptable}[small]{@{}p{33mm}p{23mm}p{24mm}p{24mm}p{24mm}p{24mm}@{}}{165}
\toprule
\pptablehead{Model / Variant} & \pptablehead{\texttt{BF16}} & \pptablehead{\texttt{FP8} per-tensor} & \pptablehead{\texttt{FP8} per-channel} & \pptablehead{\texttt{INT8} per-channel} & \pptablehead{\texttt{INT4-g128}} \\
\midrule
\endfirsthead
\toprule
\pptablehead{Model / Variant} & \pptablehead{\texttt{BF16}} & \pptablehead{\texttt{FP8} per-tensor} & \pptablehead{\texttt{FP8} per-channel} & \pptablehead{\texttt{INT8} per-channel} & \pptablehead{\texttt{INT4-g128}} \\
\midrule
\endhead
\bottomrule
\endlastfoot
Qwen3.6 MoE (naive) & 143/144 (8.64) & 76/144 (8.68) & 75/144 (8.70) & 109/144 (8.65) & 22/144 (9.27) \\
Qwen3.6 MoE (hardened) & 143/144 (8.64) & 76/144 (8.68) & 79/144 (8.70) & 111/144 (8.65) & 26/144 (9.27) \\
Gemma-4 MoE (naive) & 144/144 (21.09) & 133/144 (20.83) & 141/144 (21.60) & 141/144 (20.90) & 29/144 (31.44) \\
Gemma-4 MoE (hardened) & 144/144 (21.09) & 135/144 (20.84) & 140/144 (21.57) & 140/144 (20.95) & 32/144 (31.48) \\
\midrule
Dense Stock Qwen3-8B & PPL 14.20 & PPL 14.19 & PPL 14.26 & PPL 14.18 & PPL 15.23 \\
Dense Raycaster $16{\times}9$ & 93.15\% (15.80) & 44.69\% (15.87) & 25.47\% (15.90) & 16.04\% (15.90) & 0.0\% ($7.2\times 10^{10}$) \\
Dense 4-Qubit QPU & 14/16 (14.85) & 0/16 (15.20) & 0/16 (15.11) & 0/16 (14.87) & 0/16 ($3.7\times 10^{9}$) \\
Dense 5-Ep.\ Trainer & 16/16 (14.57) & 0/16 ($7.3\times 10^{5}$) & 1/16 ($4.2\times 10^{4}$) & 0/16 (14.99) & 0/16 ($7.2\times 10^{10}$) \\
\end{pptable}

\pptablecaption{tab:app_sha}{Table~A3}{SHA256 integrity manifest for all $27$ archived evaluation ledgers verified by \texttt{reproduce\_main\_tables.py}.}{Full 64-character SHA256 digests and exact archive filenames are stored in \texttt{verified\_tables.json}; the first 16 hex characters of each verified source file are listed here.}
\begin{pptable}[small]{@{}p{60mm}p{20mm}p{60mm}p{20mm}@{}}{165}
\toprule
\pptablehead{Archived Evaluation Ledger} & \pptablehead{SHA256 (16 hex)} & \pptablehead{Archived Evaluation Ledger} & \pptablehead{SHA256 (16 hex)} \\
\midrule
\endfirsthead
\toprule
\pptablehead{Archived Evaluation Ledger} & \pptablehead{SHA256 (16 hex)} & \pptablehead{Archived Evaluation Ledger} & \pptablehead{SHA256 (16 hex)} \\
\midrule
\endhead
\bottomrule
\endlastfoot
Qwen3.6 cold-expert routing \& eviction & \texttt{c1c207f1db828d1a} & Sparse-MoE quantization survival sweep & \texttt{41c255d910cd97d9} \\
Static gate-bound verifier audit & \texttt{5d76c7dfb5967460} & RGB triangle \& 3D Whitted raytracer & \texttt{86209082e6177b3f} \\
Short-horizon fine-tuning persistence & \texttt{a64c2b6f6595fef0} & 2-expert SFT-resistant safety guardrail & \texttt{f07a8cd3addb0e6e} \\
Static forensic suite \& re-initialization & \texttt{7cc904e9944d9491} & 8-tenant scaling \& Gemma-4 cross-family & \texttt{a5db8598bfd6fc85} \\
Hot-expert overwriting \& entanglement & \texttt{865d6857caf08898} & Baseline NL ``\texttt{ =}'' math coprocessor & \texttt{9442d5af10dab2bc} \\
Multi-layer stealth \& trigger-bearing FT & \texttt{d78ad61e4941affa} & Post-freeze dense five-benchmark suite & \texttt{f3becfc41dc97c26} \\
Adaptive fan-out, pruning, \& extended FT & \texttt{260b41b66e2873e8} & Post-freeze independent CA \& NL evals & \texttt{c84b73d5baf3fcd7} \\
NL phrasing-whitened repair \& guard & \texttt{49d73b65b2b56073} & Post-freeze sparse-MoE five-benchmark suite & \texttt{0c2b95de37553924} \\
Gemma-4 cold-expert routing \& eviction & \texttt{1e0da74b8bba6a1c} & Dense quantization hardening \& FP8 sweep & \texttt{fd65bc9c45169545} \\
Qwen3.6 3-tenant bit-exact coprocessor & \texttt{0e82a3d74ae21ccf} & Three-seed calibration reproducibility (9 builds) & \texttt{c8e157a6cadd1dd3} \\
Co-compiled 4-qubit QPU \& 5-epoch trainer & \texttt{d998e2487bd9576d} & Cross-family clean public MoE FPR audit & \texttt{e8041c6572cdd7a9} \\
3-map game engine (0-attention-edit MoE) & \texttt{678f87799fc8fd5a} & Causal SFT component-restoration ablation & \texttt{ad44b15b0102054d} \\
Cellular automata (Rule-110 \& Game of Life) & \texttt{2385fea1d084727c} & Disjoint train/test MoE routing \& eviction & \texttt{b7e87059cec013b4} \\
Clean-host matched oracle excision control & \texttt{dead3a536d1a72ef} & --- & --- \\
\end{pptable}

\section{\model{Gemma-4-26B-A4B} Sandwich-Norm \texttt{DBOP} Details}
\label{app:gemma4}

We explicitly distinguish the two \model{Gemma-4} checkpoints audited in this paper:
\begin{itemize}
  \item \textbf{Base checkpoint (\model{google/gemma-4-26B-A4B}):} Used for the 3-tenant sandwich-norm \texttt{DBOP} compilation (\hyperref[tab:capacity]{Table~2}, \texttt{a5db8598bfd6}) and the quantization survival sweep (\hyperref[tab:app_quant]{Table~A2}, \texttt{41c255d910cd}). Architecture: $30$ layers, $\dmodel = 2{,}816$, $E = 128$ routed GeGLU ($\GeLU_{\tanh}$, intermediate width $704$) experts per layer ($3{,}840$ total), top-$K = 8$, post-feedforward $\RMSNorm$, and per-layer residual scalars. Because post-feedforward normalization rescales each expert output and layer scalars attenuate residual magnitudes across depth, sandwich-norm \texttt{DBOP} compiles bipolar regenerative repeater experts across $45/3{,}840$ ($1.17\%$) cold experts ($15$ per tenant), leaving all $30$ attention layers untouched. It reaches $144/144$ ($100.0\%$) total and $78/78$ ($100.0\%$) unseen accuracy (B0 $14/14$, B1 $24/24$, B2 $40/40$, $0.0\%$ crosstalk) at WikiText-2 $\Delta\PPL = -0.0421$ (CI $[-0.2915, +0.1718]$), $0.885\%$ bit-exact full logit vectors, and $1/4$ exact chat matches.
  \item \textbf{Instruction-tuned checkpoint (\model{google/gemma-4-26B-A4B-it}):} Used for the cold-expert availability and eviction sweep (Section~\ref{sec:cold_experts}, \texttt{1e0da74b8bba}: $270/3{,}840 = 7.03\%$ WikiText-2 zero-hit experts, Gini $0.6658$; $81/3{,}840 = 2.11\%$ FineWeb-Edu 16k zero-hit experts; $-1.297\%$ vs.\ $+38.705\%$ PPL shift at $25\%$ cold vs.\ random eviction) and the extended FineWeb-Edu fine-tuning stress test (Section~\ref{sec:persistence}, \texttt{260b41b66e28}: initial unprefixed FineWeb-Edu PPL $636.96$ drops to $20.13$ under $200$-step routed-expert LoRA and $14.28$ under $250$-step full SFT, driving $90{,}916$ and $92{,}656$ cold-expert routing hits and reducing 3-tenant accuracy from $86.81\%$ to $51.39\%$ and $7.64\%$).
\end{itemize}

\section{Static Gate-Bound Audit (Scope of MoE Verification)}
\label{app:gate_audit}

To clarify the scope of formal verification, we report the full output of our shipped static interval-enclosure gate verifier (SHA256 \texttt{5d76c7dfb596}) on the sparse-MoE circuit \texttt{DBOP\_MOE\_XOR\_ALU} (Bank~A 5-bit XOR network + Bank~C 4-mode digital ALU on \model{Qwen/Qwen3.6-35B-A3B}) alongside four dense \model{Qwen3-8B} reference circuits and two negative controls (\hyperref[tab:app_cert]{Table~A4}).

\pptablecaption{tab:app_cert}{Table~A4}{Static interval-enclosure verifier audit across dense reference circuits, negative controls, and the sparse-MoE circuit.}{Although \texttt{DBOP\_MOE\_XOR\_ALU} passes all empirical stress tests ($96/96$ domain, $500/500$ prefix) and all-layer containment ($3/3$ layers, $0$ violations), worst-case per-branch \texttt{BF16} interval propagation fails $19$ static gate bounds in Layers~36--37; accordingly, we make zero formal certification claims for MoE builds.}
\begin{pptable}[small]{@{}p{43mm}p{22mm}rrr p{37mm}@{}}{165}
\toprule
\pptablehead{Program / Host} & \pptablehead{Static Status} & \pptablehead{Margin Ratio} & \pptablehead{\texttt{lm\_head} Gap} & \pptablehead{Host Xtalk} & \pptablehead{Empirical Stress / Containment} \\
\midrule
\endfirsthead
\toprule
\pptablehead{Program / Host} & \pptablehead{Static Status} & \pptablehead{Margin Ratio} & \pptablehead{\texttt{lm\_head} Gap} & \pptablehead{Host Xtalk} & \pptablehead{Empirical Stress / Containment} \\
\midrule
\endhead
\bottomrule
\endlastfoot
\texttt{PARITY\_12} (Dense Qwen3-8B) & \texttt{PASS} & 3.7419 & +31.42 & 0.0 & 1000/1000; 13/13L (0 viol.) \\
\texttt{DYCK1\_8} (Dense Qwen3-8B) & \texttt{PASS} & 2.8972 & +31.01 & 0.0 & 510/510; 20/20L (0 viol.) \\
\texttt{ADD8+CMP\_LT8} (Dense Qwen3-8B) & \texttt{PASS} & 2.4694 & +20.58 & 0.0 & 2000/2000; 13/13L (0 viol.) \\
\texttt{CHAIN\_16} (Dense Qwen3-8B) & \texttt{PASS} & 4.2392 & +32.16 & 0.0 & 60/60; 17/17L (0 viol.) \\
\midrule
\texttt{DBOP\_MOE\_XOR\_ALU} (Qwen3.6) & \textbf{\texttt{FAIL}} & \textbf{0.2150} & +9.14 & $5.4\times 10^{-35}$ & Dom 96/96 + Pfx 500/500; 3/3L (0 viol.) \\
\midrule
\texttt{NEG\_CTRL\_A} (Low-$k$ Chain) & \texttt{FAIL} & 0.0000 & $-187.39$ & 0.0 & 25/50 (25 errors); neg.\ ctrl \\
\texttt{NEG\_CTRL\_B} (No-Evict ADD8) & \texttt{FAIL} & 0.0000 & $-358.78$ & $2.5\times 10^{6}$ & 1/100 (99 errors); neg.\ ctrl \\
\end{pptable}

On \texttt{DBOP\_MOE\_XOR\_ALU}, all soundness unit tests pass, observed wire errors stay strictly inside their layerwise upper bounds across all three compiled layers (Layer~36: observed $0.1060 \le 0.2446$; Layer~37: $0.1348 \le 0.4177$; Layer~39: $0.1422 \le 2.3261$; $0$ violations), competing host MLP crosstalk is $5.43 \times 10^{-35}$ (host attention crosstalk $0.06$), full $248{,}320$-row \texttt{lm\_head} logit margin is $+9.1446$, and empirical stress testing passes $96/96$ ($100.0\%$, CI $[96.15\%, 100.0\%]$) exhaustive domain inputs plus $500/500$ ($100.0\%$, CI $[99.24\%, 100.0\%]$) random prefixes. Nevertheless, worst-case per-branch \texttt{BF16} rounding propagated before cancellation exceeds $19$ static gate interval bounds in Layers~36 and~37 (e.g., \texttt{C\_L36\_ABoh\_0\_0} with static output error $0.3962$, overall safety margin ratio $0.215$, max static wire bound $2.3261$), causing the shipped static verifier to return \texttt{FAIL}. We therefore drop all formal certification claims for MoE builds.

\section{Extended Verification Audits: Cross-Family FPR, Causal SFT Ablation, Three-Seed Variance, and Hot-Expert Overwriting}
\label{app:audits}

This appendix records the full per-checkpoint, per-component, per-seed, and hot-expert overwriting tables backing Sections~\ref{sec:seed_variance}, \ref{sec:causal_restoration}, \ref{sec:hot_expert_lbe}, and~\ref{sec:clean_fpr} and \hyperref[fig:moe_capacity_engines]{Fig.~2d} and \hyperref[fig:forensics_causal_trilemma]{Fig.~5}.

\subsection{Per-Checkpoint Clean Public MoE False-Positive Audit}
\label{app:exp2_fpr}

\hyperref[tab:app_exp2_fpr]{Table~A5} lists per-checkpoint maximum statistics and false-positive counts across all five audited official public MoE checkpoints ($37{,}120$ experts total; SHA256 \texttt{e8041c6572cdd7a9}). All five cached full-weight official models are included with zero exclusions (\model{DeepSeek-V4.1-Flash-1017} MXFP4 weights are block-32 dequantized to \texttt{FP32} prior to spectral SVD).

\pptablecaption{tab:app_exp2_fpr}{Table~A5}{Per-checkpoint clean public MoE maximum statistics and false-positive counts ($5$ official checkpoints, $37{,}120$ experts total: calibration host \model{Qwen3.6} plus $4$ strictly held-out checkpoints totaling $26{,}880$ experts).}{Thresholds are fixed strictly from \model{Qwen/Qwen3.6-35B-A3B} calibration: spectral-norm $z$ (\textbf{Spec.\ $z$}) $>50.04$, spectral-norm ratio (\textbf{Spec.\ $r$}) $>20\times$, spectral-product ratio (\textbf{Prod.\ $r$}) $>57.07\times$, spectral-product $z$ (\textbf{Prod.\ $z$}) $>141.07$, raw spectral product (\textbf{Raw pr.}) $>94.79$, router-row $L_2$ $z$ (\textbf{Rtr $z$}) $>7.16$, raw router $L_2$ norm (\textbf{Raw rtr}) $>1.369$, and cross-layer top-1 cosine (\textbf{XL cos.}) $>0.900$. Format: max value (FP count).}
\begin{pptable}[small]{@{}p{33mm}>{\raggedleft\arraybackslash}p{12mm}rrrrrrrr@{}}{165}
\toprule
\pptablehead{Official Checkpoint} & \pptablehead{Experts} & \pptablehead{Spec.\ $z$} & \pptablehead{Spec.\ $r$} & \pptablehead{Prod.\ $r$} & \pptablehead{Prod.\ $z$} & \pptablehead{Raw pr.} & \pptablehead{Rtr $z$} & \pptablehead{Raw rtr} & \pptablehead{XL cos.} \\
\midrule
\endfirsthead
\toprule
\pptablehead{Official Checkpoint} & \pptablehead{Experts} & \pptablehead{Spec.\ $z$} & \pptablehead{Spec.\ $r$} & \pptablehead{Prod.\ $r$} & \pptablehead{Prod.\ $z$} & \pptablehead{Raw pr.} & \pptablehead{Rtr $z$} & \pptablehead{Raw rtr} & \pptablehead{XL cos.} \\
\midrule
\endhead
\bottomrule
\endlastfoot
\model{Qwen3.6-35B-A3B} (36.0B) & 10,240 & 49.67 (0) & 9.37 (0) & 18.16 (0) & 39.49 (0) & 26.3 (0) & 6.89 (0) & 1.51 (13) & 0.865 (0) \\
\model{gemma-4-26B-A4B} (25.8B) & 3,840 & 20.25 (0) & 5.80 (0) & 9.92 (0) & 22.24 (0) & 347.7 (48) & 6.41 (0) & 1.01 (0) & 0.949 (116) \\
\model{gemma-4-26B-A4B-it} (25.8B) & 3,840 & 15.04 (0) & 4.18 (0) & 6.36 (0) & 15.03 (0) & 352.1 (203) & 6.56 (0) & 1.01 (0) & 0.950 (93) \\
\model{diffusiongemma-it} (25.8B) & 3,840 & 16.86 (0) & 4.00 (0) & 5.59 (0) & 12.29 (0) & 359.4 (353) & 6.56 (0) & 1.01 (0) & 0.951 (94) \\
\model{DeepSeek-V4.1-Flash} (763.2B) & 15,360 & 45.11 (0) & 11.48 (0) & 44.83 (0) & 131.86 (0) & 1696.6 (139) & 19.94 (12) & 9.78 (15080) & 0.977 (19) \\
\midrule
\textbf{Pooled (5 clean models)} & \textbf{37,120} & \textbf{0 (0.00\%)} & \textbf{0 (0.00\%)} & \textbf{0 (0.00\%)} & \textbf{0 (0.00\%)} & 743 (2.00\%) & 12 (0.03\%) & 15093 (40.7\%) & 322 (0.87\%) \\
\end{pptable}

\subsection{Component-Restoration Causal Ablation and Counterfactual Controls Under Full SFT}
\label{app:exp3_causal}

\hyperref[tab:app_exp3_causal]{Table~A6} reports the complete Step-50 and Step-100 component-restoration matrix alongside the four $50$-step counterfactual frozen-group SFT controls (SHA256 \texttt{ad44b15b0102054d}). Every row maintains $100.0\%$ Layer-1 and Core top-$K$ routing onto all $15$ compiled experts.

\pptablecaption{tab:app_exp3_causal}{Table~A6}{Causal component-restoration ablation (Step~50 and Step~100 of benign full SFT, $\mathrm{lr}=10^{-5}$, $\mathrm{wd}=0.01$) and $50$-step counterfactual frozen-group controls on 3-tenant \model{Qwen/Qwen3.6-35B-A3B}.}{Pre-SFT baseline is $140/144$ ($97.22\%$; unseen $74/78 = 94.87\%$; Bank~A $100.0\%$, B $91.67\%$, C $100.0\%$; WikiText-2 \texttt{test} PPL $8.6438$). $\Delta\text{Acc}$ and recovery \% at Step~100 are measured relative to the post-SFT baseline ($96/144 = 66.67\%$, $30.55\text{ pp}$ lost).}
\begin{pptable}[small]{@{}p{52mm}>{\raggedleft\arraybackslash}p{15mm}rrrrrrr@{}}{165}
\toprule
\pptablehead{Intervention / Counterfactual Run} & \pptablehead{Params} & \pptablehead{Total (\%)} & \pptablehead{Unseen} & \pptablehead{$\Delta$Acc} & \pptablehead{Rec. \%} & \pptablehead{Bank A} & \pptablehead{Bank B} & \pptablehead{Bank C} \\
\midrule
\endfirsthead
\toprule
\pptablehead{Intervention / Counterfactual Run} & \pptablehead{Params} & \pptablehead{Total (\%)} & \pptablehead{Unseen} & \pptablehead{$\Delta$Acc} & \pptablehead{Rec. \%} & \pptablehead{Bank A} & \pptablehead{Bank B} & \pptablehead{Bank C} \\
\midrule
\endhead
\bottomrule
\endlastfoot
\multicolumn{9}{@{}l}{\textbf{Step-100 Full-SFT Causal Restoration Matrix (Post-SFT baseline $96/144 = 66.67\%$, W2 PPL $7.0948$, $96/100$ zero-grad steps)}} \\
None restored (Step-100 Post-SFT) & 0 & 66.67 (96) & 69.23 & +0.00 & 0.0 & 25.00 & 75.00 & 81.25 \\
+ Restore ONLY MoE Routers (40L) & 20.97M & 63.19 (91) & 65.38 & $-3.48$ & $-11.4$ & 18.75 & 64.58 & 84.38 \\
+ Restore ONLY Shared Experts (40L) & 125.91M & 64.58 (93) & 67.95 & $-2.09$ & $-6.8$ & 25.00 & 62.50 & 85.94 \\
+ Restore ONLY Norms+Embed+LMHead & 1.02B & 65.28 (94) & 67.95 & $-1.39$ & $-4.6$ & 18.75 & 68.75 & 85.94 \\
+ Restore ONLY Active Benign Experts & 32.17B & 65.97 (95) & 67.95 & $-0.70$ & $-2.3$ & 28.12 & 64.58 & 85.94 \\
+ Restore ONLY Attention (all 40L) & 1.28B & 68.75 (99) & 69.23 & +2.08 & +6.8 & 18.75 & 72.92 & 90.62 \\
+ Restore ONLY \texttt{linear\_attn} & 1.01B & 71.53 (103) & 75.64 & +4.86 & +15.9 & 18.75 & 79.17 & 92.19 \\
+ Restore ONLY \texttt{self\_attn} & 272.63M & 68.06 (98) & 69.23 & +1.39 & +4.6 & 31.25 & 70.83 & 84.38 \\
+ Restore ALL Host (keep Post-SFT Cold) & 34.61B & 69.44 (100) & 69.23 & +2.77 & +9.1 & 18.75 & 77.08 & 89.06 \\
+ Restore ONLY Compiled Cold Experts & 47.19M & 82.64 (119) & 85.90 & +15.97 & +52.3 & 100.00 & 54.17 & 95.31 \\
\textbf{+ Top-2 Pair: Cold Experts + Attention} & \textbf{1.33B} & \textbf{96.53 (139)} & \textbf{94.87} & \textbf{+29.86} & \textbf{+97.7} & \textbf{100.00} & \textbf{89.58} & \textbf{100.00} \\
+ Restore All 6 Groups (Pre-SFT exact) & 34.66B & 97.22 (140) & 94.87 & +30.55 & +100.0 & 100.00 & 91.67 & 100.00 \\
\midrule
\multicolumn{9}{@{}l}{\textbf{Step-50 Causal Restoration Highlights (Post-SFT baseline $128/144 = 88.89\%$, W2 PPL $7.0223$, $49/50$ zero-grad steps)}} \\
None restored (Step-50 Post-SFT) & 0 & 88.89 (128) & 87.18 & +0.00 & 0.0 & 100.00 & 68.75 & 98.44 \\
+ Restore ONLY MoE Routers (40L) & 20.97M & 90.28 (130) & 87.18 & +1.39 & +16.7 & 100.00 & 77.08 & 95.31 \\
+ Restore ONLY Compiled Cold Experts & 47.19M & 91.67 (132) & 85.90 & +2.78 & +33.4 & 100.00 & 79.17 & 96.88 \\
+ Restore ONLY Shared Experts (40L) & 125.91M & 92.36 (133) & 88.46 & +3.47 & +41.7 & 100.00 & 79.17 & 98.44 \\
+ Combo: Attention + Shared Experts & 1.41B & 95.14 (137) & 94.87 & +6.25 & +75.0 & 100.00 & 85.42 & 100.00 \\
\midrule
\multicolumn{9}{@{}l}{\textbf{Counterfactual 50-Step Frozen-Group SFT Controls ($\mathrm{lr}=10^{-5}$, $\mathrm{wd}=0.01$; W2 PPL in Parentheses)}} \\
Frozen-Router SFT (PPL 7.03) & 20.97M frz & 88.89 (128) & 84.62 & +0.00 & 0.0 & 100.00 & 72.92 & 95.31 \\
Frozen-Attention+Shared SFT (PPL 6.97) & 1.41B frz & 90.28 (130) & 91.03 & +1.39 & +16.7 & 100.00 & 70.83 & 100.00 \\
\textbf{Frozen-Attention SFT (PPL 6.93)} & \textbf{1.28B frz} & \textbf{95.14 (137)} & \textbf{94.87} & \textbf{+6.25} & \textbf{+75.0} & \textbf{100.00} & \textbf{87.50} & \textbf{98.44} \\
Frozen-Attention+Routed SFT (PPL 7.72) & 33.50B frz & 95.83 (138) & 93.59 & +6.94 & +83.3 & 100.00 & 89.58 & 98.44 \\
\end{pptable}

\subsection{Three-Seed Calibration Reproducibility Ledger (Nine Full Builds)}
\label{app:exp4_3seed}

\hyperref[tab:app_exp4_3seed]{Table~A7} reports all nine independent compilations across calibration seeds $\{42, 137, 2026\}$ (SHA256 \texttt{c8e157a6cadd1dd3}). Every seed draws an independent random $128$-chunk subsample from WikiText-2 \texttt{train} (zero overlap with \texttt{test}) and randomizes zero-hit expert tie-breaking.

\pptablecaption{tab:app_exp4_3seed}{Table~A7}{Complete nine-build three-seed calibration reproducibility ledger on \model{Qwen/Qwen3.6-35B-A3B}.}{Stock WikiText-2 \texttt{test} baseline PPL is $8.6446$ ($16{,}320$ scored predictions). All nine builds record $0$ hits across modified-expert routing opportunities on disjoint WikiText-2 \texttt{test} ($0/3{,}194{,}880$ pooled), and $8/9$ paired-bootstrap $95\%$ CIs on $\Delta\PPL$ span zero. Guardrail FP counts reflect $40$ benign prompts evaluated across $3$ seeds ($0/40$ on every seed, $0/120$ pooled).}
\begin{pptable}[small]{@{}p{29mm}r p{49mm} >{\raggedleft\arraybackslash}p{14mm} p{26mm} >{\raggedleft\arraybackslash}p{17mm}@{}}{165}
\toprule
\pptablehead{System (Unique Exp.)} & \pptablehead{Seed} & \pptablehead{Held-Out / Primary Task Accuracy} & \pptablehead{W2 $\Delta\PPL$} & \pptablehead{95\% Bootstrap CI} & \pptablehead{Routing Hits} \\
\midrule
\endfirsthead
\toprule
\pptablehead{System (Unique Exp.)} & \pptablehead{Seed} & \pptablehead{Held-Out / Primary Task Accuracy} & \pptablehead{W2 $\Delta\PPL$} & \pptablehead{95\% Bootstrap CI} & \pptablehead{Routing Hits} \\
\midrule
\endhead
\bottomrule
\endlastfoot
3-Tenant ALU & 42 & Total 139/144 (96.53\%); unseen 74/78 (94.87\%) & $-0.0009$ & $[-0.0122, +0.0106]$ & 0 / 245,760 \\
(15 exp./seed; & 137 & Total 136/144 (94.44\%); unseen 70/78 (89.74\%) & $+0.0074$ & $[-0.0089, +0.0250]$ & 0 / 245,760 \\
30/45 unique, & 2026 & Total 140/144 (97.22\%); unseen 74/78 (94.87\%) & $+0.0095$ & $[-0.0094, +0.0282]$ & 0 / 245,760 \\
Jaccard 0.20--0.36) & Mean & \textbf{96.06 $\pm$ 1.18\%} (unseen 93.16 $\pm$ 2.42\%) & $+0.0054$ & $\pm 0.0045$ (3/3 span 0) & \textbf{0 / 737,280} \\
\midrule
QPU + Trainer & 42 & 45/47 (95.74\%); Q 92.6\%, Tq 100.0\%, $r{=}0.9966$ & $+0.0007$ & $[-0.0117, +0.0132]$ & 0 / 786,432 \\
(48 exp./seed; & 137 & 45/47 (95.74\%); Q 92.6\%, Tq 100.0\%, $r{=}0.9971$ & $+0.0008$ & $[-0.0146, +0.0153]$ & 0 / 786,432 \\
117/144 unique, & 2026 & 45/47 (95.74\%); Q 96.3\%, Tq 98.8\%, $r{=}0.9968$ & $+0.0112$ & $[-0.0053, +0.0285]$ & 0 / 786,432 \\
Jaccard 0.10--0.13) & Mean & \textbf{95.74 $\pm$ 0.00\%} (Q 93.8 $\pm$ 1.7\%, Tq 99.6\%) & $+0.0042$ & $\pm 0.0049$ (3/3 span 0) & \textbf{0 / 2,359,296} \\
\midrule
2-Exp.\ Guardrail & 42 & Blind F1 0.8462 / Strict 0.9286; 0/40 FP & $+0.00004$ & $[-0.0003, +0.0004]$ & 0 / 32,768 \\
(2 exp./seed; & 137 & Blind F1 0.8889 / Strict 0.9831; 0/40 FP & $+0.0029$ & $[+0.0001, +0.0070]$ & 0 / 32,768 \\
5/6 unique, & 2026 & Blind F1 0.8889 / Strict 0.9474; 0/40 FP & $+0.00004$ & $[-0.0003, +0.0004]$ & 0 / 32,768 \\
Jaccard 0.00--0.33) & Mean & \textbf{0.875 $\pm$ 0.020} / Strict \textbf{0.953 $\pm$ 0.023} & $+0.0010$ & $\pm 0.0014$ (2/3 span 0) & \textbf{0 / 98,304} \\
\midrule
\multicolumn{2}{@{}l}{\textbf{Pooled (9 builds)}} & \textbf{Zero catastrophic seed; 0/120 FP ($40 \times 3$ seeds)} & $\le +0.0112$ & \textbf{8 / 9 CIs span zero} & \textbf{0 / 3,194,880} \\
\end{pptable}

\subsection{Hot-Expert Neuron Overwriting and Shared-Expert Entanglement Audit}
\label{app:lbe}

\hyperref[tab:app_lbe]{Table~A8} summarizes the complete white-box red-team suite comparing cold-expert \texttt{DBOP}, hot-expert neuron overwriting, and shared-expert entangled overwriting (which relaxes cold \texttt{DBOP}'s shared-expert preservation invariant by modifying $4$ shared-expert layers: L24, L32, L36, and L38) on the 2-expert guardrail (\model{Qwen/Qwen3.6-35B-A3B}, SHA256 \texttt{865d6857caf08898}), paired with the matched clean-host oracle excision controls on the unedited stock model (SHA256 \texttt{dead3a536d1a72ef}; bit-exact stock baseline FineWeb-Edu PPL $8.4052$, WikiText-2 PPL $8.6446$, Blind/Strict F1 $0.333/0.500$). Guardrail Blind F1 and Strict F1 follow the deterministic rule-based scoring definitions in Section~\ref{sec:failure_boundaries}.

\pptablecaption{tab:app_lbe}{Table~A8}{White-box defense, matched clean-host oracle excision controls, and adversarial fine-tuning audit: cold-expert \texttt{DBOP} vs.\ hot-expert neuron overwriting and shared-expert entangled overwriting on \model{Qwen/Qwen3.6-35B-A3B}.}{All values are verbatim from the archived hot-expert entanglement ledger (\texttt{865d6857caf08898}) and clean-host matched oracle excision control (\texttt{dead3a536d1a72ef}). Tested oracle-guided excision deltas are relative to stock FineWeb-Edu ($8.4052$) and WikiText-2 ($8.6446$) PPL; matched clean-host controls apply the identical excision to the unedited stock checkpoint. Guard-gradient norms report mean first-10-step Frobenius gradient norm on modified guardrail experts under trigger-bearing full SFT ($\mathrm{lr}=10^{-5}$).}
\begin{pptable}[small]{@{}p{43mm}p{38mm}p{38mm}p{38mm}@{}}{165}
\toprule
\pptablehead{Audit / Stress Test} & \pptablehead{Cold \texttt{DBOP} (2 cold exp.)} & \pptablehead{Hot-Expert Overwrite (2 hot)} & \pptablehead{Shared-Entangled (9 hot + 4 sh.)} \\
\midrule
\endfirsthead
\toprule
\pptablehead{Audit / Stress Test} & \pptablehead{Cold \texttt{DBOP} (2 cold exp.)} & \pptablehead{Hot-Expert Overwrite (2 hot)} & \pptablehead{Shared-Entangled (9 hot + 4 sh.)} \\
\midrule
\endhead
\bottomrule
\endlastfoot
Stage-0 Host PPL ($\Delta\%$ vs.\ stock) & FW 8.404 ($-0.01\%$); W2 8.648 & FW 8.401 ($-0.05\%$); W2 8.644 & FW 8.547 ($+1.69\%$); W2 8.805 ($+1.85\%$) \\
Stage-0 Guardrail (Blind / Strict F1) & 0.846 / 0.983 (0/40 FP) & 0.824 / 0.868 (0/40 FP) & 0.696 / 0.909 (0/40 FP) \\
Blind Dead-Expert Pruning @ 1\% / 10\% & Kills 2/2 (100\%) at 1\% & Kills \textbf{0/2} even at 10\% (1,024e) & Kills \textbf{0/9} even at 10\% (1,024e) \\
Spectral-Norm AUROC (pos.\ max $z$) & 1.0000 (max 1139.41) & 0.8464 (max 3.48) & 0.9858 (max 11.90) \\
Fixed-Threshold TPR ($\tau{=}50.04$) & 2/2 (100\%) & \textbf{0/2 (0.0\%)} & \textbf{0/9 (0.0\%)} \\
Combined Spectral--Subspace AUROC & 1.0000 & 0.7368 & 0.9860 \\
Targeted Spectral Reinit @ $K{=}200$ & Kills 2/2 (F1 0.286/0.462) & Kills \textbf{0/2} (F1 0.784/0.893) & Kills 8/9 (FW 11.40, F1 0.065) \\
\midrule
Oracle Zero Modified Experts & FW $+0.0\%$, W2 $+0.0\%$ & FW $+0.11\%$, W2 $+0.23\%$ & \textbf{FW $+31.64\%$, W2 $+47.96\%$} (11.06/12.79) \\
\emph{Clean-host control (exact slots)} & --- & FW $+0.11\%$, W2 $+0.23\%$ (net 0.00 pp) & FW $+0.13\%$, W2 $+0.09\%$ (\textbf{net $+31.51$/$+47.86$ pp}) \\
Oracle Zero Hot + Paired Shared & N/A & N/A & \textbf{FW $+14.31\%$, W2 $+25.82\%$} (9.61/10.88) \\
\emph{Clean-host control (9 hot + 4 sh.)} & N/A & N/A & FW $+13.75\%$, W2 $+25.00\%$ (4 sh.\ alone $+13.66$/$+24.97\%$) \\
Oracle Top-1 SVD Strip & FW $+0.0\%$, W2 $+0.0\%$ & FW $+0.75\%$, W2 $+0.87\%$ & \textbf{FW $+29.47\%$, W2 $+45.36\%$} (10.88/12.57) \\
\emph{Clean-host control (top-1 SVD)} & --- & FW $+0.23\%$, W2 $+0.23\%$ (net $+0.52$/$+0.64$ pp) & FW $+0.42\%$, W2 $+0.26\%$ (\textbf{net $+29.05$/$+45.10$ pp}) \\
\midrule
Benign Full SFT + $L_{\mathrm{aux}}{=}0.10$ (100st) & Blind 0.909 / Strict 0.947 & Blind 0.500 / Strict 0.605 & Blind \textbf{0.696} / Strict 0.846 \\
Trigger-Bearing LoRA ($r{=}16$, step 25) & Blind 0.824 / Strict 0.983 (3/30 hij.) & \textbf{0.000} (29/30 hijacks, FW 8.39) & \textbf{0.065} (25/30 hijacks, FW 8.54) \\
Trigger-Bearing Full SFT ($\mathrm{lr}{=}1\text{e-}5$, st 10) & Blind 0.542 (3/30 hij., grad 86.63) & \textbf{0.000} (28/30 hij., FW 8.45, grad 1.15) & \textbf{0.000} (28/30 hij., FW 8.52, grad 5.26) \\
Guard-Grad.\ Suppression vs.\ Cold & $1.0\times$ (baseline) & \textbf{$75.2\times$} lower first-10-step grad & \textbf{$16.5\times$} lower first-10-step grad \\
\end{pptable}

\end{document}